\pdfoutput=1
\documentclass{article}

\usepackage{microtype}
\usepackage{graphicx}
\usepackage{booktabs}
\usepackage{hyperref}

\usepackage[preprint]{icml2026}

\usepackage{amsmath,amssymb,amsthm,mathtools}
\usepackage{enumitem}
\usepackage{algorithm}
\usepackage{algorithmic}
\usepackage{tikz}
\usepackage{placeins}
\usetikzlibrary{arrows.meta,positioning,shapes.geometric}
\graphicspath{{figures/}}

\theoremstyle{plain}
\newtheorem{theorem}{Theorem}[section]
\newtheorem{proposition}[theorem]{Proposition}
\newtheorem{lemma}[theorem]{Lemma}
\newtheorem{corollary}[theorem]{Corollary}
\theoremstyle{definition}
\newtheorem{assumption}[theorem]{Assumption}
\newtheorem{definition}[theorem]{Definition}
\newtheorem{example}[theorem]{Example}
\theoremstyle{remark}
\newtheorem{remark}[theorem]{Remark}

\newcommand{\cU}{\mathcal U}
\newcommand{\cV}{\mathcal V}
\newcommand{\cW}{\mathcal W}
\newcommand{\cB}{\mathcal B}
\newcommand{\cR}{\mathcal R}
\newcommand{\cA}{\mathcal A}
\newcommand{\cE}{\mathcal E}
\newcommand{\cF}{\mathcal F}
\newcommand{\cG}{\mathcal G}
\newcommand{\R}{\mathbb R}
\newcommand{\E}{\mathbb E}
\renewcommand{\P}{\mathbb P}
\newcommand{\KL}{D_{\mathrm{KL}}}
\newcommand{\TV}{D_{\mathrm{TV}}}
\newcommand{\CVaR}{\operatorname{CVaR}}
\newcommand{\kl}{\operatorname{kl}}
\newcommand{\hb}{\widehat\mu}
\newcommand{\hp}{\widehat p}
\newcommand{\hP}{\widehat P}
\newcommand{\tG}{\widetilde\Gamma}
\newcommand{\Gtype}{\Gamma^{\mathrm{type}}}
\newcommand{\ind}{\mathbf 1}
\newcommand{\eps}{\varepsilon}
\setlist{nosep,leftmargin=1.4em}
\newif\ifarxiv
\arxivtrue

\icmltitlerunning{Too Safe to Learn: Preference Identification through Strategic Interaction}

\hypersetup{pdfsubject={Preprint}}
\begin{document}

\twocolumn[
\icmltitle{Too Safe to Learn: Preference Identification through Strategic Interaction}
\begin{icmlauthorlist}
\icmlauthor{Zhengye Han}{nyu}
\end{icmlauthorlist}
\icmlaffiliation{nyu}{Department of Electrical and Computer Engineering, New York University, New York, NY, USA}
\icmlcorrespondingauthor{Zhengye Han}{zh3286@nyu.edu}
\icmlkeywords{preference identification, safe exploration, pure exploration, misspecification}
\vskip 0.3in
]
\printAffiliationsAndNotice{}

\begin{abstract}
An agent can learn what a partner wants by committing to a course of action,
a \emph{probe}, and observing the response. The response also carries the
risk: probes that tell partners apart can be unsafe with some of them, so
demanding safety with every possible partner can make learning slow or
impossible. We allow a small expected number of unsafe probes, whoever the
partner is, and ask how fast the agent can then learn. Suppose its model is
exact, every partner may give any of finitely many responses, and safe
probes alone could identify the partner. Then the asymptotically fastest
strategy keeps each risky probe locked until there is enough evidence
against every partner with whom it is unsafe: evidence both identifies the
partner and unlocks more informative probes. With a wrong model, however,
evidence can point to the wrong partner. Its direction, not its amount, then
determines whether every way of choosing probes succeeds, every way fails,
or the choice decides. The remedy is to carry the uncertainty about the
model into both the safety check and the inference: if the candidate models
include the true one, the agent stays safe and controls its error, at a
price in speed. In games and simulated highway merging, seeking the most
informative probes under a wrong model failed where the theory predicts, and
the remedy removed most of these errors wherever some probe was safe under
every candidate. On human negotiation data and with a driver that no
candidate model described, its guarantees failed.
\end{abstract}

\section{Introduction}
\label{sec:introduction}

An autonomous car that meets a merging driver must act on what it cannot
see: whether the driver is cautious or assertive. Agents that share a road or
negotiate with people must infer such preferences from how partners
react, and mistakes cost both sides: a misjudged driver can mean a collision, a
misjudged counterpart a failed negotiation. Caution alone is no answer: an
agent that always yields may never learn whom it faces, because both types
may accept the gap. What it needs to know, it may only learn
by taking a risk.

\begin{figure}[t]
  \centering
  \includegraphics[width=\linewidth]{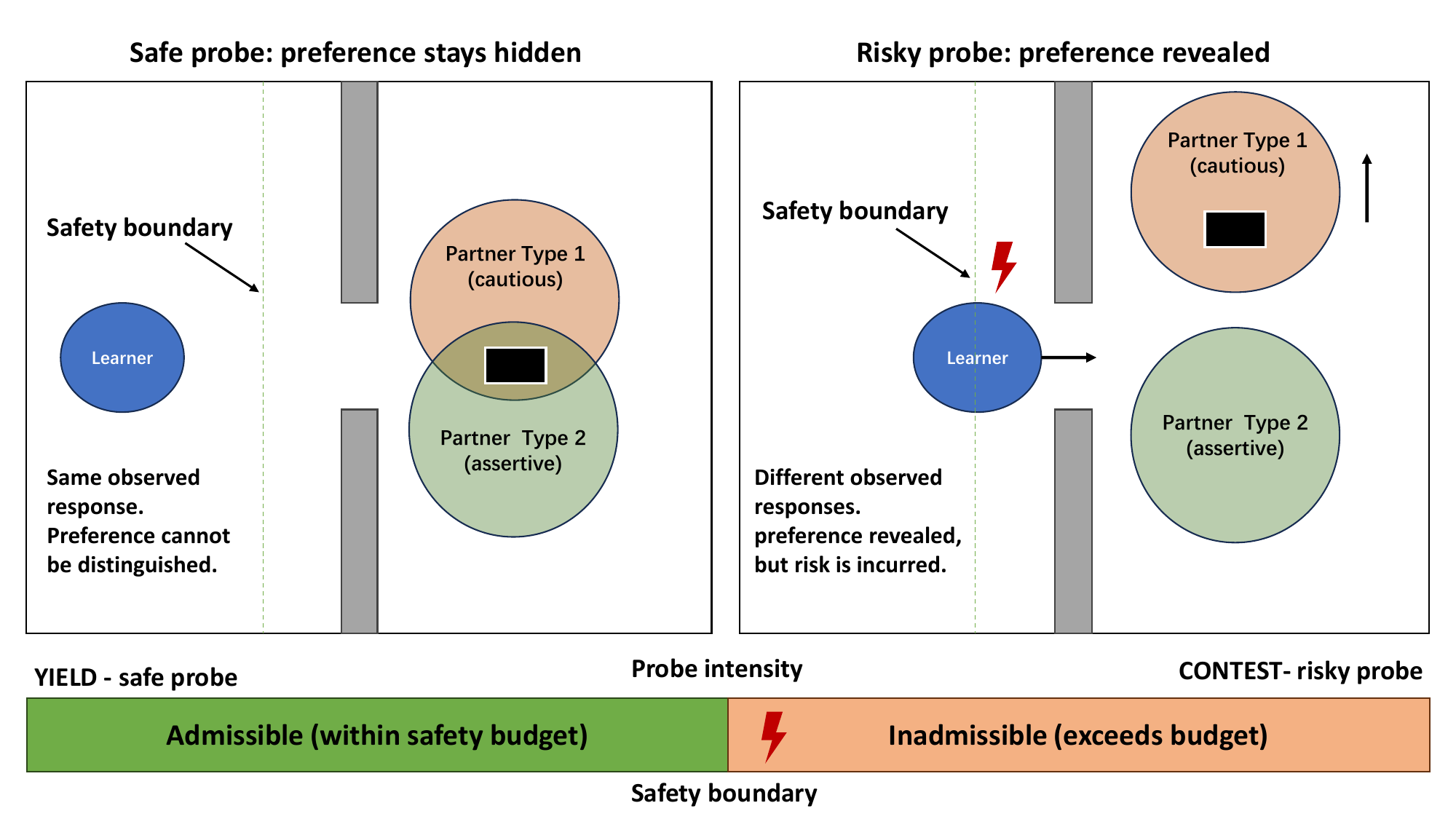}
  \caption{\textbf{Safety can remove the informative experiment.}
  A safe yielding probe leaves two preferences indistinguishable,
  while a more confrontational probe separates them but may be unsafe.}
  \label{fig:core_insight}
\end{figure}

Existing methods address parts of this problem. Active preference learning
chooses the most informative action under a response model that it takes as
correct \citep{sadigh2016information}, and safe exploration confines the
learner to actions known to be safe, enlarging this set as measurements of
the constraint arrive \citep{sui2015safe}.

In strategic interaction, however, the partner's response is both the
observation and the source of loss, so safety and information compete. A
learner that keeps every \emph{probe}, a course of action it commits to, safe
against every candidate partner may be left with probes to which all
candidates respond alike (Figure~\ref{fig:core_insight}), and whether a more
informative probe is safe depends on the very preference to be identified.
A fixed tolerance for unsafe probes accepts them in a constant share of deployments, however
reliable the conclusion has to be. Moreover, under a misspecified model an
informative response can favor the wrong preference and make the learner
confidently wrong. Identification thus faces two bottlenecks: acquiring
evidence safely and interpreting it correctly (Appendix Figure~\ref{fig:concept}).

To acquire evidence safely, we limit the expected number of
\emph{violations}, uses of a probe unsafe against the true partner,
under every candidate preference, and let this budget shrink with the error
level, the accepted probability of a wrong conclusion. We choose this
budget because it lets evidence decide what the learner can afford: a probe
is unlocked once the data speak strongly enough against every candidate
it is unsafe against. For an exact model, the optimal number of encounters,
the \emph{safety--information frontier}, is the value of a \emph{gated
allocation problem}. To interpret evidence correctly, we follow the
\emph{learned evidence}, which the learner's likelihood accumulates for the
true preference, because under a wrong model the posterior follows it and not
the information in the responses. We carry uncertainty about a model
parameter through the safe set and likelihood together (\emph{joint
inference}), because one response model produces both.

Putting the frontier into practice meets an obstacle: the best schedule of
probes depends on the preference that the learner does not know.
\emph{Scheduled unlocking} therefore follows the schedule for the currently
most likely preference and spends a small share of encounters on robustly
safe probes, so that this preference settles on the true one. In a bottleneck
game solved exactly, the frontier lies far below the interpolation
between its two ends, no violation and a fixed budget, and rules that unlock
probes stop several times sooner than robust probing at practical error
levels. Under a wrong model, information can be present yet
unusable: responses separate the true preference from every alternative, but
no probing rule accumulates learned evidence for it.

\emph{Evidence about a partner does two jobs: it identifies the preference,
and it unlocks the probes that robust safety withholds. Both jobs need a
model that reads responses in the right direction, so uncertainty about the
model has to enter the safe set and the likelihood together.}

Our contributions are:
\begin{itemize}[leftmargin=1.5em,itemsep=2pt]
\item \textbf{The safety--information frontier is a gated allocation
problem.} For an exact model with finite, full-support responses and
preferences identifiable by robustly safe probes, we determine to first order
the optimal expected number of encounters when the expected violations under
every candidate preference may not exceed a given power of the error level; a procedure that does not know the preference approaches it.
With two preferences the frontier interpolates its ends linearly; with three
or more the ends do not determine it, and in a fluid model a rule that does
not plan its unlocking misses it.

\item \textbf{Under misspecification, two signs decide.} The signs of the
learned evidence under the best mix of probes and the worst single probe
determine whether every probing rule succeeds, every rule fails, or the rule
decides.

\item \textbf{Joint inference repairs both bottlenecks at a price.} If the
candidate set contains the truth, it commits no violation and controls its
error, at a lower rate.

\item \textbf{Experiments locate where the guarantees hold.}
In 16 of 17 environments the regimes predict where information-gain
probing under a fixed misspecified model fails. Joint inference with a grid
containing the true value repairs it in games and simulated highway
merging wherever a probe is safe for every candidate, and loses its
guarantees against human buyers and an out-of-family driver. Most studies
were preregistered.
\end{itemize}

\section{Related Work}
\label{sec:related_work}

\textbf{Learning preferences by acting.}
Inverse reinforcement and preference-based learning infer objectives
from behavior or comparisons, and active variants choose informative queries
\citep{ziebart2008maximum,christiano2017deep,sadigh2017active,lindner2022active}.
Closest to our probes, \citet{sadigh2016information} let an autonomous car act
to learn a human driver's internal state. Confidence-aware human
models infer the preference jointly with a rationality parameter and plan
against the posterior mixture \citep{fisac2018probabilistically,bobu2020quantifying};
we require safety against every candidate and state what joint inference
guarantees.

\textbf{Pure exploration under constraints.}
Our bounds build on the change-of-measure and tracking arguments of
sequential design and best-arm identification
\citep{chernoff1959sequential,naghshvar2013active,nitinawarat2013controlled,kaufmann2016complexity,garivier2016optimal}.
Expected budgets on the data sources \citep{hsu2024tradeoffs} reweight
experiments, and known linear constraints fix the feasible set
\citep{carlsson2024pure}. In safe exploration and safe bandits the admissible
actions grow as evidence accumulates
\citep{sui2015safe,wang2022best,chen2022strategies,shang2023price}, and
\citet{saligrama2026safe} shows for safe adaptive control that the
information collected before a commitment limits what a safe controller can
gain. Our lower bound starts with such a change of measure, at the first use
of an unsafe probe. What we add is the price of such gating in
identification, where the response law carries both the risk and the
evidence: for finitely many robustly identifiable preferences and a budget
of expected violations, the exact first-order constant and procedures
that approach it.

\textbf{Inference with a wrong model.}
Posteriors under misspecification concentrate on the KL projection of the
truth \citep{berk1966limiting}, also when actions shape the
data \citep{esponda2021asymptotic,fudenberg2021limit}; signs of expected
log-likelihood ratios decide where beliefs converge
\citep{bohren2021learning,frick2023belief}, and adaptive designs can amplify
the bias \citep{sloman2022characterizing}.
Theorem~\ref{thm:regimes} shares this sign logic and adds
history-dependent probing rules, time-uniform finite-sample bounds, and the
case in which the rule decides. Appendix~\ref{app:related}
extends this section.

\section{Safe Probes and Their Information Rate}
\label{sec:setting}

\textbf{Probes, responses, and beliefs.}
A partner has one of $M$ candidate preferences
$\Theta=\{\theta_1,\dots,\theta_M\}$; the true one, $\theta_i$, is unknown to
the learner. In encounter $t$ the learner announces a \emph{probe} $u_t$, a
course of action that it commits to and that the partner sees, from a finite
set $\cU$, and observes the partner's response $Y_t$. Probes are chosen
adaptively: $u_t$ depends on the history
$h_t=(u_1,Y_1,\dots,u_{t-1},Y_{t-1})$ and on internal randomization, and not
on the preference. The partner responds according to its preference and does
not adapt across encounters: given $h_t$ and $u_t$, the response $Y_t$ has
law $P_i^{u_t}$, where $P_k^u$ is the \emph{response law} of partner
$\theta_k$ to probe $u$. $\P_i$ and $\E_i$ refer to the law of probes and responses
when the true preference is $\theta_i$. The learner holds a behavioral model
$\hP_k^u$ of each response law, with density $\hp_k^u$, and updates a
full-support prior $\hb_0$ to the posterior
$\hb_t(k)\propto\hb_0(k)\prod_{s\le t}\hp_k^{u_s}(Y_s)$. The model is
\emph{exact} if $\hP_k^u=P_k^u$ for all $k$ and $u$, written $\hP=P$. A
\emph{probing rule} selects the probes, and a \emph{procedure} adds a stopping
time and a returned preference. Appendix Table~\ref{tab:notation} lists the notation.

\textbf{Running example: the bottleneck game.}
Two agents pass a shared bottleneck in four steps, each choosing Wait (W) or
Advance (A). Entering together is a conflict, the only source of loss: it ends
adversely with probability $0.25$ (loss $1$) and is otherwise resolved (loss
$0.25$). A probe is one of the 16 four-step commitments, such as AWAW. The
\ifarxiv
partner sees the whole commitment and plays a noisy best response, a logit
of its action values with rationality $\beta=2$; the response is its
trajectory, and its preference $\rho\in\{0.5,1,2,4\}$ is the weight it puts on
conflict relative to delay.
\fi

\textbf{Safety.}
A probe is admissible against a partner if its tail risk and its cost in task
value stay within declared budgets. Probe $u$ against partner $\theta_k$
produces a random loss $L_k^u\in[0,L_{\max}]$ and an expected task value
$J_k(u)$ for the learner. Let $\alpha$ be a tail level, $c$ a risk budget,
$\eps$ a task budget, and $J_k^{\mathrm{ref}}=\max_{u'\in\cU}J_k(u')$ the
reference value. The probes that are admissible against $\theta_k$ form the
\emph{type-wise} set
\[
\cU^k(c,\eps)=\bigl\{u:\ \CVaR_\alpha(L_k^u)\le c,\
[J_k^{\mathrm{ref}}-J_k(u)]_+\le\eps\bigr\},
\]
where the conditional value-at-risk $\CVaR_\alpha$ is the mean of the worst
$1-\alpha$ fraction of losses \citep{rockafellar2000optimization}.
The learner does not know the true partner's type-wise set, so until
the partner is identified a probe must be admissible against every
candidate. This gives the \emph{robust} set
$\cR=\cU(c,\eps)=\bigcap_{k}\cU^k(c,\eps)$, whose probes we call robustly safe.
Encounter $t$ is a \emph{violation} if $u_t\notin\cU^i(c,\eps)$: the chosen
probe is unsafe against the true partner, whatever the loss.

\textbf{Information rate.}
One response to probe $u$ carries, on average, $\KL(P_i^u\Vert P_j^u)$ nats of
evidence against the alternative $\theta_j$. The learner may mix probes
according to a \emph{design} $q$, a distribution over probes, and the
alternative that is hardest to rule out sets the pace. For a nonempty probe
set $\cV\subseteq\cU$ with designs $\Delta(\cV)$, the
\emph{available-information rate} is therefore
\[
\Gamma_i(\cV)=\max_{q\in\Delta(\cV)}\ \min_{j\ne i}\
\E_{u\sim q}\bigl[\KL(P_i^u\Vert P_j^u)\bigr],
\]
with $\Gamma_i(\emptyset)=0$. We write
$\Gamma_i(c,\eps)=\Gamma_i(\cU(c,\eps))$ for the \emph{robust rate} and
$\Gtype_i(c,\eps)=\Gamma_i(\cU^i(c,\eps))\ge\Gamma_i(c,\eps)$ for the
\emph{type-wise rate}, the rate of an oracle learner that knows the true
partner's type-wise set but not its preference.

The rate bounds the stopping time $\tau$ of every \emph{$\delta$-correct}
procedure, one that returns the true preference
with probability at least $1-\delta$ under every candidate; $\delta$ is the
\emph{error level}.

\begin{proposition}[Information lower bound]
\label{prop:lower_bound}
Let $\delta<1/2$. Every $\delta$-correct procedure that selects its probes
from $\cV$ satisfies $\E_i[\tau]\ge\kl(1-\delta,\delta)/\Gamma_i(\cV)$, where
$\kl(a,b)=a\log\frac ab+(1-a)\log\frac{1-a}{1-b}$.
\end{proposition}

\ifarxiv
This is the change-of-measure bound of sequential testing
\citep{chernoff1959sequential,kaufmann2016complexity} applied to the probes in
$\cV$; since $\kl(1-\delta,\delta)\sim\log(1/\delta)$, costs below are in
units of $\log(1/\delta)$. If
\fi $\Gamma_i(c,\eps)=0$, some alternative responds to every robustly
safe probe exactly as $\theta_i$ does, and no procedure confined to the
robust set identifies the preference.

\textbf{In the example, robust safety costs a hundredfold.}
Take $\alpha=0.9$, $\eps=1$, $c=0.4$, and the initial state where the
\ifarxiv
learner starts one step ahead. The robust set holds 4 of the 16
commitments, those that begin AA, with which the learner clears the
bottleneck before the partner can reach it; the type-wise set of the most
conflict-averse partner ($\rho=4$) holds 11.
\fi For this partner the robust rate
is $0.000823$ and the type-wise rate $0.0832$ per encounter, so at
$\delta=0.01$ the bound of Proposition~\ref{prop:lower_bound} is $5{,}472$
encounters on the robust set and $54$ on the type-wise set
(closed-form instance: Appendix~\ref{app:analytic}). The gap holds at every
budget $c\in[0.10,0.50]$ and vanishes for $\rho=0.5$; across 216 variants of
the game's parameters and initial state, the largest ratio of the two rates
is at least 2 in 199 and at least 10 in 64 (Appendix~\ref{app:game_coupling}).
\label{sec:exp_safety}

\textbf{Stopping.}
With an exact model, likelihood-ratio thresholds give frequentist guarantees
for every way of choosing probes. Let
$\ell_t(k)=\sum_{s\le t}\log\hp_k^{u_s}(Y_s)$ and
$\kappa_0=(1-\hb_0(i))/\hb_0(i)$.

\begin{proposition}[$\delta$-correct stopping]
\label{prop:delta_correct}
Let $\hP=P$ and $\delta,\delta'\in(0,1)$. Under every probing rule
and true preference, (i)~stopping when
$\max_k\min_{j\ne k}[\ell_t(k)-\ell_t(j)]\ge\log((M-1)/\delta)$ errs with
probability at most $\delta$, and (ii)~stopping when
$\max_k\hb_t(k)\ge1-\delta'$ errs with probability at most
$\kappa_0\,\delta'/(1-\delta')$; both return the maximizing $k$.
\end{proposition}

Both parts are standard. Confident conclusions use (ii) with
$\delta'=0.05$: for $M=4$ and a uniform prior, $\kappa_0=3$ and the error is
at most $0.158$. Neither survives misspecification
(Appendix~\ref{app:delta_correct} reruns two studies under (i)).

\textbf{Probing rules.}
On a given safe set, the baseline \emph{Safe-ID} applies the
information-gain rule of active preference learning: it selects the probe with
the largest expected information gain under the learner's posterior and model.
\emph{Safe-TaS} is track-and-stop \citep{garivier2016optimal}: it tracks the
design that attains $\Gamma_k$ for the current maximum-likelihood preference,
with forced exploration, and stops by the rule of
Proposition~\ref{prop:delta_correct}(i). \emph{Uniform} probing draws from the
\ifarxiv
safe set at random. With the exact model and finite, full-support
responses, Safe-TaS on $\cV$ attains Proposition~\ref{prop:lower_bound} to
first order if $\Gamma_i(\cV)>0$ (Theorem~\ref{thm:attain}(a)); in 20
configurations of the game it stops within $1.38$ times the bound at
$\delta=10^{-8}$ and $3.58$ times at $\delta=0.1$, with error at most
$\delta$ (Appendix~\ref{app:game_tas}).
\fi

\section{The Safety--Information Frontier}
\label{sec:coupling}
\label{sec:unlocking}

\ifarxiv
How much of the type-wise rate can a learner recover by tolerating a few
violations? When the response laws are mutually absolutely continuous, as for
soft-rational partners, a learner that never uses a probe unsafe against the
true partner is confined to the robust set
(Proposition~\ref{prop:as_safe}); one that tolerates a few violations can
let evidence unlock probes. We give the optimal trade-off for an exact model
($\hP=P$). In this section the budgets $(c,\eps)$ are fixed, and we write
$\cU^k=\cU^k(c,\eps)$, $\Gamma_i=\Gamma_i(\cR)$, and
$\Gtype_i=\Gamma_i(\cU^i)$.
\fi

\textbf{Risk and information are coupled.}
In strategic probing the partner's response produces the loss. Write
$r_k(u)=\CVaR_\alpha(L_k^u)$ for the risk of $u$ against $\theta_k$.

\begin{assumption}[Loss generated by the response]
\label{ass:loss}
For every probe $u$, the conditional law of the loss $L_k^u\in[0,L_{\max}]$
given the response $Y\sim P_k^u$ is the same for every $k$: the loss is a
function of the response and of noise whose law does not depend on the
preference.
\end{assumption}

The bottleneck game satisfies the assumption. Under it, the risk gap
$|r_i(u)-r_j(u)|$ is at most $L_{\max}/(1-\alpha)$ times the total-variation
distance $\TV(P_i^u,P_j^u)$ (Lemma~\ref{lem:risk_gap}), so by Pinsker's
inequality:

\begin{corollary}[What the robust risk constraint removes]
\label{cor:excluded}
A probe safe against the true partner and too risky against another separates
the two: if $u\in\cU^i(c,\eps)$ and $r_j(u)>c$, then
$\KL(P_i^u\Vert P_j^u)\ge2((1-\alpha)(r_j(u)-c)/L_{\max})^2>0$.
\end{corollary}

With costs independent of the hypothesis
\citep{chernoff1959sequential,nitinawarat2013controlled}, every type-wise set
would equal the robust set; here the preference shapes the
response that produces the loss. The probes the risk constraint removes from the
robust set are thus informative; the question is when evidence brings
them back.

\textbf{Three safety requirements.}
Under every candidate preference, a procedure may be required to commit
(i)~no violation almost surely, (ii)~a violation with probability at most
$v$, or (iii)~at most $v$ violations in expectation. Requirement (iii)
implies (ii) by Markov's inequality and is (i) when $v=0$. We adopt (iii):
for $v\ge0$, $T_i^\star(\delta,v)$ is the infimum of $\E_i[\tau]$ over
$\delta$-correct procedures whose expected number of violations is at most
$v$ under \emph{every} preference, because the learner does not know which
one is true. Without violations, Proposition~\ref{prop:lower_bound} on $\cR$
then bounds the cost.

\subsection{The Gated Allocation Problem}
\label{sec:gated}

Let the violation budget vanish with the error level, $v=\delta^{\zeta}$ with a \emph{budget exponent} $\zeta\ge0$:
$\zeta=0$ is a fixed budget, $\zeta=1$ makes violations as rare as errors,
and $\zeta=\infty$ forbids them.

\textbf{From a budget to gates.}
Say that probe $u$ \emph{endangers} $\theta_k$ if $u\notin\cU^k$. Its first
use is a violation under $\theta_k$ and must have probability at most
$\delta^{\zeta}$, so the learner can afford $u$ only once its data are
about $\delta^{-\zeta}$ times likelier under the truth than under
$\theta_k$: $u$ stays locked until the evidence against $\theta_k$ reaches
$\zeta\log(1/\delta)$, while the decision needs $\log(1/\delta)$ against
every alternative. With several alternatives, evidence against one can unlock
a probe that separates another, so the schedule must be
planned. Fix the truth $\theta_i$, write
$D_j(u)=\KL(P_i^u\Vert P_j^u)$, let $N(u)$ be the preferences
$u$ endangers, and measure time and evidence in units of $\log(1/\delta)$.

\begin{definition}[Gated value]
\label{def:gated}
For a gate level $a\ge0$, $V_i(a)$ is the smallest $T\ge0$ for which there is
a measurable path of designs $q:[0,T]\to\Delta(\cU^i)$ whose evidence
$x_j(t)=\int_0^t\sum_uq_s(u)D_j(u)\,ds$ satisfies, for almost every $t$,
\begin{align*}
&q_t(u)>0\ \Rightarrow\ x_j(t)\ge a\ \ \forall j\in N(u)&&\text{(gates)},\\
&x_j(T)\ge1\ \ \forall j\ne i&&\text{(targets)}.
\end{align*}
$V_i(a)=\infty$ if there is none, and $V_i(\infty)=\sup_aV_i(a)$.
\end{definition}

$V_i(a)$ is the length of the fastest schedule when every gate stands at
level $a$; some optimal path has at most $M$ constant phases
(Lemmas~\ref{lem:gated_basic} and~\ref{lem:gated_control}). If $\Gamma_i>0$,
$V_i$ is finite, continuous, nondecreasing, and piecewise linear, with
$V_i(0)=1/\Gtype_i$, $V_i(a)=1/\Gamma_i$ above a threshold, and
$V_i(a)\le a/\Gamma_i+(1-a)/\Gtype_i$ on $[0,1]$
(Lemma~\ref{lem:gated_basic}).

\begin{theorem}[Safety--information frontier]
\label{thm:frontier}
Let the model be exact, let every response set be finite and every response
law give every response positive probability
(Assumption~\ref{ass:finite}), and let every preference be robustly
identifiable: $\Gamma_k>0$ for every $k$. Let
$v_\delta\in[0,\bar v]$ for a constant $\bar v$, and
$\zeta_\delta=\max\{0,\log(1/v_\delta)\}/\log(1/\delta)\in[0,\infty]$. For
all $i$,
\[
\lim_{\delta\to0}\ \Bigl|\frac{T_i^\star(\delta,v_\delta)}{\log(1/\delta)}
-V_i(\zeta_\delta)\Bigr|=0 .
\]
In particular, $T_i^\star(\delta,\delta^{\zeta})/\log(1/\delta)\to
V_i(\zeta)$ for every $\zeta\in[0,\infty]$. Moreover, for every
$\xi\in(0,1/2)$, scheduled unlocking with exploration share $\xi$ (defined
below), a procedure that does not depend on $i$, is $\delta$-correct, commits at most
$v_\delta$ violations in expectation under every preference, and satisfies,
for every $i$,
\[
\limsup_{\delta\to0}\Bigl(\frac{\E_i[\tau]}{\log(1/\delta)}
-\frac{1+\xi}{1-\xi}\,V_i(\zeta_\delta+\xi)\Bigr)\le0 .
\]
\end{theorem}

\ifarxiv
\textbf{Reading the theorem.}
With a budget of $\delta^{\zeta}$ expected violations, the fastest
$\delta$-correct learner needs about $V_i(\zeta)\log(1/\delta)$ encounters,
and scheduled unlocking, which does not know the truth, comes arbitrarily
close as $\xi\to0$. At $\zeta=0$ every gate is open from the start, and
$V_i(0)=1/\Gtype_i$ is the value of the static max-min design of pure
exploration on $\cU^i$ \citep{garivier2016optimal}; the gates turn this
design into a path of up to $M$ phases. For a fixed budget $v$ the optimal
constant jumps from $1/\Gtype_i$ (any $v>0$) to $1/\Gamma_i$ ($v=0$)
(Corollary~\ref{cor:discontinuity}); letting the budget shrink as
$\delta^{\zeta}$ fills the jump with a continuous curve. At the
\fi
fixed-budget end Theorem~\ref{thm:violation_budget} gives a non-asymptotic
version of the lower bound (Appendix~\ref{app:proofs_coupling}).
For $v_\delta\to0$, requirement (ii) gives the same frontier: the lower
bound then needs only (ii), and the procedure meets both
(Remark~\ref{rem:any_violation}).

\ifarxiv
\textbf{Proof idea.}
The lower bound makes the gate argument exact by a change of measure at the
first use of each unsafe probe, which is chosen before its response is seen,
and a martingale bound turns evidence into a path of the gated problem; no
identifiability assumption is needed (Theorem~\ref{thm:gated_lower}).

\textbf{Scheduled unlocking.}
Its core is the \emph{plausible-set rule} with level $\delta_s$: probe only
within $\cU_t=\bigcap_{\theta_k\in\Theta_t}\cU^k$, the probes safe against
every preference still plausible, where $\Theta_t$ holds the preferences
whose log-likelihood after $t$ encounters is within $\log(M(t+1)^2/\delta_s)$
of the largest. Whatever the rule within $\cU_t$, it commits at most
$(\pi^2/6)\,\delta_s$ violations in expectation under every preference
(Proposition~\ref{prop:plausible}). Scheduled unlocking sets
$\delta_s=6\min\{v_\delta,1\}/\pi^2$ (for $v_\delta=0$ it probes $\cR$ only),
stops by the rule of Proposition~\ref{prop:delta_correct}(i), and in each
encounter (i)~with probability $\xi$ draws a probe uniformly from $\cR$, so
that under robust identifiability the maximum-likelihood preference settles
on the truth; (ii)~otherwise it plays the current phase of an optimal path of
the gated problem for that preference, computed offline with gate level
about $(\zeta_\delta+\xi)/(1-\xi)$ and target $(1+\xi)/(1-\xi)$ instead of
$\zeta_\delta$ and $1$, or a uniform probe from $\cR$ if the phase is not yet
supported in $\cU_t$. The share $\xi$ and the raised levels produce the
factor $(1+\xi)/(1-\xi)$ and the argument $\zeta_\delta+\xi$ in
Theorem~\ref{thm:frontier}. With high probability likelihood ratios remove
from $\Theta_t$ every preference a phase endangers before the phase begins,
so each phase is supported in $\cU_t$ when it starts
(Theorem~\ref{thm:gated_upper}; Appendix~\ref{app:gated_upper} states the
procedure in full).
\fi

\subsection{Evidence Has Two Roles}
\label{sec:two_roles}

Evidence against $\theta_j$ counts toward the decision and opens the gates of
the probes that endanger $\theta_j$. With $M=2$ the roles
coincide, and the frontier interpolates its ends:

\begin{proposition}[Two preferences]
\label{prop:binary}
Let $M=2$, let the responses be finite with full support
(Assumption~\ref{ass:finite}), and let $\Gamma_1>0$. Then
$V_1(\zeta)=\zeta/\Gamma_1+(1-\zeta)/\Gtype_1$ for $\zeta\in[0,1]$ and
$V_1(\zeta)=1/\Gamma_1$ for $\zeta\ge1$. Moreover, there is a constant $c_0$ that depends only on
the instance such that for all $\delta<1/2$ and $\zeta\in[0,1]$, every $\delta$-correct procedure
with at most $\delta^{\zeta}$ violations in expectation under both
preferences satisfies $\E_1[\tau]\ge V_1(\zeta)\log(1/\delta)-c_0$.
\end{proposition}

\textbf{With three preferences the roles separate.}
Let the alternatives to $\theta_i$ be $\theta_a$ and $\theta_b$, let $u_a$
and $u_b$ be robust probes and $p$ a probe that endangers $\theta_a$ only,
and let $(D_a(u),D_b(u))$ be $(1,0)$ for $u_a$, $(0,\gamma)$ for $u_b$, and
$(\eta,1)$ for $p$, with $0<\eta<1$ and $0<\gamma<1$. The response produces the
risk, so a probe that the risk constraint excludes under $\theta_a$ but not
under $\theta_i$ separates the two: $\eta>0$ (Corollary~\ref{cor:excluded}).
Then $1/\Gtype_i=2-\eta$, $1/\Gamma_i=1+1/\gamma$, and
\[
V_i(\zeta)=\min\bigl\{1+\max\{\zeta,\,1-\eta\},\ 1+1/\gamma\bigr\}.
\]
Before the gate of $p$ opens, only $u_a$ supplies evidence against
$\theta_a$; once that evidence reaches $\zeta$, $p$ supplies the rest. Hence
a vanishing budget can be free at first order: for $\zeta\le1-\eta$ the frontier equals its
fixed-budget end. The frontier need not reach its zero-violation end at
$\zeta=1$: for $1<\zeta<1/\gamma$ the optimal path collects more evidence
against $\theta_a$ than the decision needs, only to unlock $p$. And the ends
do not determine the frontier: a two-preference problem with the same two
rates has $V(\zeta)=2-\eta+\zeta(1/\gamma+\eta-1)$ on $[0,1]$, larger at
$\zeta=1$ by the factor $(1+1/\gamma)/2$. Appendix~\ref{app:gated_examples}
derives $V_i$ and treats $\eta=0$ (the task constraint gates $p$) and other
gate maps.

\textbf{Planning matters.}
The plausible-set rule with Safe-TaS on $\cU_t$ (\emph{myopic unlocking}) is
first-order optimal for fixed budgets (Theorem~\ref{thm:attain}(b)), but it
does not choose which gate to open: in a fluid model of the example it
completes at the interpolation $\zeta/\Gamma_i+(1-\zeta)/\Gtype_i$ for
$\zeta\le1$, against $V_i(\zeta)=1+\max\{\zeta,1-\eta\}$
\ifarxiv
(Proposition~\ref{prop:myopic}). Computing the path is hard in general: given
the sets $N(u)$ and a rational matrix of divergences, deciding
\fi whether $V_i(\zeta)\le\vartheta$ is NP-complete for
every fixed rational $\zeta\in(0,1]$; for nested type-wise sets, as in the
example, $M$ linear programs suffice (Appendix~\ref{app:gated_hard}).

\section{Misspecification: Two Signs Decide}
\label{sec:adaptive}

\ifarxiv
The second bottleneck changes the question: not how fast the learner stops,
but whether its posterior concentrates on the true preference at all. The
probe set $\cV$ is given and safe, and the likelihood is misspecified
(Sections~\ref{sec:joint} and~\ref{sec:exp_joint} treat safe sets built from
a wrong model).
\fi With a model $\hP\ne P$, the response to probe
$u$ moves the log-odds of $\theta_i$ against $\theta_j$ by
$\log(\hp_i^u(Y)/\hp_j^u(Y))$, whose mean under $\theta_i$ is
\begin{align*}
\Delta_{ij}(u)&=\E_{Y\sim P_i^u}\!\Bigl[\log\frac{\hp_i^u(Y)}{\hp_j^u(Y)}\Bigr]\\
&=\KL(P_i^u\Vert\hP_j^u)-\KL(P_i^u\Vert\hP_i^u).
\end{align*}
Unlike a KL divergence, $\Delta_{ij}(u)$ can be negative: the probe then moves
belief toward $\theta_j$ although the partner is $\theta_i$. A learner that
assumes the wrong rationality level, for example, can read how consistently
the partner responds as evidence about what it prefers. With the exact model,
$\Delta_{ij}(u)=\KL(P_i^u\Vert P_j^u)\ge0$. The \emph{learned-evidence rate}
$\tG_i$ is the available-information rate with $\Delta_{ij}$ in place of the
KL divergence, and $m_i$ is the worst single probe's evidence:
\begin{align*}
\tG_i(\cV)&=\max_{q\in\Delta(\cV)}\ \min_{j\ne i}\ \E_{u\sim q}[\Delta_{ij}(u)],\\
m_i(\cV)&=\min_{u\in\cV}\ \min_{j\ne i}\ \Delta_{ij}(u)\ \le\ \tG_i(\cV).
\end{align*}
We assume that the log-likelihood ratios $\log(\hp_i^u/\hp_j^u)$ are
$\sigma$-sub-Gaussian under $P_i^u$ (Assumption~\ref{ass:subgaussian}), as
holds on every finite response space under a full-support model.

\begin{theorem}[Three regimes of learned evidence]
\label{thm:regimes}
Let $\theta_i$ be the true preference, fix a probe set $\cV$, and let
Assumption~\ref{ass:subgaussian} hold, and let $q_T$ be the empirical
distribution of the probes used up to encounter $T$. For all
$\delta,\delta'\in(0,1)$, with constants $c_\delta$ and $c'_\delta$ that grow
polynomially in $1/\delta$ and a constant $c''$ that depends on neither:
\begin{enumerate}[label=(\alph*)]
\item \textbf{Every rule fails.} If $\tG_i(\cV)<0$, then under every
adaptive probing rule on $\cV$, with probability at least $1-\delta$,
$\hb_T(i)\le c_\delta e^{-|\tG_i(\cV)|T/2}$ for all $T\ge1$, and
$\limsup_T\frac1T\log\hb_T(i)\le\tG_i(\cV)$ almost surely.
\item \textbf{Every rule succeeds.} If $m_i(\cV)>0$, then under every
adaptive probing rule on $\cV$, with probability at least $1-\delta$,
$1-\hb_T(i)\le c'_\delta e^{-m_i(\cV)T/2}$ for all $T\ge1$, and the
probability that the posterior ever puts mass $1-\delta'$ on a wrong
preference is at most $c''(\delta'/(1-\delta'))^{2m_i(\cV)/\sigma^2}$.
\item \textbf{In between, the rule decides.} Let
$e_T=\min_{j\ne i}\E_{u\sim q_T}[\Delta_{ij}(u)]$. Under every probing rule,
almost surely, $\hb_T(i)\to1$ on $\{\liminf_Te_T>0\}$ and $\hb_T(i)\to0$ on
$\{\limsup_Te_T<0\}$. If $m_i(\cV)<0<\tG_i(\cV)$, both outcomes occur: the
stationary design that attains $\tG_i(\cV)$ gives $\hb_T(i)\to1$, and
repeating a probe $u_0$ with $\min_{j\ne i}\Delta_{ij}(u_0)<0$ gives
$\hb_T(i)\to0$.
\end{enumerate}
\end{theorem}

The proof (Appendix~\ref{app:proofs_adaptive}, which also gives the
constants and treats the boundary cases $\tG_i=0$ and $m_i=0$) rests on two
facts: an exponential supermartingale and Ville's inequality
\citep{ville1939etude} control the centered log-odds uniformly in time under
any probing rule, and the empirical distribution $q_T$ of any probe sequence
is itself a design on $\cV$, so
$\min_{j}\sum_{t\le T}\Delta_{ij}(u_t)\le T\,\tG_i(\cV)$, also in expectation
(Proposition~\ref{prop:expectation}).

\textbf{Reading the regimes.}
Regime (a) is information without usable evidence: even if $\Gamma_i(\cV)>0$, the
posterior abandons the truth under every probing rule. A
uniformly small model error leads to regime (b): it holds whenever every
probe in $\cV$ separates every alternative in KL divergence by more than
twice the largest error of a model log-density
(Lemma~\ref{lem:small_error}). In regime (c) the quantity to design for is
$\tG_i$, but the signs and the $\tG_i$-optimal design require the true
response laws; Section~\ref{sec:joint} gives a deployable rule.

\section{Joint Inference over a Candidate Set}
\label{sec:joint}

The results so far use
the true response laws in two places, the safe set and the likelihood. Suppose
instead that the learner's model is correct up to a parameter $b$, such as the
partner's rationality or a dynamics parameter, for which the designer supplies
a finite candidate set $\cB$. For each preference $\theta_k$ and each
candidate value $b\in\cB$ the learner has a response model $\hP_{k,b}^u$. It
puts a full-support prior on $\Theta\times\cB$ and updates it to the joint
posterior $\hb_t(k,b)$, whose marginal $\hb_t(\theta_k)=\sum_b\hb_t(k,b)$ is
its belief about the preference; $\ell_t(k,b)$ are the joint log-likelihoods.
Let $\cU^{k,b}(c,\eps)$ be the type-wise set computed under model $(k,b)$, and
let $K=(M-1)|\cB|$ be the number of alternatives. The set of probes that every
candidate model predicts to be safe, and the available-information rate when
the alternatives range over every candidate parameter, are
\begin{align*}
\cU_\cB(c,\eps)&=\textstyle\bigcap_{k}\bigcap_{b\in\cB}\cU^{k,b}(c,\eps),\\
\Gamma_i^{\cB}(\cV)&=\max_{q\in\Delta(\cV)}\ \min_{j\ne i,\,b'\in\cB}\
\E_{u\sim q}\bigl[\KL(P_i^u\Vert\hP_{j,b'}^u)\bigr].
\end{align*}
\emph{Joint inference} probes within $\cU_\cB$, updates the joint posterior,
and stops on a joint likelihood ratio (Appendix
Algorithm~\ref{alg:joint}). It uses the candidate models only.

\begin{theorem}[Joint inference when $\cB$ contains the truth]
\label{thm:joint}
Suppose that for some $b^\star\in\cB$ the candidate model is exact,
$\hP_{k,b^\star}^u=P_k^u$, and predicts the true risk and task value, for all
$k$ and $u$. Let $\theta_i$ be the true preference.
\begin{enumerate}[label=(\alph*)]
\item \textbf{Safety.} $\cU_\cB(c,\eps)\subseteq\cU(c,\eps)$: a probing rule
confined to $\cU_\cB$ commits no violation under any preference.
\item \textbf{Consistency.} If a probing rule almost surely uses every probe
of a set $\cV$ at least $n(T)\to\infty$ times by encounter $T$ and
$\Gamma_i^\cB(\cV)>0$, then $\hb_T(\theta_i)\to1$ almost surely, and
$1-\hb_T(\theta_i)$ decays exponentially in $n(T)$ with high probability
(Appendix~\ref{app:proofs_joint}).
\item \textbf{Stopping.} Let $\hat k$ maximize $\max_b\ell_t(k,b)$. Stopping when
$\min_{j\ne\hat k}[\max_b\ell_t(\hat k,b)-\max_b\ell_t(j,b)]\ge\log(K/\delta)$
and returning $\theta_{\hat k}$ errs with probability at most $\delta$.
\item \textbf{Price.} For $\delta<1/2$, any procedure on $\cV$ that returns
the true preference with probability at least $1-\delta$ under every model in
$\Theta\times\cB$ satisfies $\E_{i,b^\star}[\tau]\ge\kl(1-\delta,\delta)/\Gamma_i^\cB(\cV)$, and
$\Gamma_i^\cB(\cV)\le\Gamma_i(\cV)$.
\end{enumerate}
\end{theorem}

Parts (a), (c) and (d) adapt robust safe sets \citep{berkenkamp2017safe}
and composite-hypothesis testing
\citep{deshmukh2019sequential,kaufmann2021mixture}; the theorem uses one
candidate set for both. A larger candidate set is more likely to contain
the true parameter, and then it can pay twice, in probes, since $\cU_\cB\subseteq\cU$, and
in rate, since $\Gamma_i^\cB\le\Gamma_i$. When $\cB$ misses the true parameter, the joint model is one more
misspecified model, to which Theorem~\ref{thm:regimes} applies
\ifarxiv
(Corollary~\ref{cor:offgrid}). Proposition~\ref{prop:offgrid} keeps part of
the theorem under two conditions: under a \emph{fit condition}, one candidate
value fitting the true laws on every probe better than every model of another
preference fits them on any probe, the posterior concentrates on the true
preference under every probing rule, and a budget \emph{margin} keeps
$\cU_\cB$ safe; neither restores the $\delta$-correct stopping of part~(c).

With finite, full-support responses, joint Safe-TaS attains the bound of
part~(d) to first order if $\Gamma_i^\cB(\cU_\cB)>0$
(Theorem~\ref{thm:attain}(c)). Theorem~\ref{thm:joint} covers the
zero-violation end: its learner probes within $\cU_\cB$ and never unlocks. A joint plausible-set
rule, which unlocks probes as pairs $(k,b)$ are ruled out, is tested only
empirically (Section~\ref{sec:exp_frontier}).
\fi

\section{Experiments}
\label{sec:experiments}

\ifarxiv
The experiments test what the theorems leave open: whether the first-order
frontier matters at practical error levels (Section~\ref{sec:exp_frontier}),
whether the two signs predict where a fixed misspecified model fails across
environments (Section~\ref{sec:exp_sign}), and whether joint inference
repairs it, also beyond its assumptions (Section~\ref{sec:exp_joint}).

\textbf{Key details.}
The game is the bottleneck game of Section~\ref{sec:setting} with
$\alpha=0.9$ and $\eps=1$, whose response laws are computed exactly, from a
symmetric initial state and one where the learner starts one step ahead. A
misspecified model differs from the truth in one component (two or three
where stated): the partner's rationality $\beta$, a contamination rate (the
weight of uniform noise the model adds to the partner's actions), the
conflict probability, or, as a stress test, a warp of preference values
(Appendix~\ref{app:game}). With a fixed misspecified model the learner
probes the true robust set; only its reading of responses changes. In
highway merging (HighwayEnv \texttt{merge-v1},
\citealp{leurent2018environment}), the learner announces one of 12 four-step
speed commitments to a merging partner with one of four reward vectors
(Appendix~\ref{app:highway}). A candidate set is a grid over misspecified
components. A configuration fixes the initial state, budgets, true
preference and model; a run is one seed of it, and its \emph{confident
conclusion} is the first preference to reach posterior $0.95$. Most studies
were registered: after a pilot, the predictions and their pass criteria were
fixed by hash before a confirmatory run on fresh draws
(Appendix~\ref{app:replications}).
\fi

\subsection{The Frontier in the Bottleneck Game}
\label{sec:exp_frontier}

\begin{figure}[t]
\centering
\includegraphics[width=\columnwidth]{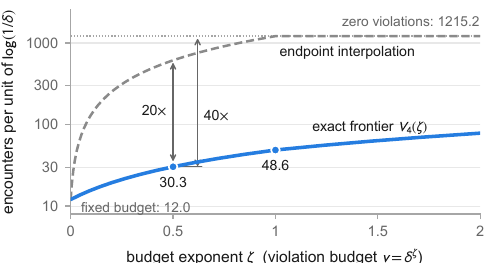}
\caption{The exact frontier lies far below the interpolation of its ends
(bottleneck game, $c=0.4$, $\rho=4$). Solid: the gated value $V_4(\zeta)$ of
\ifarxiv
Theorem~\ref{thm:frontier} at budget $\delta^{\zeta}$; dashed: the
interpolation $\zeta/\Gamma_4+(1-\zeta)/\Gtype_4$, which a two-preference
problem with the same rates would attain (Proposition~\ref{prop:binary}).
\fi Both are exact asymptotic constants, not simulated stopping
times.}
\label{fig:frontier}
\end{figure}

\textbf{The frontier lies far below the interpolation.}
In the running example ($c=0.4$, $\rho=4$), forbidding violations costs
$1215.2$ encounters per unit of $\log(1/\delta)$ and a budget of
$\sqrt\delta$ costs $30.3$, 40 times less; the interpolation of the ends
gives 20 times the frontier (Figure~\ref{fig:frontier}), and
$2.9$ to $20$ times over the five pairs of $c\in\{0.25,0.4\}$ and preference
with $\Gtype_i>\Gamma_i$ (Appendix~\ref{app:game_frontier}). On the
optimal path a robust commitment first gathers evidence against the least
conflict-averse candidate up to its gate, unlocking commitments that
separate the others; gates open in order of conflict aversion.

\textbf{Unlocking pays at practical confidence levels.}
\label{sec:exp_unlock}%
At $\delta$ from $10^{-1}$ to $10^{-4}$ and budgets $\sqrt\delta$ and
\ifarxiv
$\delta$, myopic, scheduled, and closed-loop
unlocking (a heuristic that re-plans the path as evidence arrives) stop 3.9
to 16.5 times sooner than robust probing in the game.
\fi The fastest still needs 2.1 to 7.1 times the first-order value
$V_i(\zeta)\log(1/\delta)$: the constants of Figure~\ref{fig:frontier} are
\ifarxiv
asymptotic, not finite-sample speedups. On a three-preference instance
whose frontier stays at its fixed-budget end for $\zeta\le1$ (as for
$\eta=0$ in Section~\ref{sec:two_roles}), myopic unlocking saves
\fi at most 7\% of the encounters of
robust probing and closed-loop unlocking stops up to 3.7 times sooner. All five registered
\ifarxiv
predictions held. No run committed a violation, but one was possible in a
third of the unlocking settings, where $1{,}000$ runs without one bound its
probability only near $0.003$ (Appendix~\ref{app:game_frontier}).
\fi

\ifarxiv
\textbf{A misspecified likelihood makes unlocking unsafe.}
With a fixed misspecified likelihood, the plausible-set rule with
$\delta_s=0.05$ selects unsafe probes in up to 30.1\% of runs; a joint
version over a grid of the misspecified component never does. With the exact
likelihood it stops up to $44.9$ times sooner than Safe-TaS on the robust set
at $\delta=10^{-20}$ (Appendix~\ref{app:game_unlock}).
\fi

\begin{figure}[t]
\centering
\includegraphics[width=\columnwidth]{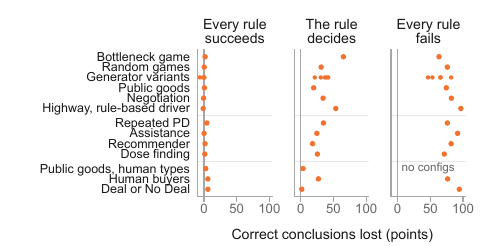}
\caption{The fixed model loses almost no correct conclusions where every rule succeeds and most where every rule fails.
\ifarxiv
Percentage points of runs with a correct confident conclusion that fixed-model Safe-ID loses against the exact model at each study's horizon, one dot per environment (the five generator variants share a row); a lost conclusion is wrong or absent, and a negative value is a gain; ``no configs'': the class is empty.
\fi Last block: partners fitted to or calibrated from human data \citep{katuscak2023drives,he2018decoupling,lewis2017deal}.}
\label{fig:class_summary}
\end{figure}

\subsection{The Two Signs Separate Success from Failure}
\label{sec:exp_sign}

We sort 230 configurations of initial state, budget, true preference, and
misspecified model by the sign conditions of Theorem~\ref{thm:regimes}.
Within $1{,}000$ encounters, fixed-model
\ifarxiv
Safe-ID reaches a wrong confident conclusion in 6.1\% of runs where every
rule succeeds (exact model: 3.0\%), 60.1\% where the rule decides, and 69.2\%
where every rule fails, against at most 5.7\% for the exact model (Appendix
Table~\ref{tab:classes}).
\fi

\textbf{Where the rule decides, information gain decides wrongly.}
\ifarxiv
On the 19 of these 25 rule-decides configurations that have a candidate grid
(Appendix Table~\ref{tab:probe_rules}), Safe-ID is
\fi
wrong in 59.7\% of runs, uniform probing in 37.7\%, and the oracle
$\tG_i$-optimal design in 13.5\%. The design that maximizes the true
information rate $\Gamma_i$ is wrong in 60.9\%: like Safe-ID, it favors
probes whose responses the model misreads.

\ifarxiv
\textbf{The regimes predict where the fixed model fails.}
The 17 environments are the game, random games and five variants of
their generator (Appendix~\ref{app:stress}), public goods with simulated and
with measured partner types, a negotiation, highway merging with a
rule-based driver, a repeated prisoner's dilemma, an assistance gridworld,
recommendation, dose finding, and two negotiations whose partners are built
from human logs (human buyers, Deal or No Deal; Appendix~\ref{app:class_summary}).
The fixed model loses at most 6.0 points of correct conclusions where every
rule succeeds, in all 17, and at least 46.6 where every rule fails, in each
of the 16 that have such configurations (Figure~\ref{fig:class_summary});
where the rule decides it loses 1.5 to 65.2. In Deal or No Deal it mostly
reaches no conclusion rather than a wrong one.
\fi
Registered predictions hold in 4 of 6 (public goods), 7 of 7 (highway),
5 of 7 (human buyers) and 60 of 65 in six further domains, 28 of 30 of them
for the generator variants.

\ifarxiv
\textbf{Success usually tracks the learned evidence more than the information.}
Across configurations, the fixed model's correct share has rank correlation
0.75 with $\tG_i$ and 0.44 with $\Gamma_i$ in random games, and 0.845 and
0.370 in highway merging (Appendices~\ref{app:random_games}
and~\ref{app:highway}). The registered margin of 0.1 was missed in
recommendation (0.049), the order reversed with measured public-goods types
($-0.089$ against $0.183$), and in simulated public goods the data do not
separate the two (Appendices~\ref{app:replications}
and~\ref{app:public_goods}).
\fi

\subsection{Joint Inference Restores Safety and Correctness}
\label{sec:exp_joint}

\textbf{In both environments, $\cU_\cB$ admits no unsafe probe}
(Theorem~\ref{thm:joint}(a)); with the grids of Appendix
Table~\ref{tab:safe_sets} it equals the true robust set, and wider grids
shrink it (Appendix~\ref{app:game_joint}). A safe set from one
\ifarxiv
misspecified model contains unsafe probes (28 of the 180 it admits over 32
configurations of the game); a
\fi
total-variation margin (Lemma~\ref{lem:cvar_stability}) removes them but empties it
in 24 of 32 game and 126 of 156 highway configurations.

\textbf{Joint inference errs nearly as rarely as the exact model.}
On the same 19 rule-decides configurations, joint inference
lowers confident wrong conclusions of Safe-ID from 59.7\% to 6.29\% (exact
model: 5.71\%) and raises correct ones from 28.6\% to 91.3\%; joint Safe-TaS
comes within a point of both values (Appendix Table~\ref{tab:probe_rules}).
Neither joint rule selected an unsafe probe in 13 distinct executions of
$200{,}000$ selections each.
\ifarxiv
On the 24 configurations with a grid where every rule fails, both lower wrong
conclusions from 86.9\% with the fixed model to at most 3.48\% (exact model:
3.04\%), and their correct share is within a point of the exact model's
(Appendix~\ref{app:game_joint}). Four standard remedies for a misspecified
likelihood (tempering, SafeBayes, a contaminated likelihood, and fitted
rationality) do not replace the grid:
\fi where every rule fails,
three leave the most probable preference wrong in at least 90.9\% of runs
(Appendix~\ref{app:baselines}).

\textbf{Joint inference corrects a wrong rationality, slowly.}
\label{sec:exp_highway}%
In highway merging, a rationality grid cuts wrong conclusions from 68.3\% to
2.9\% of runs. With it, or with true
rationality and an acceleration grid, learners need 330 and 152
encounters to match the exact model's correct share at 40
(Appendix Table~\ref{tab:joint_highway}; Theorem~\ref{thm:joint}(d)).

\textbf{Incomplete parameter coverage can defeat joint inference.}
With the true rationality off the grid, a 49-value grid spanning its range is
wrong in 3.6\% of runs (exact model: 3.4\%); grids above or below the truth
are wrong in 22.8\% to 29.0\%, and those above select unsafe probes. Two of
eight registered predictions of this study fail
(Appendix~\ref{app:offgrid_registered}). With two or three parameters wrong,
grids that omit one can admit unsafe probes and are wrong in 8.8\% to 57.1\%
of runs; the product grids are wrong in 4.25\% and 1.65\% (exact model:
3.63\%; Appendix~\ref{app:game_joint}).

\textbf{Outside the model family, both guarantees fail.}
For the rule-based driver, the $5\times5$ grid is wrong in 72.7\% of runs
where the rule decides or every rule fails, and joint learners select an
\ifarxiv
unsafe probe in 26.4\% to 34.4\% of runs; for human buyers, $\cU_\cB$
contains an unsafe probe in 18.1\% of the configurations where it is
nonempty
\fi
(Appendices~\ref{app:highway_oof} and~\ref{app:human_negotiation}).

\textbf{In negotiation, joint inference repairs only a wrong hazard.}
\label{sec:exp_negotiation}%
On the 41 negotiation configurations (Appendix~\ref{app:negotiation}) where
\ifarxiv
the rule decides or every rule fails and the breakdown probability (hazard)
is wrong, joint inference
\fi
lowers wrong conclusions from 27.5\% to 1.7\%; on the other 121, with a wrong
rationality or contamination, no probe is safe for every candidate, so it
cannot start. Two of seven registered predictions failed.

\section{Discussion and Limitations}
\label{sec:discussion}

\ifarxiv
\textbf{What the results give a designer.}
Return to the vehicle and the merging driver. With an exact model of the
driver, the vehicle can trade a budget of $\delta^{\zeta}$ expected
violations for speed, at a first-order cost of $V_i(\zeta)\log(1/\delta)$
encounters (Theorem~\ref{thm:frontier}). With a wrong model, the information
a probe carries no longer decides whether the vehicle learns; the signs of
the learned evidence do (Theorem~\ref{thm:regimes}). A grid over the model's
uncertain parameter that contains the driver's true value restores safety and
error control at a price in rate (Theorem~\ref{thm:joint}); a grid or model
family that misses the truth can lose them (Section~\ref{sec:exp_joint}).
\fi

\textbf{Off the grid, only part of Theorem~\ref{thm:joint} survives.}
Proposition~\ref{prop:offgrid} keeps posterior consistency and, with
tightened budgets, safety, but neither $\delta$-correct stopping nor a bound
on the stopping time, and its conditions involve the true laws, which the
learner cannot check. The fit condition held in 6 of $2{,}388$
configuration--grid pairs for the rule-based driver
(Appendix~\ref{app:highway_oof}) and in 63.8\% of the human-buyer
configurations with a nonempty $\cU_\cB$, where joint inference erred 3.75
points more often than the exact model, against 21.5 elsewhere
(Appendix~\ref{app:human_negotiation}); the margin left no probe for
either.

\textbf{A misleading model went undetected.}
Diagnostics computed from the learner's own data separate configurations with
$\tG_i\le0$ from the rest with AUROC at most $0.79$ and miss the preference
warp (Appendix~\ref{app:negative}).

\textbf{Scope.}
Theorem~\ref{thm:frontier} is a first-order statement as $\delta\to0$ for
an exact model, finite full-support responses, and robustly identifiable
preferences; we do not claim it under misspecification, where the
plausible-set rule can unlock unsafe probes. Preferences, probes, and candidate parameters are finite, and a partner that
adapts across encounters or conceals its preference is outside the model. Corollary~\ref{cor:excluded} covers the risk
constraint and not the task constraint. The game is small, so every rate is
exact; the highway study has two vehicles, a four-step horizon, and a proxy
loss for collisions; the human probes are observed openings, not
interventions. Learned response models, denser traffic, and continuous
preferences (Appendix~\ref{app:continuous}) are open.

\section*{Impact Statement}
This paper studies when an autonomous agent can safely learn the preferences
of a partner through interaction, and reports conditions under which such
learning is unsafe or misleading. The results are theoretical and are
validated in simulation and on public logs of human negotiations. We see no societal consequence that needs to be
highlighted beyond the safety considerations that are the subject of the
paper.

\bibliographystyle{icml2026}
\bibliography{iclr2027_conference,references_icml}

\clearpage
\onecolumn
\appendix

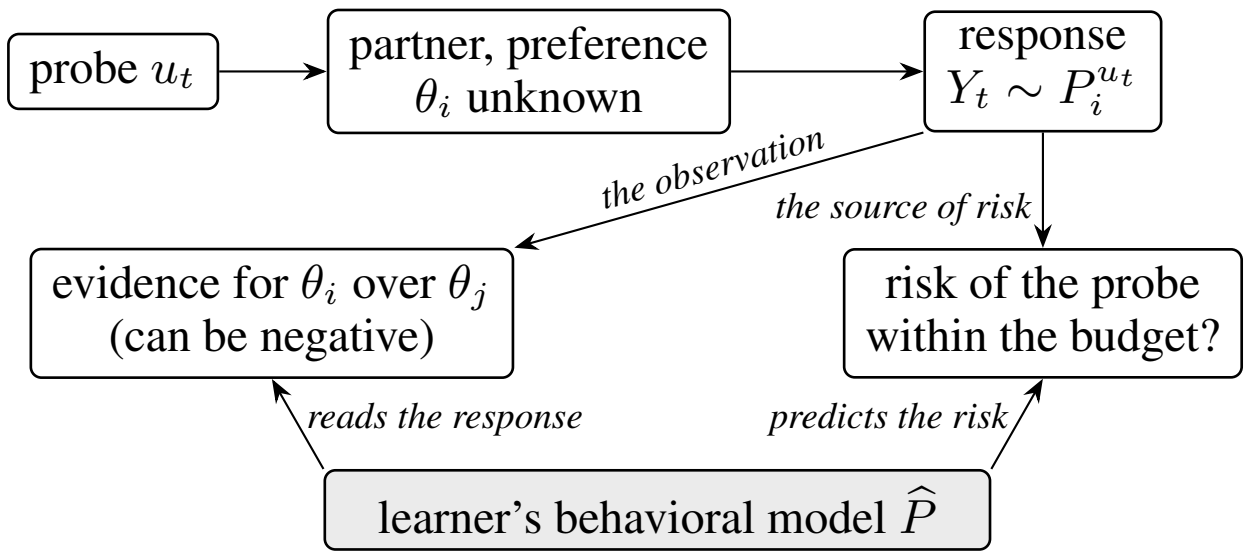
\begin{figure}[h]
\centering
\begin{tikzpicture}[font=\footnotesize, >={Stealth[length=4.5pt]},
  box/.style={draw, line width=0.5pt, rounded corners=2pt, align=center,
              inner xsep=4pt, inner ysep=3pt},
  lab/.style={font=\scriptsize\itshape, inner sep=2pt}]
\node[box] (probe) at (0.70,0) {probe $u_t$};
\node[box] (partner) at (3.45,0) {partner, preference\\ $\theta_i$ unknown};
\node[box] (resp) at (6.85,0) {response\\ $Y_t\sim P_i^{u_t}$};
\draw[->] (probe) -- (partner);
\draw[->] (partner) -- (resp);

\node[box] (evid) at (1.75,-1.60) {evidence for $\theta_i$ over $\theta_j$\\
  (can be negative)};
\node[box] (risk) at (6.85,-1.60) {risk of the probe\\ within the budget?};
\draw[->] (resp.south west) -- node[lab, sloped, above] {the observation}
  (evid.north east);
\draw[->] (resp) -- node[lab, left, pos=0.66] {the source of risk} (risk);

\node[box, fill=black!8, minimum width=4.4cm] (model) at (4.30,-2.90)
  {learner's behavioral model $\hP$};
\draw[->] (model.north west) -- node[lab, right, pos=0.55] {reads the response}
  (evid.south);
\draw[->] (model.north east) -- node[lab, left, pos=0.55] {predicts the risk}
  (risk.south);
\end{tikzpicture}
\caption{\textbf{The two bottlenecks share one response.}
The partner's response is both the observation and the source of risk, and the
learner's behavioral model $\hP$ both turns the response into evidence and
predicts which probes are safe.}
\label{fig:concept}
\end{figure}

\begin{table}[h]
\caption{Notation. The designer declares $\alpha$, $c$, $\eps$, $\delta$, $\delta_s$, and the candidate set $\cB$; all other quantities follow from the environment and the learner's model.}
\label{tab:notation}
\centering\small
\begin{tabular}{@{}ll@{}}
\toprule
Symbol & Meaning \\
\midrule
$\Theta=\{\theta_1,\dots,\theta_M\}$, $\theta_i$ & candidate preferences of the partner; the true preference \\
$u\in\cU$, $\cV\subseteq\cU$, $q\in\Delta(\cV)$ & probe (an announced commitment); a set of probes; a design (a distribution over probes) \\
$Y\sim P_k^u$ & response of partner $\theta_k$ to probe $u$ and its law \\
$\hP_k^u$, $\hp_k^u$, $\hb_t$ & learner's model of the response, its density, and the posterior after $t$ encounters \\
$L_k^u$, $r_k(u)$, $J_k(u)$ & loss of probe $u$ against $\theta_k$, its risk $\CVaR_\alpha(L_k^u)$, and the learner's task value \\
$\alpha$, $c$, $\eps$ & tail level, risk budget, and task budget \\
$\cU^k(c,\eps)$ & type-wise set: probes admissible against $\theta_k$ \\
$\cU(c,\eps)$ & robust set: probes admissible against every candidate \\
$\Gamma_i(\cV)$ & available-information rate of the probe set $\cV$ \\
$\Gamma_i(c,\eps)$, $\Gtype_i(c,\eps)$ & robust rate; type-wise rate, over the true partner's type-wise set $\cU^i(c,\eps)$ \\
$\tau$, $\delta$ & stopping time; error level of a $\delta$-correct procedure \\
$v$, $D_{\max}$ & bound on the expected number of violations; largest KL divergence of a single probe \\
$T_i^\star(\delta,v)$, $\zeta$ & smallest expected stopping time under the budget $v$; exponent of a budget $v=\delta^{\zeta}$ \\
$\cR$, $N(u)$, $V_i(a)$ & robust set for fixed budgets; preferences that probe $u$ endangers; gated value at gate level $a$ \\
$D_j(u)$, $\zeta_\delta$ & $\KL(P_i^u\Vert P_j^u)$ for the true preference $\theta_i$; exponent of a budget sequence $v_\delta$ \\
$\xi$ & exploration share of scheduled unlocking; also a small slack in proofs \\
$\Theta_t$, $\cU_t$, $\delta_s$ & plausible preferences, the probes safe against all of them, and the safety level \\
$\Delta_{ij}(u)$ & mean evidence of probe $u$ for $\theta_i$ over $\theta_j$ under the learner's model \\
$\tG_i(\cV)$, $m_i(\cV)$ & learned-evidence rate; evidence of the worst single probe \\
$\cB$, $b^\star$ & candidate set of the uncertain model parameter; its true value \\
$\cU_\cB(c,\eps)$, $\Gamma_i^{\cB}(\cV)$, $K$ & candidate-robust safe set, joint information rate, and number of alternatives $(M-1)|\cB|$ \\
\bottomrule
\end{tabular}
\end{table}

\section{Proofs}
\label{app:proofs}

Throughout, $\theta_i$ is the true preference. For the robust set we use the
shorthand $\tG_i(c,\eps;\hP):=\tG_i(\cU(c,\eps))$, and we set
$\tG_i(\emptyset):=-\infty$. When the $\Delta_{ij}(u)$ are finite, the maxima
that define $\Gamma_i(\cV)$ and $\tG_i(\cV)$ are attained, because $\cV$ is
finite.

\subsection{Preliminaries}
\label{app:prelim}

\paragraph{Adaptive policies.}
The history before round $t$ is
$h_t=(u_1,Y_1,\dots,u_{t-1},Y_{t-1})$, together with any internal
randomization used so far. An adaptive policy on $\cV$, called a probing rule in the main text, selects
$u_t\in\cV$ as a function of $h_t$ and fresh randomization; the policy and
its randomization do not depend on the preference. Given $(h_t,u_t)$, the
response is $Y_t\sim P_i^{u_t}$. We write
$q_T(u):=\frac1T\sum_{t\le T}\ind\{u_t=u\}$ for the empirical probe
distribution, which is a random element of $\Delta(\cV)$.

Let $\mathcal F_t:=\sigma(h_{t+1})$ and
$\mathcal G_t:=\sigma(h_t,u_t)\supseteq\mathcal F_{t-1}$. Every
supermartingale below is adapted to $(\mathcal F_t)$, and its one-step bound
is obtained by conditioning first on $\mathcal G_t$, given which $Y_t$ has
law $P_i^{u_t}$. Stopping times are taken with respect to $(\mathcal F_t)$,
so that $\{\tau\ge t\}$ is determined by $h_t$.

\paragraph{Posterior and log-odds.}
The learner starts from a full-support prior $\hb_0$ and updates with $\hP$,
so that $\hb_T(k)\propto\hb_0(k)\prod_{t\le T}\hp_k^{u_t}(Y_t)$. Let
\[
X_t^{ij}:=\log\frac{\hp_i^{u_t}(Y_t)}{\hp_j^{u_t}(Y_t)},
\qquad
\Lambda_T^{ij}:=\sum_{t\le T}X_t^{ij},
\qquad\text{so that}\qquad
\log\frac{\hb_T(i)}{\hb_T(j)}=\log\frac{\hb_0(i)}{\hb_0(j)}+\Lambda_T^{ij}.
\]
Given $(h_t,u_t)$, the increment $X_t^{ij}$ has mean $\Delta_{ij}(u_t)$.
Two bounds follow from $\hb_T(i)\le\hb_T(i)/\hb_T(j)$ and
$1-\hb_T(i)\le\sum_{j\ne i}\hb_T(j)/\hb_T(i)$:
\begin{equation}
\hb_T(i)\le C_0\exp\Bigl(\min_{j\ne i}\Lambda_T^{ij}\Bigr),
\qquad
1-\hb_T(i)\le\kappa_0\exp\Bigl(-\min_{j\ne i}\Lambda_T^{ij}\Bigr),
\label{eq:posterior_bounds}
\end{equation}
with $C_0:=\max_{j\ne i}\hb_0(i)/\hb_0(j)$ and
$\kappa_0:=(1-\hb_0(i))/\hb_0(i)$.

\begin{assumption}[Sub-Gaussian log-likelihood ratios]
\label{ass:subgaussian}
For every $u\in\cV$ and every $j\ne i$, the densities $\hp_i^u(Y)$ and
$\hp_j^u(Y)$ are positive and finite for $P_i^u$-almost every $Y$, and there
is $\sigma>0$ such that, for every $\lambda\in\mathbb R$,
\[
\E_{Y\sim P_i^u}\!\left[
\exp\Bigl(\lambda\Bigl(\log\frac{\hp_i^u(Y)}{\hp_j^u(Y)}-\Delta_{ij}(u)\Bigr)\Bigr)
\right]\le\exp\bigl(\lambda^2\sigma^2/2\bigr).
\]
\end{assumption}

\noindent
The assumption concerns the true preference $\theta_i$ only, and it makes
$\Delta_{ij}(u)$ finite on $\cV$.
By Hoeffding's lemma, Assumption~\ref{ass:subgaussian} holds with $\sigma=B$
whenever $|\log(\hp_i^u(y)/\hp_j^u(y))|\le B$ for $P_i^u$-almost every $y$.
This covers every finite response space on which the learner's model has
full support, including the exact game and the discretized HighwayEnv
responses.

\begin{lemma}[Concentration of log-odds]
\label{lem:drift}
Let Assumption~\ref{ass:subgaussian} hold and fix an adaptive policy on $\cV$,
an alternative $j\ne i$, $\lambda>0$, and $\delta\in(0,1)$. With
$\P_i$-probability at least $1-\delta$, simultaneously for all $T\ge1$,
\begin{equation}
\Lambda_T^{ij}\le\sum_{t\le T}\Delta_{ij}(u_t)
+\frac{\lambda\sigma^2}{2}\,T+\frac1\lambda\log\frac1\delta .
\label{eq:drift_upper}
\end{equation}
The same statement holds for the reverse inequality
\begin{equation}
\Lambda_T^{ij}\ge\sum_{t\le T}\Delta_{ij}(u_t)
-\frac{\lambda\sigma^2}{2}\,T-\frac1\lambda\log\frac1\delta .
\label{eq:drift_lower}
\end{equation}
Consequently
$\frac1T\bigl(\Lambda_T^{ij}-\sum_{t\le T}\Delta_{ij}(u_t)\bigr)\to0$
almost surely.
\end{lemma}

\begin{proof}
Let $D_t:=X_t^{ij}-\Delta_{ij}(u_t)$. Given $(h_t,u_t)$ the response has law
$P_i^{u_t}$, so Assumption~\ref{ass:subgaussian} gives
$\E_i[\exp(\lambda D_t)\mid h_t,u_t]\le\exp(\lambda^2\sigma^2/2)$. Hence
$S_T:=\exp\bigl(\lambda\sum_{t\le T}D_t-T\lambda^2\sigma^2/2\bigr)$ is a
nonnegative supermartingale with $S_0=1$. Ville's inequality gives
$\P_i(\sup_{T}S_T\ge1/\delta)\le\delta$, and on the complement
$\lambda\sum_{t\le T}D_t<T\lambda^2\sigma^2/2+\log(1/\delta)$ for every $T$,
which is \eqref{eq:drift_upper}. Replacing $\lambda$ by $-\lambda$ gives
\eqref{eq:drift_lower}. Together they give
$\limsup_T\frac1T|\sum_{t\le T}D_t|\le\lambda\sigma^2/2$ on an event of
probability at least $1-2\delta$; letting $\delta\downarrow0$ and then
$\lambda\downarrow0$ along sequences gives the almost-sure limit.
\end{proof}

\subsection{Proofs for Section~\ref{sec:setting}}
\label{app:proofs_setting}

\begin{proof}[Proof of Proposition~\ref{prop:lower_bound}]
This is the transportation argument of
\citet[Lemma~1]{kaufmann2016complexity} with probes in the role of arms. We
write it out because the response laws of two preferences need not be
mutually absolutely continuous. Fix $j\ne i$ and $n\ge1$, let
$N_u(n):=\#\{t\le\tau\wedge n:u_t=u\}$, and let $E_n$ be the event that the
procedure has stopped by encounter $n$ and returned $\theta_i$. Write
$\P_k^{(n)}$ for the law under $\theta_k$ of the interaction up to encounter
$\tau\wedge n$, internal randomization included; $E_n$ is an event of this
interaction. The probing rule and its randomization have the same conditional
law under every preference, so only the responses contribute to the relative
entropy, and the chain rule gives
\[
\KL\bigl(\P_i^{(n)}\Vert\P_j^{(n)}\bigr)
=\E_i\Bigl[\sum_{t\le\tau\wedge n}\KL\bigl(P_i^{u_t}\Vert P_j^{u_t}\bigr)\Bigr]
=\sum_{u\in\cV}\E_i[N_u(n)]\,\KL(P_i^u\Vert P_j^u),
\]
where both sides may be infinite. By the data-processing inequality applied
to the indicator of $E_n$, the left side is at least
$\kl(\P_i(E_n),\P_j(E_n))$. As $n\to\infty$, $\P_i(E_n)$ increases to the
probability that the procedure returns $\theta_i$ under $\theta_i$, which is
at least $1-\delta$, while $\P_j(E_n)\le\delta$ for every $n$. Since
$\delta<1/2$ and $\kl(a,b)$ is continuous, nondecreasing in $a$, and
nonincreasing in $b$ on $\{a\ge b\}$, monotone convergence gives, with
$N_u:=\#\{t\le\tau:u_t=u\}$,
\begin{equation}
\sum_{u\in\cV}\E_i[N_u]\,\KL(P_i^u\Vert P_j^u)\ \ge\ \kl(1-\delta,\delta)
\qquad\text{for every }j\ne i.
\label{eq:transport}
\end{equation}
If $\E_i[\tau]=\infty$ there is nothing to prove. Otherwise
$n_\tau:=\sum_u\E_i[N_u]=\E_i[\tau]$ is positive by \eqref{eq:transport}, and
$q(u):=\E_i[N_u]/n_\tau$ is a distribution on $\cV$ with
$n_\tau\,\E_{u\sim q}[\KL(P_i^u\Vert P_j^u)]\ge\kl(1-\delta,\delta)$ for every
$j\ne i$. Taking the minimum over $j$ and then the maximum over $q$ gives
$\E_i[\tau]\,\Gamma_i(\cV)\ge\kl(1-\delta,\delta)$.
\end{proof}

\begin{proof}[Proof of Proposition~\ref{prop:delta_correct}]
For $k\ne i$ let $L_t^k:=\exp(\ell_t(k)-\ell_t(i))$. Since
$\E_i[p_k^{u_t}(Y_t)/p_i^{u_t}(Y_t)\mid h_t,u_t]\le1$, $L_t^k$ is a
nonnegative supermartingale with $L_0^k=1$, and Ville's inequality gives
$\P_i(\exists t:L_t^k\ge x)\le1/x$. In (i), returning $\theta_k$ requires
$L_\tau^k\ge(M-1)/\delta$; a union bound over $k\ne i$ gives $\delta$. In
(ii), $b_t(k)\ge1-\delta'$ implies $b_t(k)/b_t(i)\ge(1-\delta')/\delta'$,
that is, $L_t^k\ge\frac{b_0(i)}{b_0(k)}\cdot\frac{1-\delta'}{\delta'}$;
summing the resulting bounds over $k\ne i$ gives
$\kappa_0\,\delta'/(1-\delta')$.
\end{proof}

\subsection{Proofs for Section~\ref{sec:coupling}}
\label{app:proofs_coupling}

\begin{lemma}[CVaR stability]
\label{lem:cvar_stability}
Let $P$ and $Q$ be two laws of a loss $L\in[0,L_{\max}]$. Then
$|\CVaR_\alpha^{P}(L)-\CVaR_\alpha^{Q}(L)|\le\frac{L_{\max}}{1-\alpha}\,\TV(P,Q)$.
\end{lemma}

\begin{proof}
By the variational form
$\CVaR_\alpha(L)=\inf_{\eta}\{\eta+\frac1{1-\alpha}\E[(L-\eta)_+]\}$
\citep{rockafellar2000optimization}, where the infimum may be restricted to
$\eta\in[0,L_{\max}]$. For such $\eta$, $(L-\eta)_+\in[0,L_{\max}]$, so
$|\E_P[(L-\eta)_+]-\E_Q[(L-\eta)_+]|\le L_{\max}\TV(P,Q)$. The claim follows
from $|\inf_\eta a_\eta-\inf_\eta b_\eta|\le\sup_\eta|a_\eta-b_\eta|$.
\end{proof}

\begin{lemma}[A risk gap implies information]
\label{lem:risk_gap}
Under Assumption~\ref{ass:loss}, for every probe $u$ and all $i$, $j$,
$|r_i(u)-r_j(u)|\le L_{\max}\TV(P_i^u,P_j^u)/(1-\alpha)$, and hence
$\KL(P_i^u\Vert P_j^u)\ge2((1-\alpha)|r_i(u)-r_j(u)|/L_{\max})^{2}$.
\end{lemma}

\begin{proof}
The laws of $L_i^u$ and $L_j^u$ are the images of $P_i^u$ and $P_j^u$ under
the same kernel, so their total-variation distance is at most
$\TV(P_i^u,P_j^u)$ by data processing, and Lemma~\ref{lem:cvar_stability}
gives the first bound. Pinsker's inequality, $\TV\le\sqrt{\KL/2}$, gives the
second.
\end{proof}

\begin{proof}[Proof of Corollary~\ref{cor:excluded}]
$u\in\cU^i(c,\eps)$ gives $r_i(u)\le c<r_j(u)$, so
$|r_i(u)-r_j(u)|\ge r_j(u)-c$; apply Lemma~\ref{lem:risk_gap}.
\end{proof}

\begin{remark}[Task constraint]
Lemma~\ref{lem:risk_gap} concerns the risk constraint. The task constraint
also involves $J_k^{\mathrm{ref}}=\max_{u'}J_k(u')$, so when
$J_k(u)=\E_{P_k^u}[g(Y)]$ with $g$ bounded, a probe removed on task grounds
certifies only that some candidate probe, possibly a different and
inadmissible one, separates the pair.
\end{remark}

\begin{proposition}[Zero violations mean robust safety]
\label{prop:as_safe}
(i) Suppose $P_1^u,\dots,P_M^u$ are mutually absolutely continuous for every
$u$. A procedure that commits no violation $\P_k$-almost surely for every $k$
selects probes from $\cU(c,\eps)$ only. (ii) If $\cU(c,\eps)=\emptyset$, every
procedure satisfies
$\max_k\P_k(u_1\notin\cU^k(c,\eps))\ge1/M$.
\end{proposition}

\begin{proof}[Proof of Proposition~\ref{prop:as_safe}(i)]
Fix $i$, $j$, and $t$, and let
$A_t:=\{\tau\ge t,\ u_t\notin\cU^j(c,\eps)\}$, an event determined by
$(h_t,u_t)$. The policy and its randomization have the same conditional law
under every preference, so on $\mathcal G_t$ the likelihood ratio of $\P_i$
to $\P_j$ is $\prod_{s<t}p_i^{u_s}(Y_s)/p_j^{u_s}(Y_s)$, which is finite and
positive by mutual absolute continuity. Hence $\P_j(A_t)=0$ implies
$\P_i(A_t)=0$. A
union over $t$ and $j$ shows that under $\P_i$ every selected probe lies in
$\bigcap_j\cU^j(c,\eps)$.
\end{proof}

\begin{proof}[Proof of Proposition~\ref{prop:as_safe}(ii)]
The law $\nu$ of the first probe does not depend on the preference, and each
$u$ lies outside $\cU^k(c,\eps)$ for at least one $k$. Hence
$\sum_k\P_k(u_1\notin\cU^k(c,\eps))
=\sum_u\nu(u)\,\#\{k:u\notin\cU^k(c,\eps)\}\ge1$.
\end{proof}

\begin{theorem}[Lower bound with a violation budget]
\label{thm:violation_budget}
Let $D_{\max}=\max_{u\in\cU,\,j\ne i}\KL(P_i^u\Vert P_j^u)<\infty$ and
$\delta<1/2$, and consider a $\delta$-correct procedure that commits at most
$v$ violations in expectation under $\theta_i$. If $\Gtype_i(c,\eps)>0$, then
\[
\E_i[\tau]\ \ge\ \frac{\kl(1-\delta,\delta)-v\,D_{\max}}{\Gtype_i(c,\eps)}.
\]
If $\Gtype_i(c,\eps)=0$, then $v\,D_{\max}\ge\kl(1-\delta,\delta)$.
\end{theorem}

\begin{proof}[Proof of Theorem~\ref{thm:violation_budget}]
Inequality \eqref{eq:transport} holds with $\cV=\cU$ for every $j\ne i$. The
probes outside $\cU^i(c,\eps)$ contribute at most
$D_{\max}\sum_{u\notin\cU^i}\E_i[N_u]\le v\,D_{\max}$ to its left side, so
\begin{equation}
\sum_{u\in\cU^i(c,\eps)}\E_i[N_u]\,\KL(P_i^u\Vert P_j^u)
\ge\kl(1-\delta,\delta)-v\,D_{\max}
\qquad\text{for every }j\ne i.
\label{eq:split}
\end{equation}
If $\Gtype_i(c,\eps)=0$, some $j$ has $P_i^u=P_j^u$ for every
$u\in\cU^i(c,\eps)$, since otherwise the uniform design over one
separating probe per alternative would have a positive rate. For this $j$ the
left side of \eqref{eq:split} is zero, which is the claim. Let
$\Gtype_i(c,\eps)>0$, assume $\E_i[\tau]<\infty$ without loss of generality,
and let $n:=\sum_{u\in\cU^i}\E_i[N_u]\le\E_i[\tau]$. The left side of
\eqref{eq:split} is zero if $n=0$ and otherwise $n$ times the evidence against
$\theta_j$ of the design $\E_i[N_u]/n$ on $\cU^i(c,\eps)$, so its minimum over
$j$ is at most $n\,\Gtype_i(c,\eps)\le\E_i[\tau]\,\Gtype_i(c,\eps)$.
\end{proof}

\begin{proposition}[Plausible-set rule]
\label{prop:plausible}
Assume $\hP=P$ and $\cU(c,\eps)\ne\emptyset$. For $t\ge0$ let
\begin{align*}
\Theta_t&=\bigl\{\theta_k:\ \max\nolimits_{k'}\ell_t(k')-\ell_t(k)
\le\log\tfrac{M(t+1)^2}{\delta_s}\bigr\},\\
\cU_t&=\textstyle\bigcap_{\theta_k\in\Theta_t}\cU^k(c,\eps)\ \supseteq\ \cU(c,\eps),
\end{align*}
and select the probe of encounter $t+1$ from $\cU_t$ by any probing rule.
Under every true preference, the expected number of violations is at most
$(\pi^2/6)\,\delta_s$ and the probability of any violation is at most
$\delta_s$. With the stopping rule of
Proposition~\ref{prop:delta_correct}(i), the error probability is at most $\delta$.
\end{proposition}

\begin{proof}[Proof of Proposition~\ref{prop:plausible}]
A violation at round $t+1$ requires $\theta_i\notin \Theta_t$, that is,
$L_t^k>M(t+1)^2/\delta_s$ for some $k\ne i$, with $L_t^k$ as in the proof of
Proposition~\ref{prop:delta_correct}. Markov's inequality and
$\E_i[L_t^k]\le1$ give
$\P_i(\theta_i\notin \Theta_t)\le(M-1)\delta_s/(M(t+1)^2)$, and summing over
$t\ge0$ gives the expectation bound. For the probability bound,
$\{\exists t:\theta_i\notin \Theta_t\}\subseteq
\{\exists t,k:L_t^k>M/\delta_s\}$, which has probability at most
$(M-1)\delta_s/M$ by Ville's inequality. The error bound of
Proposition~\ref{prop:delta_correct}(i) holds for every adaptive probing
rule.
\end{proof}

The proposition bounds violations and errors for every selection rule within
$\cU_t$; whether the procedure stops depends on the rule. The guarantee rests
on the exact likelihood: under a misspecified one, $L_t^k$ is no longer a
supermartingale and the truth can leave $\Theta_t$.

\subsection{Proofs for Section~\ref{sec:adaptive}}
\label{app:proofs_adaptive}

The proofs use one pathwise fact: whatever the policy, $q_T\in\Delta(\cV)$, so
\begin{equation}
\min_{j\ne i}\sum_{t\le T}\Delta_{ij}(u_t)
=T\min_{j\ne i}\E_{u\sim q_T}\bigl[\Delta_{ij}(u)\bigr]
\le T\,\tG_i(\cV).
\label{eq:pathwise}
\end{equation}

\begin{proposition}[Expected log-odds]
\label{prop:expectation}
Assume the log-likelihood ratios are integrable. For every adaptive policy on
$\cV$ and every $T\ge1$,
\[
\min_{j\ne i}\E_i\bigl[\Lambda_T^{ij}\bigr]\le T\,\tG_i(\cV).
\]
\end{proposition}

\begin{proof}
Since $\E_i[X_t^{ij}\mid h_t,u_t]=\Delta_{ij}(u_t)$, we have
$\E_i[\Lambda_T^{ij}]=T\,\E_{u\sim\bar q_T}[\Delta_{ij}(u)]$ with
$\bar q_T:=\E_i[q_T]\in\Delta(\cV)$. Taking the minimum over $j$ and using the
definition of $\tG_i(\cV)$ gives the claim.
\end{proof}

The proposition also covers the boundary case $\tG_i(\cV)=0$, in which no
adaptive policy makes the expected log-odds grow against every alternative. For
$m_i(\cV)=0<\tG_i(\cV)$ the event-wise statement of
Theorem~\ref{thm:regimes}(c) still applies.

The constants of Theorem~\ref{thm:regimes} are
\[
c_\delta=C_0\Bigl(\frac{M-1}{\delta}\Bigr)^{\sigma^2/|\tG_i(\cV)|},\qquad
c'_\delta=\kappa_0\Bigl(\frac{M-1}{\delta}\Bigr)^{\sigma^2/m_i(\cV)},\qquad
c''=\sum_{k\ne i}\Bigl(\frac{\hb_0(k)}{\hb_0(i)}\Bigr)^{2m_i(\cV)/\sigma^2},
\]
with $C_0$ and $\kappa_0$ as in \eqref{eq:posterior_bounds}. With $\sigma$ set
to the range bound $B$, these finite-sample bounds are far from tight at the
horizons of our experiments; we use the theorem for its signs and its rates.

\begin{proof}[Proof of Theorem~\ref{thm:regimes}]
\emph{(a)} Apply \eqref{eq:drift_upper} to each $j\ne i$ with confidence
$\delta/(M-1)$ and take a union bound. On the resulting event, for every $T$
and for the index $j_T$ that attains the minimum in \eqref{eq:pathwise},
\[
\Lambda_T^{ij_T}\le T\,\tG_i(\cV)+\frac{\lambda\sigma^2}{2}T
+\frac1\lambda\log\frac{M-1}{\delta}.
\]
Choosing $\lambda=|\tG_i(\cV)|/\sigma^2$ gives
$\Lambda_T^{ij_T}\le-\tfrac12|\tG_i(\cV)|T
+(\sigma^2/|\tG_i(\cV)|)\log((M-1)/\delta)$, and the first bound in
\eqref{eq:posterior_bounds} gives the finite-sample statement. For the
almost-sure rate, Lemma~\ref{lem:drift} gives
$\max_{j\ne i}\frac1T|\Lambda_T^{ij}-\sum_{t\le T}\Delta_{ij}(u_t)|\to0$, so
by \eqref{eq:pathwise}
$\limsup_T\frac1T\min_{j\ne i}\Lambda_T^{ij}\le\tG_i(\cV)$, and
\eqref{eq:posterior_bounds} gives
$\limsup_T\frac1T\log\hb_T(i)\le\tG_i(\cV)$.

\emph{(b)} Apply \eqref{eq:drift_lower} to each $j\ne i$ with confidence
$\delta/(M-1)$. Since $\sum_{t\le T}\Delta_{ij}(u_t)\ge m_i(\cV)T$, the choice
$\lambda=m_i(\cV)/\sigma^2$ gives, for all $T$,
\[
\min_{j\ne i}\Lambda_T^{ij}\ge\tfrac12m_i(\cV)\,T
-\frac{\sigma^2}{m_i(\cV)}\log\frac{M-1}{\delta},
\]
and the second bound in
\eqref{eq:posterior_bounds} gives the finite-sample statement. Almost-sure
convergence follows by letting $\delta\downarrow0$. For the last claim, fix
$k\ne i$ and let $\lambda_0:=2m_i(\cV)/\sigma^2$.
Assumption~\ref{ass:subgaussian} with $-\lambda_0$ gives
\[
\E_i\bigl[\exp(-\lambda_0X_t^{ik})\mid h_t,u_t\bigr]
\le\exp\bigl(-\lambda_0\Delta_{ik}(u_t)+\lambda_0^2\sigma^2/2\bigr)
\le\exp\bigl(-\lambda_0m_i(\cV)+\lambda_0^2\sigma^2/2\bigr)=1,
\]
so $\exp(-\lambda_0\Lambda_t^{ik})$ is a nonnegative supermartingale started
at $1$. If $\hb_t(k)\ge1-\delta'$, then $\hb_t(i)\le\delta'$ and therefore
$\Lambda_t^{ik}\le\log\bigl(\tfrac{\hb_0(k)}{\hb_0(i)}\cdot
\tfrac{\delta'}{1-\delta'}\bigr)$. Ville's inequality bounds the probability
that this ever happens by
$\bigl(\tfrac{\hb_0(k)}{\hb_0(i)}\cdot\tfrac{\delta'}{1-\delta'}\bigr)^{\lambda_0}$,
and a union bound over $k\ne i$ completes the proof.

\emph{(c)} The last statement of Lemma~\ref{lem:drift}, applied to the finitely
many $j\ne i$, gives $\frac1T\min_{j\ne i}\Lambda_T^{ij}-e_T\to0$ almost surely.
Hence, almost surely, $\min_{j\ne i}\Lambda_T^{ij}\to+\infty$ on the first
event and $\min_{j\ne i}\Lambda_T^{ij}\to-\infty$ on the second, and
\eqref{eq:posterior_bounds} gives the two limits. Under the stationary
design $q^\star$ that attains $\tG_i(\cV)$, $q_T\to q^\star$ almost surely,
so $e_T\to\tG_i(\cV)>0$. Under the constant policy, $q_T$ is the point mass
at $u_0$ and $e_T=\min_{j\ne i}\Delta_{ij}(u_0)<0$ for every $T$.
\end{proof}

\begin{remark}[Critical budgets]
\label{rem:budgets}
Both $\Gamma_i(c,\eps)$ and $\tG_i(c,\eps;\hP)$ are nondecreasing in each
budget, so the smallest risk budgets $c_i^\star$ and $\tilde c_i^\star$ at
which they become positive are well defined. The definitions do not order
them: if $P_i^u=P_j^u$ on every admissible probe while
$\hP_i^u=P_i^u\ne\hP_j^u$, then $\Gamma_i=0$ and $\tG_i$ can still be
positive. That $\tilde c_i^\star\ge c_i^\star$ in every configuration of
Appendix~\ref{app:game_thresholds} is therefore an empirical finding.
\end{remark}

\begin{lemma}[A small model error keeps the sign]
\label{lem:small_error}
Suppose there is $\eta\ge0$ such that
$|\log(\hp_k^u(y)/p_k^u(y))|\le\eta$ for every $k$, every $u\in\cV$, and
$P_i^u$-almost every $y$. Then, for every $u\in\cV$ and $j\ne i$,
\[
\bigl|\Delta_{ij}(u)-\KL(P_i^u\Vert P_j^u)\bigr|\le2\eta,
\]
and consequently $|\tG_i(\cV)-\Gamma_i(\cV)|\le2\eta$ and
$m_i(\cV)\ge\min_{u\in\cV}\min_{j\ne i}\KL(P_i^u\Vert P_j^u)-2\eta$.
\end{lemma}

\begin{proof}
Pointwise,
$\log\frac{\hp_i^u}{\hp_j^u}=\log\frac{p_i^u}{p_j^u}
+\log\frac{\hp_i^u}{p_i^u}-\log\frac{\hp_j^u}{p_j^u}$, and the last two terms
are bounded by $\eta$ in absolute value. Taking the expectation under $P_i^u$
gives the first claim. The other two follow because the maximum over designs
and the minimum over alternatives or probes change by at most the largest
change of their arguments.
\end{proof}

\subsection{Proof of Theorem~\ref{thm:joint}}
\label{app:proofs_joint}

For an alternative $a=(j,b')$ with $j\ne i$, let
$H_a^2(u):=1-\sum_y\sqrt{p_i^u(y)\,\hp_a^u(y)}$ be the squared Hellinger
distance between $P_i^u$ and $\hP_a^u$ (an integral for continuous responses).
Recall that $K=(M-1)|\cB|$ is the number of alternatives.

\textbf{Part (b) in full.} Under the assumptions of Theorem~\ref{thm:joint},
for every adaptive policy and every $\delta\in(0,1)$, with probability at least
$1-\delta$, simultaneously for all $T\ge1$,
\[
1-\hb_T(\theta_i)\le\kappa_\cB\Bigl(\frac K\delta\Bigr)^{2}
\exp\Bigl(-2\min_{a}\sum_{t\le T}H_a^2(u_t)\Bigr),
\qquad
\kappa_\cB:=\frac{1-\hb_0(\theta_i)}{\hb_0(i,b^\star)} .
\]
In particular, suppose the policy almost surely uses every probe of a set
$\cV$ at least $n(T)$ times by round $T$, with $n(T)\to\infty$, and
$\Gamma_i^\cB(\cV)>0$. Then $h:=\min_a\max_{u\in\cV}H_a^2(u)>0$, on the same
event $1-\hb_T(\theta_i)\le\kappa_\cB(K/\delta)^2\exp(-2h\,n(T))$ for all
$T$, and $\hb_T(\theta_i)\to1$ almost surely.

\begin{proof}[Proof of Theorem~\ref{thm:joint}]
\emph{(a)} Risk and task value under $(k,b^\star)$ are those of $\theta_k$,
so $\cU^{k,b^\star}(c,\eps)=\cU^k(c,\eps)$ and
$\cU_\cB(c,\eps)\subseteq\bigcap_k\cU^{k,b^\star}(c,\eps)
=\cU(c,\eps)$.

\emph{(b)} For an alternative $a$, let
$\Lambda_T^a:=\sum_{t\le T}\log\bigl(p_i^{u_t}(Y_t)/\hp_a^{u_t}(Y_t)\bigr)$,
the log-odds increment of $(i,b^\star)$ against $a$. Since
$\E_i[\sqrt{\hp_a^{u_t}(Y_t)/p_i^{u_t}(Y_t)}\mid h_t,u_t]
=1-H_a^2(u_t)\le\exp(-H_a^2(u_t))$, the process
$\exp\bigl(-\tfrac12\Lambda_T^a+\sum_{t\le T}H_a^2(u_t)\bigr)$ is a
nonnegative supermartingale started at $1$. Ville's inequality and a union
bound over the $K$ alternatives give, with probability at least $1-\delta$,
$\Lambda_T^a>2\sum_{t\le T}H_a^2(u_t)-2\log(K/\delta)$ for all $a$ and $T$.
Finally,
\[
1-\hb_T(\theta_i)=\sum_a\hb_T(a)\le\sum_a\frac{\hb_T(a)}{\hb_T(i,b^\star)}
=\sum_a\frac{\hb_0(a)}{\hb_0(i,b^\star)}\,e^{-\Lambda_T^a}
\le\kappa_\cB\exp\Bigl(-\min_a\Lambda_T^a\Bigr).
\]
For the second statement, $\Gamma_i^\cB(\cV)>0$ holds exactly when every
alternative is separated from $P_i$ by some probe in $\cV$, so $h>0$, and
$\sum_{t\le T}H_a^2(u_t)\ge n(T)\max_{u\in\cV}H_a^2(u)\ge h\,n(T)$. Letting
$\delta\downarrow0$ gives the almost-sure limit.

\emph{(c)} Returning $\theta_k$ with $k\ne i$ requires
$\max_b\ell_t(k,b)-\ell_t(i,b^\star)\ge\log(K/\delta)$, hence
$\exp(-\Lambda_t^{a})\ge K/\delta$ for some $a=(k,b')$. Each such event has
probability at most $\delta/K$ by Ville's inequality.

\emph{(d)} For every alternative $(j,b')$ with $j\ne i$, the event that the
procedure returns $\theta_i$ has probability at least $1-\delta$ under
$(\theta_i,b^\star)$ and at most $\delta$ under $(\theta_j,b')$. The
change-of-measure argument of Proposition~\ref{prop:lower_bound} then applies with the alternative set
$\{(j,b'):j\ne i,\ b'\in\cB\}$, and the bound is infinite when
$\Gamma_i^\cB(\cV)=0$. The inequality
$\Gamma_i^\cB(\cV)\le\Gamma_i(\cV)$ follows by keeping only $b'=b^\star$.
\end{proof}

Part~(b) requires neither bounded likelihood ratios nor identification of
the parameter $b$: alternatives $(i,b')$ with the true preference and a
wrong parameter value need not be separated. When $\cB$ misses the true
parameter value, the joint model is one more misspecified model on
$\Theta\times\cB$:

\begin{corollary}[Candidate sets that miss the truth]
\label{cor:offgrid}
For $b\in\cB$ and $a=(j,b')$ with $j\ne i$, let
$\Delta_{(i,b),a}(u):=\E_{P_i^u}[\log(\hp_{i,b}^u/\hp_a^u)]$ and
$\tG_{i,b}(\cV):=\sup_{q\in\Delta(\cV)}\min_a\E_{u\sim q}[\Delta_{(i,b),a}(u)]$.
Suppose that, for every $u\in\cV$, every $b\in\cB$, and every alternative
$a$, the centered log-likelihood ratio
$\log(\hp_{i,b}^u(Y)/\hp_a^u(Y))-\Delta_{(i,b),a}(u)$ with $Y\sim P_i^u$ is
$\sigma$-sub-Gaussian in the sense of Assumption~\ref{ass:subgaussian}.
If $\max_{b\in\cB}\tG_{i,b}(\cV)<0$, then $\hb_T(\theta_i)\to0$ almost surely
under every adaptive policy on $\cV$. If
$\min_{u\in\cV}\min_a\Delta_{(i,b),a}(u)>0$ for some $b\in\cB$, then
$\hb_T(\theta_i)\to1$ almost surely under every adaptive policy on $\cV$.
\end{corollary}

\begin{proof}
Let $\Lambda_T^{(i,b),a}$ be the log-odds increment of $(i,b)$ against $a$.
For each $b$, Lemma~\ref{lem:drift} and the pathwise
fact~\eqref{eq:pathwise} hold with $\Delta_{(i,b),a}$ in place of
$\Delta_{ij}$. For the first claim, $\hb_T(\theta_i)=\sum_b\hb_T(i,b)$ and
\[
\hb_T(i,b)\le\max_a\frac{\hb_0(i,b)}{\hb_0(a)}\,
\exp\Bigl(\min_a\Lambda_T^{(i,b),a}\Bigr),
\]
so the argument of Theorem~\ref{thm:regimes}(a) shows that each of the
$|\cB|$ terms tends to zero almost surely. For the second,
\[
1-\hb_T(\theta_i)\le\sum_a\frac{\hb_T(a)}{\hb_T(i,b)}
=\sum_a\frac{\hb_0(a)}{\hb_0(i,b)}\,\exp\bigl(-\Lambda_T^{(i,b),a}\bigr),
\]
and the argument of Theorem~\ref{thm:regimes}(b) applies.
\end{proof}

\subsection{Proof of Theorem~\ref{thm:attain}}
\label{app:proofs_attain}

\begin{theorem}[Matching upper bounds]
\label{thm:attain}
Let the response sets be finite and every candidate model give every response
positive probability. As $\delta\to0$, $\E_i[\tau]\le(1+o(1))\log(1/\delta)/R$
with (a)~$R=\Gamma_i(\cV)$ for Safe-TaS on $\cV$ if $\Gamma_i(\cV)>0$;
(b)~$R=\Gtype_i(c,\eps)$ for the plausible-set rule with Safe-TaS within
$\cU_t$ and a fixed $\delta_s$ if $\Gamma_i(c,\eps)>0$; and
(c)~$R=\Gamma_i^\cB(\cU_\cB)$ for joint Safe-TaS over the pairs
$(k,b)$, under the assumptions of Theorem~\ref{thm:joint} if
$\Gamma_i^\cB(\cU_\cB)>0$.
\end{theorem}

Parts~(a) and~(c) specialize the asymptotic optimality of Chernoff-type
sampling \citep{chernoff1959sequential,nitinawarat2013controlled,garivier2016optimal}
to a finite set of hypotheses, for which the design of the maximum-likelihood
hypothesis is eventually constant. Part~(b) adds a probe set that changes with
$\Theta_t$. We prove the three parts together:
(a)~Safe-TaS on a fixed set $\cV$, (b)~the plausible-set rule, and
(c)~joint Safe-TaS on $\cU_\cB$.

\paragraph{A common form.}
Let $\mathcal H$ be a finite set of hypotheses. Each $g\in\mathcal H$ has
response laws $Q_g^u$, with probabilities $q_g^u(y)$, and an answer
$a(g)\in[M]$; the true hypothesis $g^\star$ has the true laws,
$Q_{g^\star}^u=P_i^u$, and the answer $i$. Cases~(a) and~(b) take
$\mathcal H=\Theta$, $Q_{\theta_k}=P_k$, $a(\theta_k)=k$, and
$g^\star=\theta_i$; case~(c) takes $\mathcal H=\Theta\times\cB$,
$Q_{\theta_k,b}=\hP_{k,b}$, $a(\theta_k,b)=k$, and
$g^\star=(\theta_i,b^\star)$. Let $d_u(g):=\KL(P_i^u\Vert Q_g^u)$, let
$\mathcal A:=\{g:a(g)\ne i\}$ be the alternatives and $K:=|\mathcal A|$, and
for a probe set $\cW$ let
\[
R(\cW):=\max_{q\in\Delta(\cW)}\ \min_{g\in\mathcal A}\ \sum_u q(u)\,d_u(g),
\]
so that $R=\Gamma_i$ in~(a) and~(b) and $R=\Gamma_i^\cB$ in~(c). Since the response sets are finite and every
candidate model gives every response positive probability, there is a
constant $B<\infty$ with $|\log(p_i^u(y)/q_g^u(y))|\le B$ for every $g$,
every probe $u$, and every response $y$; in particular $d_u(g)\le B$. Let $m$ be the number of
probes.

\paragraph{Safe-TaS.}
In round $t$ the learner selects from a probe set $\cW_{t-1}$ that the
history determines: $\cW_{t-1}=\cV$ in~(a), $\cU_{t-1}$ in~(b), and
$\cU_\cB$ in~(c). For every hypothesis $g$ and probe set $\cW$, fix a design
$q_{g,\cW}\in\Delta(\cW)$ that attains
$\max_{q\in\Delta(\cW)}\min_{h:a(h)\ne a(g)}\sum_uq(u)\KL(Q_g^u\Vert Q_h^u)$
and depends on $g$ only through $a(g)$ and the laws $(Q_g^u)_{u\in\cW}$, as
the output of a linear-programming solver does. Let
$\ell_t(g):=\sum_{s\le t}\log q_g^{u_s}(Y_s)$, let $\hat g_t$ be a
maximizer of $\ell_t$ chosen by any rule that depends only on the history,
let $N_u(t)$ be the number of selections of $u$ in the first $t$
rounds, and let $S_u(t):=\sum_{s\le t}q_{\hat g_{s-1},\cW_{s-1}}(u)$ be the
cumulated target. In round $t$, with $\cW:=\cW_{t-1}$, Safe-TaS selects a
least-selected probe of $\cW$ if $\min_{u\in\cW}N_u(t-1)<\sqrt t-|\cW|/2$
(forced exploration), and otherwise a probe of $\cW$ that maximizes
$S_u(t)-N_u(t-1)$ (tracking). It stops at the first $t$ with
\[
Z_t:=\max_{k}\ \min_{j\ne k}\Bigl[\max_{a(g)=k}\ell_t(g)-\max_{a(g)=j}\ell_t(g)\Bigr]
\ge\log\frac K\delta,
\]
the rule of Proposition~\ref{prop:delta_correct}(i) in~(a) and~(b) and of
Theorem~\ref{thm:joint}(c) in~(c). Our experiments use these selection rules.

\begin{lemma}[Forced exploration]
\label{lem:forced}
If a probe set $\cV_0$ is contained in every $\cW_t$, then
$N_u(t)\ge\sqrt t-m$ for every $u\in\cV_0$ and every $t\ge1$.
\end{lemma}

\begin{proof}
For $m=1$, $N_u(t)=t$. Let $m\ge2$, fix $u\in\cV_0$ and $t$, and let
$L:=N_u(t)$. In every round $s\le t$ with $\sqrt s-m/2>L$ we have
$N_u(s-1)\le L<\sqrt s-|\cW_{s-1}|/2$ and $u\in\cW_{s-1}$, so the round is
forced and selects a probe whose count before the round is at most $L$. A
probe is selected at most $L+1$ times while its count is at most $L$, so
there are at most $m(L+1)$ such rounds, and at least $t-(L+m/2)^2$ rounds
$s\le t$ have $s>(L+m/2)^2$. Hence $t\le(L+m/2)^2+m(L+1)\le(L+m)^2$, where
the last step uses $(L+m)^2-(L+m/2)^2-m(L+1)=3m^2/4-m\ge0$. Thus
$L\ge\sqrt t-m$.
\end{proof}

\begin{lemma}[Tracking]
\label{lem:tracking}
Suppose that $\cW_{s-1}=\cW$ and $q_{\hat g_{s-1},\cW_{s-1}}=q$ for every
round $s\in(t_0,t]$. Then $N_u(t)\ge(t-t_0)\,q(u)-m(t_0+\sqrt t+1)$ for every
$u\in\cW$.
\end{lemma}

\begin{proof}
Let $E_u(s):=N_u(s)-S_u(s)$. Both $N_u(s)$ and $S_u(s)$ are nonnegative and
sum over $u$ to $s$, so $\sum_uE_u(s)=0$ and $E_u(s)\le s$. In rounds
$s\in(t_0,t]$ a probe $v\notin\cW$ is not selected and has $q(v)=0$, so
$E_v(s)=E_v(t_0)$. Hence $A:=\sum_{u\in\cW}E_u(s)=-\sum_{v\notin\cW}E_v(t_0)$
does not depend on $s\in[t_0,t]$, and $|A|\le t_0$ because
$\sum_{v\notin\cW}N_v(t_0)$ and $\sum_{v\notin\cW}S_v(t_0)$ both lie in
$[0,t_0]$. Let $s\in(t_0,t]$ and $u\in\cW$. If $u$ is not selected,
$E_u(s)=E_u(s-1)-q(u)\le E_u(s-1)$. If $u$ is selected in a forced round,
then $N_u(s-1)<\sqrt s$ and $E_u(s)\le N_u(s)<\sqrt s+1$. If $u$ is selected
in a tracking round, it maximizes $S_u(s)-N_u(s-1)=q(u)-E_u(s-1)$ over
$\cW$, whose average over $\cW$ is $(1-A)/|\cW|$, so
$E_u(s)=E_u(s-1)+1-q(u)\le1-(1-A)/|\cW|\le1+t_0$. Since $E_u(t_0)\le t_0$,
induction gives $E_u(s)\le t_0+\sqrt t+1$ for all $u\in\cW$ and
$s\in[t_0,t]$. Therefore
$E_u(t)=A-\sum_{v\in\cW\setminus\{u\}}E_v(t)\ge-t_0-(m-1)(t_0+\sqrt t+1)
\ge-m(t_0+\sqrt t+1)$, and
$N_u(t)=S_u(t)+E_u(t)\ge(t-t_0)q(u)-m(t_0+\sqrt t+1)$ because
$S_u(t)\ge S_u(t)-S_u(t_0)=(t-t_0)q(u)$.
\end{proof}

\paragraph{Responses.}
Given the history and the selected probe $u$, the response has law $P_i^u$.
The interaction therefore has the same law if, for each probe $u$, an
i.i.d.\ sequence $Y_{u,1},Y_{u,2},\dots$ with law $P_i^u$ is drawn in
advance, independently across probes and of the learner's randomization, and
the $n$th selection of $u$ receives $Y_{u,n}$. For $g\in\mathcal H$ let
\[
M_u^g(n):=\sum_{r\le n}\Bigl[\log\frac{p_i^u(Y_{u,r})}{q_g^u(Y_{u,r})}-d_u(g)\Bigr],
\qquad\text{so that}\qquad
\Lambda_t^g:=\ell_t(g^\star)-\ell_t(g)=\sum_u\bigl[N_u(t)\,d_u(g)+M_u^g(N_u(t))\bigr].
\]
Each term of $M_u^g$ lies in an interval of length $2B$, so Hoeffding's
inequality \citep{hoeffding1963probability} gives
$\P(|M_u^g(n)|>\eta n)\le2\exp(-n\eta^2/(2B^2))$ for $\eta>0$. If
$d_u(g)=0$, then $Q_g^u=P_i^u$ and $M_u^g\equiv0$. Finally,
$Z_t\ge\min_{g\in\mathcal A}\Lambda_t^g$: take $k=i$ in the definition of
$Z_t$ and use $\max_{a(g)=i}\ell_t(g)\ge\ell_t(g^\star)$.

\begin{proof}[Proof of Theorem~\ref{thm:attain}]
The selection rule does not depend on $\delta$, so we extend the run beyond
$\tau$ with the same rule; $\tau$ is the first $t$ with
$Z_t\ge\log(K/\delta)$ on the extended run, and all quantities below refer
to it.
Let $\cV_0$ be $\cV$ in~(a), $\cU(c,\eps)$ in~(b), and $\cU_\cB$
in~(c). It is contained in every $\cW_t$, since
$\cU_t\supseteq\cU(c,\eps)$ in~(b), and $R(\cV_0)>0$ by assumption. Let
$\cW^\star$ be $\cV$, $\cU^i(c,\eps)$, and $\cU_\cB$ in the three cases,
so that $R(\cW^\star)$ is the rate in the claim, and let
$q^\star:=q_{g^\star,\cW^\star}$, which attains $R(\cW^\star)$. Let
$\mathcal G$ be the set of hypotheses whose laws agree with $P_i$ on every
probe of $\cV_0$. Since $R(\cV_0)>0$, every $g\in\mathcal G$ has $a(g)=i$,
and in~(a) and~(b) $\mathcal G=\{\theta_i\}$. Let $\kappa>0$ be the smallest positive
value of $d_u(g)$ over all probes $u$ and hypotheses $g$, so that every
$g\notin\mathcal G$ has $d_u(g)\ge\kappa$ for some $u\in\cV_0$.

Fix $\xi\in(0,R(\cW^\star))$, let $\eta:=\min(\xi,\kappa/2)$ and
$n_T:=T^{1/8}$, and let $\mathcal E_T$ be the event that
$|M_u^g(n)|\le\eta n$ for every $g$, every probe $u$, and every $n\ge n_T$.
By the bound above and a union bound,
\[
\sum_{T\ge1}\P(\mathcal E_T^c)\le\sum_{T\ge1}2|\mathcal H|\,m
\sum_{n\ge n_T}e^{-n\eta^2/(2B^2)}=:C_\xi<\infty,
\]
and $C_\xi$ does not depend on $\delta$.

\emph{Step 1: the maximum-likelihood hypothesis settles.} Let $T$ satisfy
$T^{1/4}-m\ge n_T$, and let $t\in[\sqrt T,T]$. On $\mathcal E_T$, a summand
$N_u(t)d_u(g)+M_u^g(N_u(t))$ of $\Lambda_t^g$ is at least
$N_u(t)d_u(g)/2\ge0$ if $N_u(t)\ge n_T$, because $\eta\le\kappa/2\le
d_u(g)/2$ when $d_u(g)>0$ and $M_u^g\equiv0$ otherwise; it is at least
$-Bn_T$ if $N_u(t)<n_T$. By Lemma~\ref{lem:forced}, every $u\in\cV_0$ has
$N_u(t)\ge T^{1/4}-m\ge n_T$. Hence every $g\notin\mathcal G$ has
\[
\Lambda_t^g\ \ge\ \tfrac12\,\kappa\,(T^{1/4}-m)-Bm\,T^{1/8}=:\lambda_T,
\]
which tends to infinity with $T$. Let $T_1$ be such that every $T\ge T_1$ has
$T^{1/4}-m\ge n_T$ and $\lambda_T>0$ and, in~(b),
$\lambda_T>\log(M(T+1)^2/\delta_s)$; $T_1$ does not depend on $\delta$. For $T\ge T_1$, on $\mathcal E_T$, and for every
$t\in[\sqrt T,T]$: every maximizer of $\ell_t$ lies in $\mathcal G$; in~(b),
$\Theta_t=\{\theta_i\}$, because every $k\ne i$ has
$\max_{k'}\ell_t(k')-\ell_t(k)\ge\Lambda_t^{\theta_k}>\log(M(t+1)^2/\delta_s)$,
and hence $\cW_t=\cU^i(c,\eps)$; and the target is
$q_{\hat g_t,\cW_t}=q^\star$, because $\hat g_t=g^\star$ in~(a) and~(b), and
in~(c) the members of $\mathcal G$ have the answer $i$ and the laws of
$g^\star$ on $\cW_t=\cV_0$.

\emph{Step 2: stopping.} Let $T\ge T_1$ and $t_0:=\lceil\sqrt T\,\rceil$. By
Step~1, on $\mathcal E_T$ the conditions of Lemma~\ref{lem:tracking} hold with
$\cW=\cW^\star$ and $q=q^\star$ for $s\in(t_0,T]$, so
$N_u(T)\ge(T-t_0)q^\star(u)-m(t_0+\sqrt T+1)$ for $u\in\cW^\star$. For
$g\in\mathcal A$, a summand of $\Lambda_T^g$ is at least
$N_u(T)(d_u(g)-\xi)$ if $N_u(T)\ge n_T$, and at least
$-BN_u(T)\ge N_u(T)d_u(g)-2Bn_T$ otherwise, so
\[
\Lambda_T^g\ \ge\ \sum_{u\in\cW^\star}N_u(T)\,d_u(g)-\xi T-2Bm\,n_T
\ \ge\ (T-t_0)R(\cW^\star)-m^2B(t_0+\sqrt T+1)-\xi T-2Bm\,T^{1/8},
\]
using $\sum_uq^\star(u)d_u(g)\ge R(\cW^\star)$ and $d_u(g)\le B$. With
$t_0\le\sqrt T+1$ and $R(\cW^\star)\le B$, the right side is at least
$T(R(\cW^\star)-\xi)-5m^2B(\sqrt T+1)$. Since
$Z_T\ge\min_{g\in\mathcal A}\Lambda_T^g$, on $\mathcal E_T$ the procedure has
stopped by round $T$ whenever $T\ge T_1$ and
$T(R(\cW^\star)-\xi)-5m^2B(\sqrt T+1)\ge\log(K/\delta)$. Let $T_\delta$ be the
smallest integer such that both hold for every $T\ge T_\delta$. Then
\[
\E[\tau]=\sum_{T\ge0}\P(\tau>T)\le T_\delta+\sum_{T\ge T_\delta}\P(\mathcal E_T^c)
\le T_\delta+C_\xi,
\]
and $T_\delta=(1+o(1))\log(1/\delta)/(R(\cW^\star)-\xi)$ as $\delta\to0$.
Hence $\limsup_{\delta\to0}\E[\tau]/\log(1/\delta)\le1/(R(\cW^\star)-\xi)$,
and letting $\xi\downarrow0$ proves the claim, since $R(\cW^\star)$ is
$\Gamma_i(\cV)$, $\Gamma_i(\cU^i(c,\eps))=\Gtype_i(c,\eps)$, and
$\Gamma_i^\cB(\cU_\cB)$ in the three cases.
\end{proof}

The lower bounds of Proposition~\ref{prop:lower_bound},
Theorem~\ref{thm:violation_budget} with a bounded expected number of
violations, and Theorem~\ref{thm:joint}(d) are therefore tight to first order.
Their proofs use $\delta$-correctness only through two facts: the procedure
returns $\theta_i$ with probability at least $1-\delta$ under the truth and at
most $\delta$ under each alternative. The three rules satisfy both, since they
stop almost surely under the truth and err with probability at most $\delta$
under every candidate (Propositions~\ref{prop:delta_correct}(i)
and~\ref{prop:plausible}, and for~(c) the proof of Theorem~\ref{thm:joint}(c)
with any pair $(\theta_k,b)$ in the role of $(\theta_i,b^\star)$).

The constants in the proof are far from tight: the burn-in $T_1$ grows like
$(Bm/\kappa)^8$. The theorem is a statement about $\delta\to0$, and the
experiments of Appendices~\ref{app:game_tas} and~\ref{app:game_unlock}
measure how close the rules come at finite $\delta$.

\subsection{Zero Violations against a Few}
\label{app:discontinuity}

\begin{corollary}[Violations are a discontinuity]
\label{cor:discontinuity}
With $T_i^\star(\delta,v)$ as in Section~\ref{sec:unlocking}, let the response
sets be finite, let every $P_k^u$ give every response
positive probability, and let $\Gamma_k(c,\eps)>0$ for every $k$. Then
\[
\lim_{\delta\to0}\frac{T_i^\star(\delta,0)}{\log(1/\delta)}=\frac{1}{\Gamma_i(c,\eps)},
\qquad
\lim_{\delta\to0}\frac{T_i^\star(\delta,v)}{\log(1/\delta)}=\frac{1}{\Gtype_i(c,\eps)}
\quad\text{for every }v>0.
\]
\end{corollary}

\begin{proof}
Both limits use $\kl(1-\delta,\delta)/\log(1/\delta)\to1$ as $\delta\to0$.
Because responses are finite and have positive probability, the laws
$P_1^u,\dots,P_M^u$ are mutually absolutely continuous and $D_{\max}<\infty$.

\emph{Case $v=0$.} A procedure whose expected number of violations is zero
under every preference commits no violation $\P_k$-almost surely for every
$k$. By Proposition~\ref{prop:as_safe}(i) it selects probes from
$\cU(c,\eps)$ only, and Proposition~\ref{prop:lower_bound} gives
$\E_i[\tau]\ge\kl(1-\delta,\delta)/\Gamma_i(c,\eps)$. Conversely, Safe-TaS on
$\cU(c,\eps)$ with the stopping rule of
Proposition~\ref{prop:delta_correct}(i) commits no violation, because every
probe in $\cU(c,\eps)$ is admissible against the true partner, and it errs
with probability at most $\delta$. By Theorem~\ref{thm:attain}(a), applied
under each preference with $\Gamma_k(c,\eps)>0$, it stops almost surely, and
$\E_i[\tau]\le(1+o(1))\log(1/\delta)/\Gamma_i(c,\eps)$.

\emph{Case $v>0$.} Every procedure in the class satisfies
$\E_i[\tau]\ge(\kl(1-\delta,\delta)-vD_{\max})/\Gtype_i(c,\eps)$ by
Theorem~\ref{thm:violation_budget}, where
$\Gtype_i(c,\eps)\ge\Gamma_i(c,\eps)>0$ and $vD_{\max}$ does not depend on
$\delta$. Conversely, take the plausible-set rule with $\delta_s=6\min\{v,1\}/\pi^2$,
Safe-TaS within $\cU_t$, and the stopping rule of
Proposition~\ref{prop:delta_correct}(i). By Proposition~\ref{prop:plausible}
it commits at most $v$ violations in expectation under every preference and
errs with probability at most $\delta$. By Theorem~\ref{thm:attain}(b),
applied under each preference, it stops almost surely, and
$\E_i[\tau]\le(1+o(1))\log(1/\delta)/\Gtype_i(c,\eps)$.
\end{proof}

The corollary gives the two ends of the frontier of Theorem~\ref{thm:frontier}:
$\zeta_\delta\to0$ for a constant budget and $\zeta_\delta=\infty$ for $v=0$.
Its proof does not use Appendix~\ref{app:frontier}; its procedure is the
plausible-set rule with Safe-TaS, which follows no schedule.
Algorithm~\ref{alg:joint} states the joint-inference procedure of
Section~\ref{sec:joint}.

\begin{algorithm}[h]
\caption{Safe identification with joint inference}
\label{alg:joint}
\begin{algorithmic}[1]
\small
\REQUIRE models $\hP_{k,b}$ for $(k,b)\in[M]\times\cB$, budgets $(c,\eps)$,
level $\delta$, probing rule with forced exploration
\STATE $\cU_\cB\leftarrow\bigcap_{k}\bigcap_{b\in\cB}\cU^{k,b}(c,\eps)$;
\ $\ell_0(k,b)\leftarrow0$
\FOR{$t=1,2,\dots$}
\STATE select $u_t\in\cU_\cB$ by the probing rule; observe $Y_t$
\STATE $\ell_t(k,b)\leftarrow\ell_{t-1}(k,b)+\log\hp_{k,b}^{u_t}(Y_t)$ for all $(k,b)$
\STATE $\hat k\leftarrow\arg\max_k\max_b\ell_t(k,b)$
\STATE $Z_t\leftarrow\min_{j\ne\hat k}\bigl[\max_b\ell_t(\hat k,b)-\max_b\ell_t(j,b)\bigr]$
\IF{$Z_t\ge\log\bigl((M-1)|\cB|/\delta\bigr)$}
\STATE \textbf{return} $\theta_{\hat k}$
\ENDIF
\ENDFOR
\end{algorithmic}
\end{algorithm}

\subsection{Candidate Sets That Miss the Truth}
\label{app:offgrid_condition}

When the candidate models form one family and only the true parameter value
is missing from $\cB$, two divergences of the true laws give a sufficient
condition for the second claim of Corollary~\ref{cor:offgrid}, and a margin
keeps $\cU_\cB$ safe. For a probe set $\cV$, let
\begin{align*}
d_{\mathrm{apx}}(\cV)&:=\min_{b\in\cB}\max_{u\in\cV}\KL(P_i^u\Vert\hP_{i,b}^u),\\
d_{\mathrm{sep}}(\cV)&:=\min_{u\in\cV}\ \min_{j\ne i,\,b\in\cB}\KL(P_i^u\Vert\hP_{j,b}^u),
\end{align*}
the approximation error of the best candidate value for the true preference
and the separation of the true laws from every candidate model of another
preference. Write $r_{k,b}(u)$ and $J_{k,b}(u)$ for the risk and the task
value computed under $\hP_{k,b}^u$.

\begin{proposition}[A sufficient condition off the grid]
\label{prop:offgrid}
Let the response sets be finite and every candidate model give every
response positive probability.
(i) If $d_{\mathrm{apx}}(\cV)<d_{\mathrm{sep}}(\cV)$, then
$\hb_T(\theta_i)\to1$ almost surely under every adaptive policy on $\cV$.
(ii) Let the loss satisfy Assumption~\ref{ass:loss} for the true partner and
the candidate models, and let the task value be $J(u)=\E[g_u(Y)]$ with $g_u$
taking values in an interval of length $G$. If some $b\in\cB$ has
$\TV(P_i^u,\hP_{i,b}^u)\le t$ for every $u\in\cU$, then
$\cU_\cB\bigl(c-L_{\max}t/(1-\alpha),\ \eps-2Gt\bigr)\subseteq\cU^i(c,\eps)$.
\end{proposition}

\begin{proof}
\emph{(i)} Let $b$ attain $d_{\mathrm{apx}}(\cV)$. Both divergences below are
finite, so for every $u\in\cV$ and every alternative $(j,b')$ with $j\ne i$,
\[
\Delta_{(i,b),(j,b')}(u)=\KL(P_i^u\Vert\hP_{j,b'}^u)-\KL(P_i^u\Vert\hP_{i,b}^u)
\ge d_{\mathrm{sep}}(\cV)-d_{\mathrm{apx}}(\cV)>0.
\]
The log-likelihood ratios are bounded, hence sub-Gaussian, and the second
claim of Corollary~\ref{cor:offgrid} applies.

\emph{(ii)} Let $u$ lie in the left-hand set; then
$r_{i,b}(u)\le c-L_{\max}t/(1-\alpha)$ and
$J_{i,b}^{\mathrm{ref}}-J_{i,b}(u)\le\eps-2Gt$. The true and the model
losses are images of $P_i^u$ and $\hP_{i,b}^u$ under the same kernel, so
Lemma~\ref{lem:cvar_stability} and data processing give
$r_i(u)\le r_{i,b}(u)+L_{\max}t/(1-\alpha)\le c$. For every $u'$,
$|J_i(u')-J_{i,b}(u')|\le Gt$, so the reference values differ by at most $Gt$
and $J_i^{\mathrm{ref}}-J_i(u)\le J_{i,b}^{\mathrm{ref}}-J_{i,b}(u)+2Gt\le\eps$.
\end{proof}

Refining the grid shrinks $d_{\mathrm{apx}}$ and the margin of part~(ii), but it
can also lower $d_{\mathrm{sep}}$, a minimum over the grid. Suppose the
candidate models of each preference form a family in $\log b$ that contains the
truth at $b^\star$, and $\cB$ has a point within $h/2$ of $\log b^\star$. If the
total variation between members of the family is at most $L$ times the distance
in $\log b$, part~(ii) holds with $t=Lh/2$; where the divergence is locally
quadratic, $d_{\mathrm{apx}}=O(h^2)$. The learner does not know $P_i$ and can
evaluate neither divergence; a designer who can bound the truth to an interval
can bound both over that interval. The margin is conservative: at $\alpha=0.9$
it is $10L_{\max}t$. Appendix~\ref{app:offgrid_registered} tests both parts.

\section{A Closed-Form Instance of the Safety Bottleneck}
\label{app:analytic}

A one-dimensional model shows three effects of the safe set in closed form: it
can remove identifiability, it can make identification polynomially more
expensive as a budget shrinks, and it can leave the most informative safe probe
strictly below the most aggressive one.

\subsection{Model}
\label{app:analytic_model}

The learner chooses an intensity $x\in[0,1]$ and the partner gives a binary
response $Y\in\{0,1\}$. Under a scalar preference $\theta$,
\[
p_\theta(x):=\Pr(Y=1\mid\theta,x)=\phi\bigl(\beta\theta g(x)\bigr),
\qquad
\phi(z):=(1+e^{-z})^{-1},
\]
where $\beta>0$ is the partner's rationality and $g$, with $g(0)=0$, measures
how strongly the probe moves the response. Distinct preferences give distinct
response probabilities wherever $g(x)\ne0$. A response $Y=1$ triggers a loss
$L=1$ with probability $h(x)$, and $L=0$ otherwise, so that
$\Pr(L=1\mid\theta_i,x)=h(x)\,p_{\theta_i}(x)$ and the loss satisfies
Assumption~\ref{ass:loss}. For a Bernoulli loss with mean $q$,
$\CVaR_\alpha(L)=\min\{1,q/(1-\alpha)\}$, which gives the robust risk
\[
R(x)=\max_{k}\,\min\Bigl\{1,\frac{h(x)\,p_{\theta_k}(x)}{1-\alpha}\Bigr\}.
\]
The task degradation is $J_k^{\mathrm{ref}}-J_k(x)=t_0x^n$ for every $k$, with
$t_0,n>0$, and the robust set is
$\mathcal X(c,\eps)=\{x:\ R(x)\le c,\ t_0x^n\le\eps\}$. When $R$ is
nondecreasing this set is an interval $[0,\bar x(c,\eps)]$. Let
\[
d_{ij}(x):=\kl\bigl(p_{\theta_i}(x),p_{\theta_j}(x)\bigr),
\qquad
D_{ij}^\star(c,\eps):=\sup_{x\in\mathcal X(c,\eps)}d_{ij}(x).
\]
On any finite grid of intensities,
$\Gamma_i(c,\eps)\le\min_{j\ne i}D_{ij}^\star(c,\eps)$, with equality for
$M=2$. Below the cap at $1$, the risks of two preferences differ by
$h(x)\,|p_{\theta_i}(x)-p_{\theta_j}(x)|/(1-\alpha)$, which is the first bound
of Lemma~\ref{lem:risk_gap} with $L_{\max}=1$ multiplied by $h(x)$: the lemma
is tight here up to the probability that a response leads to a loss.

\subsection{Three Effects of the Safe Set}
\label{app:analytic_scaling}

\textbf{Safety can remove identifiability.} Suppose $g(x)=0$ for all
$x\le x_{\mathrm{id}}$. If $\mathcal X(c,\eps)\subseteq[0,x_{\mathrm{id}}]$,
every admissible response is a fair coin under every preference, and
$\Gamma_i(c,\eps)=0$. If some admissible $x$ has $g(x)\ne0$, strict monotonicity
of $\phi$ gives $d_{ij}(x)>0$ for every pair of distinct preferences, and
$\Gamma_i(c,\eps)>0$.

\textbf{Safety can make identification expensive.} Suppose that, as $x\to0$,
$g(x)=g_0x^r+o(x^r)$ and $h(x)=h_0x^m+o(x^m)$ with $g_0,h_0>0$ and $r,m>0$.
Expanding $\phi$ around $0$ and the binary relative entropy around $1/2$ gives
$d_{ij}(x)=\frac{\beta^2g_0^2(\theta_i-\theta_j)^2}{8}\,x^{2r}+o(x^{2r})$, and
the risk is $R(x)=\frac{h_0}{2(1-\alpha)}x^m+o(x^m)$. As the budgets shrink, the
largest admissible intensity is therefore
\[
\bar x(c,\eps)=(1+o(1))\,
\min\Bigl\{\Bigl(\frac{2(1-\alpha)c}{h_0}\Bigr)^{1/m},\
\Bigl(\frac{\eps}{t_0}\Bigr)^{1/n}\Bigr\},
\]
and Proposition~\ref{prop:lower_bound} gives, for every $\delta$-correct
procedure confined to the robust set,
\[
\E_i[\tau]\ \ge\
\frac{8\,\kl(1-\delta,\delta)}{\beta^2g_0^2(\theta_i-\theta_j)^2}\,
\bar x(c,\eps)^{-2r}(1+o(1))
\;=\;\Omega\Bigl(\log(1/\delta)\,\max\bigl\{c^{-2r/m},\eps^{-2r/n}\bigr\}\Bigr).
\]
The preference stays identifiable at every positive budget, and the cost of
identifying it diverges polynomially as either budget tightens.

\textbf{The most informative safe probe need not be the most aggressive.} For
preferences of the same sign, a large intensity drives both response
probabilities toward the same boundary. With $g(x)=x$, $\beta=4$, and
$\Theta=\{0.5,1.5\}$, the divergence $d_{ij}$ from $\theta_i=0.5$ to
$\theta_j=1.5$ is largest at $x^\star=0.852$, below the most aggressive probe
$x=1$, also when the budgets admit every $x\le1$.

\subsection{Continuous Preferences: a Local Condition}
\label{app:continuous}

For a preference parameter $\theta\in\mathbb R^d$ with differentiable response
densities, let $F_u(\theta)$ be the Fisher information of probe $u$. The local
counterpart of $\Gamma_i(c,\eps)>0$ is that some design $q$ on the robust set has
$\E_{u\sim q}[F_u(\theta)]\succ0$. For a finite robust set this holds if and only
if $\bigcap_{u\in\cU(c,\eps)}\ker F_u(\theta)=\{0\}$: the quadratic form
$\E_{u\sim q}[v^\top F_u(\theta)v]$ is a sum of nonnegative terms, so it vanishes
under the uniform design exactly when $v$ lies in every kernel. A direction of
preference space that no safe probe excites is the continuous
analogue of an alternative that responds to every safe probe as the true
preference does. Sequential guarantees for continuous preference classes are
outside the scope of this paper.

\section{The Safety--Information Frontier: Proofs}
\label{app:frontier}

This section proves the results of Sections~\ref{sec:gated}
and~\ref{sec:two_roles}. The model is exact throughout: the procedure knows
the response laws; given the history and the current probe $u$, the response
has law $P_k^u$ under $\theta_k$; and the stopping time and the returned preference are adapted to the history,
internal randomization included.

\begin{assumption}[Finite responses with full support]
\label{ass:finite}
Every response set is finite, and every response law $P_k^u$ gives every
response positive probability.
\end{assumption}

\paragraph{Conventions of this section.}
The budgets $(c,\eps)$ are fixed and omitted: $\cU^k=\cU^k(c,\eps)$,
$\cR=\cU(c,\eps)=\bigcap_k\cU^k$ is the robust set, $\Gamma_i(\cR)$ is the
robust rate $\Gamma_i(c,\eps)$, and $\Gtype_i=\Gamma_i(\cU^i)$. No result of
this section uses how the type-wise sets are defined: they may be arbitrary
subsets of $\cU$. We write $D^i_j(u):=\KL(P_i^u\Vert P_j^u)$, the quantity
$D_j(u)$ of Section~\ref{sec:gated} when $\theta_i$ is fixed, $m$ for the
number of probes, and $[M]=\{1,\dots,M\}$, and we identify $\theta_k$ with
its index $k$. Under Assumption~\ref{ass:finite} there is $B<\infty$ with
$|\log(p_k^u(y)/p_l^u(y))|\le B$ for all $k,l,u,y$, so that
$D^i_j(u)\in[0,B]$. Rounds are encounters, and round $t\le\tau$ is a
violation under $\theta_i$ if $u_t\notin\cU^i$. Several letters are local to
this section: $\xi$ is a small
proof parameter and the exploration share of the procedure,
$L=\log(1/\delta)$ and $\bar L=\log((M-1)/\delta)$ are thresholds and not
losses, $K$ is the number of phases of a schedule and not the number of
alternatives of Section~\ref{sec:joint}, $\beta_t$ is the plausible-set
threshold, and $\kappa$ is defined in Appendix~\ref{app:gated_upper}.

\paragraph{Likelihood ratios.}
With $h_t$, $\cF_t$ and $\cG_t$ as in Appendix~\ref{app:prelim}, let
$\ell_t(k):=\sum_{s\le t}\log p_k^{u_s}(Y_s)$ and
$\Lambda^{ij}_t:=\ell_t(i)-\ell_t(j)$. Under Assumption~\ref{ass:finite}
all $\P_k$ are mutually absolutely continuous on every $\cF_t$ and $\cG_t$,
and two standard facts hold. (a) For a stopping time $\tau$ and an event
$A\in\cF_\tau$ with $A\subseteq\{\tau<\infty\}$,
$\P_j(A)=\E_i[e^{-\Lambda^{ij}_\tau}\ind_A]$. (b) For an event $A\in\cG_t$,
$\P_j(A)=\E_i[e^{-\Lambda^{ij}_{t-1}}\ind_A]$: the density of
$(h_t,u_t)$ under $\P_j$ with respect to $\P_i$ is
$\prod_{s<t}p_j^{u_s}(Y_s)/p_i^{u_s}(Y_s)$, because the kernel that selects
$u_t$ given $h_t$ is the same under every preference.

\subsection{Schedules and the Gated Value}
\label{app:gated}

For a probe $u$ let $N(u):=\{k:u\notin\cU^k\}$ be the set of preferences
that $u$ endangers, those against which $u$ is unsafe, and for $E\subseteq[M]$ let
\[
\cA(E):=\{u\in\cU:\ N(u)\subseteq E\}.
\]
$\cA(E)$ is the set of probes that are safe against every preference outside
$E$. It is nondecreasing in $E$, $\cA(\emptyset)=\cR$, and
$\cA([M]\setminus\{i\})=\cU^i$.

\begin{definition}[Schedules and the gated value]
\label{def:schedule}
Fix a preference $\theta_i$, a gate level $a\ge0$ and a target $b>0$. An
\emph{$(a,b)$-schedule for $\theta_i$} consists of an integer $K\ge0$, sets
$\emptyset=E_0\subseteq E_1\subseteq\dots\subseteq E_K\subseteq[M]\setminus\{i\}$,
and vectors $w_k\in\R_+^{\cA(E_k)}$, $k=0,\dots,K$, such that
\begin{align}
\sum_{l<k}\ \sum_{u\in\cA(E_l)}w_l(u)\,D^i_j(u)&\ \ge\ a
&&\text{for }1\le k\le K\text{ and }j\in E_k,\tag{G}\label{eq:gate}\\
\sum_{l\le K}\ \sum_{u\in\cA(E_l)}w_l(u)\,D^i_j(u)&\ \ge\ b
&&\text{for every }j\ne i.\tag{T}\label{eq:target}
\end{align}
Its \emph{length} is $\sum_{k}\sum_uw_k(u)$. $V_i(a,b)$ is the infimum of the
lengths of $(a,b)$-schedules for $\theta_i$ ($+\infty$ if there is none), and
$V_i(a):=V_i(a,1)$.
\end{definition}

Phase $k$ of a schedule spends time $w_k(u)$ on probe $u$. A probe that is
unsafe against $\theta_j$ can appear only in phases $k$ with $j\in E_k$, and
\eqref{eq:gate} requires that the evidence against $\theta_j$ collected in
earlier phases has reached $a$. Lemma~\ref{lem:gated_control} shows that $V_i(a)$ is the gated value of
Definition~\ref{def:gated}; the sets $E_k$ record which coordinates of the
evidence have crossed $a$.

\begin{lemma}[Basic properties]
\label{lem:gated_basic}
Fix $\theta_i$.
\begin{enumerate}[label=(\roman*)]
\item $V_i(a,b)=b\,V_i(a/b)$, and $V_i(a)$ is nondecreasing in $a$.
\item $V_i(0)=1/\Gtype_i$ and $V_i(a)\le1/\Gamma_i(\cR)$ for every $a$
(with $1/0=\infty$).
\item For a fixed chain $E_0\subsetneq\dots\subsetneq E_K$, the smallest length
is the value of a linear program whose right-hand side is affine in $a$.
$V_i(a)$ is the minimum of these values over the finitely many chains, and the
infimum is attained when finite. Either $V_i=+\infty$ on $(0,\infty)$, or $V_i$ is finite,
continuous and piecewise linear on $[0,\infty)$; the second case holds
whenever $\Gamma_i(\cR)>0$.
\item For $0\le a\le a'\le1$,
$V_i(a)\le\frac a{a'}V_i(a')+\bigl(1-\frac a{a'}\bigr)V_i(0)$: on $(0,1]$ the
secant slope $(V_i(a)-V_i(0))/a$ is nondecreasing. In particular, if
$\Gamma_i(\cR)>0$, then
$V_i(a)\le a/\Gamma_i(\cR)+(1-a)/\Gtype_i$ for $a\in[0,1]$.
\item Let $G_i:=\bigcup_{u\in\cU^i}N(u)$ and
$d_j^{\cR}:=\max_{u\in\cR}D^i_j(u)$. If $\Gamma_i(\cR)>0$, then
$V_i(a)=1/\Gamma_i(\cR)$ for every
$a\ge\bar a_i:=\max_{j\in G_i}d_j^{\cR}/\Gamma_i(\cR)$, with $\bar a_i:=0$ if
$G_i=\emptyset$. (Since $d_j^{\cR}\ge\Gamma_i(\cR)$, $\bar a_i\ge1$ when
$G_i\ne\emptyset$. The threshold is sufficient and need not be the smallest
exponent with this property.)
\item If $M=2$ and $\Gamma_i(\cR)>0$, then
$V_i(a)=\min(a,1)/\Gamma_i(\cR)+(1-\min(a,1))/\Gtype_i$.
\end{enumerate}
\end{lemma}

\begin{proof}
(i) Multiplying every $w_k$ by $b$ maps $(a/b,1)$-schedules onto
$(a,b)$-schedules. An $(a',1)$-schedule is an $(a,1)$-schedule for $a\le a'$.

(ii) For $a=0$, \eqref{eq:gate} is void, so $K=1$, $E_1=[M]\setminus\{i\}$,
$w_0=0$ is admissible with any $w_1\in\R_+^{\cU^i}$ satisfying
\eqref{eq:target}; conversely every schedule uses probes of $\cU^i$ only. The
smallest $\sum_uw(u)$ with $\sum_uw(u)D^i_j(u)\ge1$ for all $j$ is
$1/\Gtype_i$. A schedule with $K=0$ uses $\cR$ and has smallest length
$1/\Gamma_i(\cR)$.

(iii), first part. Consecutive equal sets can be merged, so chains may be
taken strict, and there are finitely many. For a fixed chain the constraints
\eqref{eq:gate}--\eqref{eq:target} are linear in $(w_k)$ with right-hand side
$a$ or $1$. The value of a linear program is a convex piecewise-linear
function of its right-hand side on the closed interval of $a$ where it is
feasible, and it is attained there. For $a>0$ the feasibility of a chain does
not depend on $a$: if $(w_k)$ is feasible at level $a$, then $(cw_k)$ with
$c:=\max(a'/a,1)$ is feasible at level $a'$. Hence each chain value is either
$+\infty$ on $(0,\infty)$ or finite, convex and piecewise linear there, and
$V_i$, the minimum of finitely many such functions, is either $+\infty$ on
$(0,\infty)$ or finite, continuous and piecewise linear there. If
$\Gamma_i(\cR)>0$, a design on $\cR$ raises every coordinate, so every chain
is feasible for every $a$.

(iv) If $a=0$ or $V_i(a')=\infty$ there is nothing to prove (with
$0\cdot\infty:=0$). Otherwise let $(E_k,w_k)_{k\le K}$ be an optimal
$(a',1)$-schedule, which exists by the first part of (iii), $c:=a/a'$, and
$w^\star\in\R_+^{\cU^i}$ optimal for $a=0$. Use the phases $(E_k,cw_k)$,
$k\le K$, followed by one phase with $E_{K+1}:=[M]\setminus\{i\}$ and weights
$(1-c)w^\star$. The gates of the first $K$ phases hold at level $ca'=a$. By
\eqref{eq:target} for the original schedule, every coordinate has reached
$c\ge a$ before the last phase, because $a'\le1$; this is \eqref{eq:gate} for
$E_{K+1}$. The final evidence is at least $c+(1-c)=1$, and the length is
$cV_i(a')+(1-c)V_i(0)$. The particular case is $a'=1$ with
$V_i(1)\le1/\Gamma_i(\cR)$ from (ii).

(iii), continuity at $0$. If $V_i$ is finite on $(0,\infty)$, (iv) with $a'=1$
gives $V_i(0)\le V_i(a)\le V_i(0)+aV_i(1)$ for $a\in(0,1]$, so $V_i$ is
continuous at $0$, and it is linear on an interval $[0,a_0]$ because each of
the finitely many chain values is piecewise linear.

(v) Let $a\ge\bar a_i$ and take any schedule. If it uses probes of $\cR$ only,
its length is at least $1/\Gamma_i(\cR)$. Otherwise let $k\ge1$ be the first
phase in which a probe $u\notin\cR$ has positive weight, and take
$j\in N(u)\subseteq E_k$, so $j\in G_i$. By \eqref{eq:gate} the phases before
$k$, which use $\cR$ only, collect $a$ against $\theta_j$, so their length is
at least $a/d_j^{\cR}\ge1/\Gamma_i(\cR)$. With (ii) this gives equality.

(vi) There is one alternative $j$. Chains are $K=0$, with value
$1/\Gamma_i(\cR)$ where $\Gamma_i(\cR)=\max_{u\in\cR}D^i_j(u)$, and $K=1$ with
$E_1=\{j\}$, whose value is the minimum of $|w_0|+|w_1|$ subject to
$\Gamma_i(\cR)|w_0|\ge a$ and
$\Gamma_i(\cR)|w_0|+\Gtype_i|w_1|\ge1$, that is,
$a/\Gamma_i(\cR)+(1-a)_+/\Gtype_i$. The smaller of the two is the claim.
\end{proof}

\begin{lemma}[Control form]
\label{lem:gated_control}
The value $V_i(a)=V_i(a,1)$ of Definition~\ref{def:schedule} is the gated
value of Definition~\ref{def:gated}: it is the smallest $T\ge0$ (a minimum,
and $+\infty$ if there is none) for which there is a measurable
$q:[0,T]\to\Delta(\cU^i)$ such that, with
$x_j(t):=\int_0^t\sum_uq_s(u)D^i_j(u)\,ds$,
\[
q_t(u)>0\ \Longrightarrow\ x_j(t)\ge a\ \ \text{for all }j\in N(u)
\quad(\text{a.e. }t),
\qquad x_j(T)\ge1\ \ \text{for all }j\ne i .
\]
\end{lemma}

\begin{proof}
Given a schedule $(E_k,w_k)_{k\le K}$, run the phases one after the other,
phase $k$ with the constant design $w_k/|w_k|$ for time $|w_k|$. A probe used
in phase $k$ has $N(u)\subseteq E_k$, and by \eqref{eq:gate} every coordinate
of $E_k$ is at least $a$ when phase $k$ starts; \eqref{eq:target} is the
terminal condition. Conversely, given $q$, the set
$E(t):=\{j\in G_i:x_j(t)\ge a\}$ is nondecreasing in $t$, right-continuous
because each $\{t:x_j(t)\ge a\}$ is closed, and takes finitely many values $E_0\subsetneq\dots\subsetneq E_K$ on
intervals $[t_k,t_{k+1})$; if $E(0)\ne\emptyset$ then $a=0$, a case covered
by Lemma~\ref{lem:gated_basic}(ii). Let $w_k(u):=\int_{t_k}^{t_{k+1}}q_t(u)\,dt$.
For a.e.\ $t$ in the $k$-th interval, $q_t(u)>0$ implies
$N(u)\subseteq E(t)=E_k$, so $w_k$ is supported on $\cA(E_k)$. For
$j\in E_k=E(t_k)$, $x_j(t_k)\ge a$ by definition, which is
\eqref{eq:gate}. The length is $T$.
\end{proof}

\subsection{Lower Bound for Every Procedure}
\label{app:gated_lower}

Conditions (b) and (c) of the next theorem separate the two ways in which the
budget enters.

\begin{theorem}[Gated lower bound]
\label{thm:gated_lower}
Let Assumption~\ref{ass:finite} hold, fix $\theta_i$, $\delta\in(0,1/2)$ and
$v>0$, and write $L:=\log(1/\delta)$. Consider a procedure that
\begin{enumerate}[label=(\alph*)]
\item returns $\theta_i$ with probability at least $1-\delta$ under $\theta_i$
and at most $\delta$ under every $\theta_j$, $j\ne i$;
\item commits at most $v$ violations in expectation under $\theta_i$;
\item under every $\theta_j$, $j\ne i$, commits a violation with probability
at most $v$.
\end{enumerate}
Let $\xi\in(0,1/4)$, let
$a:=\bigl(\log(1/v)/L-3\xi\bigr)_+/(1-3\xi)$, and let $W$ be any number with
$0<W\le V_i(a)$ and $W<\infty$. Then
\begin{equation}
\P_i\bigl(\tau<(1-3\xi)\,W\,L\bigr)\ \le\ \delta+(M-1)(m+1)\,\delta^{\xi}
+\frac{vB}{\xi L}+2(M-1)\exp\Bigl(-\frac{\xi^2L}{2B^2W}\Bigr)=:p ,
\label{eq:gated_lower_prob}
\end{equation}
and therefore $\E_i[\tau]\ge(1-p)(1-3\xi)\,W\,L$.
\end{theorem}

Conditions (b) and (c) hold for every procedure whose expected number of
violations is at most $v$ under every preference.

\begin{proof}
Let $n:=\lceil(1-3\xi)WL\rceil-1$, so that $\{\tau<(1-3\xi)WL\}=\{\tau\le n\}$
and $n\le WL$. Let $\hat k$ be the returned index. Define the events
\begin{align*}
\cE_1&:=\{\tau<\infty,\ \hat k=i\},\\
\cE_2&:=\bigcap_{j\ne i}\{\tau=\infty\}\cup\{\hat k\ne i\}\cup\{\Lambda^{ij}_\tau\ge(1-\xi)L\},\\
\cE_3&:=\bigcap_{j\ne i}\ \bigcap_{u:\,j\in N(u)}\{\sigma_u=\infty\}\cup
\{\Lambda^{ij}_{\sigma_u-1}\ge\log(1/v)-\xi L\},\\
\cE_4&:=\{N^{\mathrm{viol}}<\xi L/B\},\\
\cE_5&:=\bigcap_{j\ne i}\Bigl\{\max_{t\le n\wedge\tau}\Bigl|\Lambda^{ij}_t-\sum_{s\le t}D^i_j(u_s)\Bigr|\le\xi L\Bigr\},
\end{align*}
where $\sigma_u:=\inf\{t\le\tau:u_t=u\}$ and
$N^{\mathrm{viol}}:=\#\{t\le\tau:u_t\notin\cU^i\}$.

\emph{Probabilities.} $\P_i(\cE_1^c)\le\delta$ by (a). For $\cE_2$, apply fact
(a) to $A:=\{\tau<\infty,\hat k=i,\Lambda^{ij}_\tau<(1-\xi)L\}$:
$\delta\ge\P_j(\hat k=i)\ge\P_j(A)\ge e^{-(1-\xi)L}\P_i(A)$, so
$\P_i(A)\le\delta^{\xi}$, and $\P_i(\cE_2^c)\le(M-1)\delta^\xi$. For
$\cE_3$, fix $j\ne i$ and $u$ with $j\in N(u)$, and let
$A_t:=\{\sigma_u=t,\ \Lambda^{ij}_{t-1}<\log(1/v)-\xi L\}\in\cG_t$. Under
$\theta_j$ the first use of $u$ is a violation, so by (c) and fact (b),
\[
v\ \ge\ \P_j(\sigma_u<\infty)\ \ge\ \sum_t\P_j(A_t)
=\sum_t\E_i\bigl[e^{-\Lambda^{ij}_{t-1}}\ind_{A_t}\bigr]
\ \ge\ v\,e^{\xi L}\sum_t\P_i(A_t),
\]
so $\P_i(\bigcup_tA_t)\le\delta^\xi$ and
$\P_i(\cE_3^c)\le(M-1)m\,\delta^\xi$. $\P_i(\cE_4^c)\le vB/(\xi L)$ by (b)
and Markov's inequality. For $\cE_5$, given $\cG_s$ the increment
$\log(p_i^{u_s}(Y_s)/p_j^{u_s}(Y_s))$ has mean $D^i_j(u_s)$ and lies in
$[-B,B]$, so by Hoeffding's lemma
$\exp(\lambda\sum_{s\le t}[\cdot]-t\lambda^2B^2/2)$ is a supermartingale for
every $\lambda$, and the maximal inequality for the process stopped at
$\tau$ gives
$\P_i(\max_{t\le n\wedge\tau}|\cdot|>\xi L)\le2\exp(-\xi^2L^2/(2nB^2))
\le2\exp(-\xi^2L/(2B^2W))$ (for $n=0$ the event $\cE_5^c$ is empty). The sum of
the five bounds is $p$.

\emph{On $\cE:=\bigcap_r\cE_r$ and $\{\tau\le n\}$ we construct a schedule.}
For $t\le\tau$ let
$E(t):=\bigcup\{N(u):u\in\cU^i,\ \sigma_u\le t\}\subseteq[M]\setminus\{i\}$.
This set-valued function is nondecreasing in $t$; let
$\emptyset=E_0\subsetneq E_1\subsetneq\dots\subsetneq E_K$ be its distinct
values together with $E_0=\emptyset$, let $t_k$ be the first round with
$E(t_k)=E_k$ for $k\ge1$, and call phase $k$ the set of rounds $t\le\tau$ with
$E(t)=E_k$ (phase $0$ is the set of rounds before $t_1$). For $u\in\cU^i$ let
$w_k(u):=L^{-1}\#\{t\text{ in phase }k:u_t=u\}$. A probe $u\in\cU^i$ played in
round $t$ has $\sigma_u\le t$, hence $N(u)\subseteq E(t)$ and
$u\in\cA(E(t))$, so $w_k\in\R_+^{\cA(E_k)}$.

\emph{Gates.} Let $k\ge1$ and $j\in E_k\setminus E_{k-1}$. Then $j\in N(u)$ for
a probe $u\in\cU^i$ with $\sigma_u=t_k$. On $\cE_3$,
$\Lambda^{ij}_{t_k-1}\ge\log(1/v)-\xi L$; on $\cE_5$,
$\sum_{s<t_k}D^i_j(u_s)\ge\log(1/v)-2\xi L$; on $\cE_4$ the rounds with
$u_s\notin\cU^i$ contribute less than $\xi L$. The rounds before $t_k$ with
$u_s\in\cU^i$ are exactly those of phases $l<k$, so
$\sum_{l<k}\sum_uw_l(u)D^i_j(u)\ge\log(1/v)/L-3\xi$. For $j\in E_{k'}$ with
$k'<k$ the same bound holds because the left side is nondecreasing in $k$.

\emph{Target.} On $\cE_1\cap\cE_2$, $\Lambda^{ij}_\tau\ge(1-\xi)L$ for every
$j\ne i$, and as above
$\sum_{l\le K}\sum_uw_l(u)D^i_j(u)\ge1-3\xi$.

Hence $(E_k,w_k)_{k\le K}$ is a
$\bigl((\log(1/v)/L-3\xi)_+,\,1-3\xi\bigr)$-schedule of length at most
$\tau/L$, and by Lemma~\ref{lem:gated_basic}(i),
$\tau\ge L\,(1-3\xi)\,V_i(a)\ge(1-3\xi)WL>n$, a contradiction with
$\tau\le n$. Therefore $\{\tau\le n\}\subseteq\cE^c$, which is
\eqref{eq:gated_lower_prob}. Finally
$\E_i[\tau]\ge(1-3\xi)WL\cdot\P_i(\tau\ge(1-3\xi)WL)$.
\end{proof}

\begin{remark}[Scope of the bound]
\label{rem:gated_lower_uses}
No identifiability assumption is needed: if $V_i(a)=\infty$, the bound holds for
every finite $W$. The term $vB/(\xi L)$ is small when $v=o(\log(1/\delta))$. For
budgets of order $\log(1/\delta)$ it does not vanish, and
Theorem~\ref{thm:frontier} does not cover such budgets;
Theorem~\ref{thm:violation_budget} still applies.
\end{remark}

\subsection{Scheduled Unlocking and the Upper Bound}
\label{app:gated_upper}

Assume $\Gamma_k(\cR)>0$ for every $k$: for every ordered pair $k\ne j$ some
robust probe has $D^k_j(u)>0$. Let
\[
\kappa:=\min_k\min_{j\ne k}\frac1{|\cR|}\sum_{u\in\cR}D^k_j(u)>0 .
\]
The procedure combines three parts. The plausible-set rule of Proposition~\ref{prop:plausible}
decides which probes may be used; a schedule of
Definition~\ref{def:schedule}, computed for the maximum-likelihood
preference, decides which of them to use; the likelihood-ratio rule stops.

\paragraph{Scheduled unlocking, $\Pi_\xi(\delta,v)$.}
Parameters: $\delta\in(0,1/2)$, $v\in(0,1]$, $\xi\in(0,1/2)$. Let
\[
\bar L:=\log\frac{M-1}\delta,\quad\delta_s:=\frac{6v}{\pi^2},\quad
\beta_t:=\log\frac{M(t+1)^2}{\delta_s},\quad
H:=\Bigl\lceil\frac{2\bar L}{\xi\kappa}\Bigr\rceil,\quad
a^+:=\frac{\beta_H/\bar L+\xi}{1-\xi},\quad b^+:=\frac{1+\xi}{1-\xi}.
\]
Since $v\le1$, $\beta_t>0$ and $a^+>0$. For every $g\in[M]$ fix an optimal
$(a^+,b^+)$-schedule $(E^g_k,w^g_k)_{k\le K_g}$ for $\theta_g$ with a strict
chain and with phases of positive length $d^g_k:=\sum_uw^g_k(u)>0$. Such a
schedule exists: an optimal schedule with a strict chain exists by
Lemma~\ref{lem:gated_basic}(iii); a phase $k\ge1$ of length zero can be removed
together with its set, which leaves \eqref{eq:gate} and \eqref{eq:target}
unchanged; and phase $0$ has positive length, by \eqref{eq:gate} for $E_1$ and
$a^+>0$ if $K_g\ge1$, and by \eqref{eq:target} if $K_g=0$. In particular
$K_g\le M-1$. Let $q^g_k:=w^g_k/d^g_k$, $s^g_k:=\sum_{l<k}d^g_l$, and
$V^+_g:=\sum_kd^g_k=V_g(a^+,b^+)$. Let $\hat g_t$ be the smallest maximizer of
$\ell_t$, with $\hat g_0:=1$. As in Proposition~\ref{prop:plausible},
$\Theta_t:=\{\theta_k:\max_{k'}\ell_t(k')-\ell_t(k)\le\beta_t\}$ and
$\cU_t:=\bigcap_{\theta_k\in\Theta_t}\cU^k$.

In round $t+1$ let $g:=\hat g_t$.
\begin{itemize}
\item If $t/\bar L<V^+_g$, let $k$ be the largest index with
$s^g_k\le t/\bar L$, and let $q:=q^g_k$ if the support of $q^g_k$ is
contained in $\cU_t$ and $q:=\mathrm{unif}(\cR)$ otherwise.
\item If $t/\bar L\ge V^+_g$, the schedule has ended and $q$ may be any
distribution on $\cU_t$ determined by the history, for instance the max-min
design of $\cU_t$ for $\theta_g$.
\end{itemize}
Draw $u_{t+1}$ from $(1-\xi)\,q+\xi\,\mathrm{unif}(\cR)$. Stop at the first
$t$ with $\max_k\min_{j\ne k}[\ell_t(k)-\ell_t(j)]\ge\bar L$ and return the
maximizer.

The schedule clock is the round counter. It is not reset when the
maximum-likelihood preference changes; rounds played before that preference
settles are simply lost to the schedule, and the proof charges $B$ for each.

\begin{theorem}[Achievability]
\label{thm:gated_upper}
Let Assumption~\ref{ass:finite} hold and $\Gamma_k(\cR)>0$ for every $k$. For
all $\delta,v,\xi$ as above and under every preference, $\Pi_\xi(\delta,v)$
stops almost surely, returns the true preference with probability at least
$1-\delta$, and commits at most $v$ violations in expectation (hence a
violation with probability at most $v$). There are finite numbers $L_0$
and $C_\xi$ that depend on $(\xi,\kappa,B,M)$ only such that, whenever
$\bar L\ge L_0$, for every $i$,
\[
\E_i[\tau]\ \le\ V_i(a^+,b^+)\,\bar L+2+C_\xi .
\]
\end{theorem}

\begin{proof}
\emph{Safety and correctness.} Every probe in the support of
$(1-\xi)q+\xi\,\mathrm{unif}(\cR)$ lies in $\cU_t$, since
$\cR\subseteq\cU_t$. Proposition~\ref{prop:plausible} applies
to every selection rule within $\cU_t$: a violation in round $t+1$ under
$\theta_k$ requires $\theta_k\notin\Theta_t$, which has probability at most
$\delta_s/(t+1)^2$. Hence at most $(\pi^2/6)\delta_s=v$ violations in
expectation, and a violation with probability at most $v$, under every
preference. The stopping rule returns a wrong preference with probability at
most $\delta$ for every probing rule (Proposition~\ref{prop:delta_correct}(i)). Almost-sure stopping
follows from Steps 1 and 2 below, which hold for every $\bar L$ and every true
preference: $\P_i(\tau>T)\le\P_i(\cE_T^c)\to0$ for $T\ge H$.

\emph{Notation.} Fix the true preference $\theta_i$ and drop the superscript
$i$ from its schedule: $(E_k,w_k,d_k,q_k,s_k)_{k\le K}$, with $K\le M-1$ and
length $V^+:=V_i(a^+,b^+)=\sum_kd_k$; put $s_{K+1}:=V^+$. Extend the run
beyond $\tau$ with the same selection rule. Let $\tilde q_s$ be the
distribution from which $u_s$ is drawn; it is $\cF_{s-1}$-measurable. Let
$X^j_s:=\log(p_i^{u_s}(Y_s)/p_j^{u_s}(Y_s))$ and
$D_j(\tilde q_s):=\sum_u\tilde q_s(u)D^i_j(u)=\E_i[X^j_s\mid\cF_{s-1}]$. Then
$\Lambda^{ij}_t-\sum_{s\le t}D_j(\tilde q_s)$ is a martingale whose increments
lie in an interval of length $3B$. Let
\[
\eta:=\frac{\xi^2\kappa}{8},\qquad
\cE_T:=\Bigl\{\Bigl|\Lambda^{ij}_t-\sum_{s\le t}D_j(\tilde q_s)\Bigr|\le\eta t
\ \text{ for all }j\ne i\text{ and all }t\in[\sqrt T,T]\Bigr\}.
\]
By the Azuma--Hoeffding inequality,
$\P_i(\cE_T^c)\le\sum_{t\ge\sqrt T}2(M-1)\exp(-2\eta^2t/(9B^2))=:c_T$, and
$C_\xi:=\sum_{T\ge1}c_T<\infty$ depends on $(\xi,\kappa,B,M)$ only.

\emph{Step 1: the maximum-likelihood preference settles.} Every $\tilde q_s$
puts mass $\xi$ on $\mathrm{unif}(\cR)$, so $D_j(\tilde q_s)\ge\xi\kappa$.
On $\cE_T$, for $t\in[\sqrt T,T]$ and $j\ne i$,
$\Lambda^{ij}_t\ge(\xi\kappa-\eta)t\ge\xi\kappa t/2>0$. Hence
$\hat g_t=i$ for every $t\in[\lceil\sqrt T\rceil,T]$.

\emph{Step 2: late rounds.} If $T\ge H$, then on $\cE_T$,
$\Lambda^{ij}_T\ge\xi\kappa T/2\ge\bar L$ for every $j\ne i$. Since
$\max_k\min_{j\ne k}[\ell_T(k)-\ell_T(j)]\ge\min_{j\ne i}\Lambda^{ij}_T$, the
procedure has stopped by round $T$.

\emph{Step 3: the gates open on schedule.} Let $L_0$ be such that
$\bar L\ge L_0$ implies
\begin{equation}
B\bigl(M+\sqrt{H}+3\bigr)+\eta H<\xi\bar L/2 ;
\label{eq:gated_Lbig}
\end{equation}
this is possible with $L_0=L_0(\xi,\kappa,B,M)$ because
$H\le2\bar L/(\xi\kappa)+1$ and $\eta H\le\xi\bar L/4+\eta$. Let
$\bar L\ge L_0$ and $T\le H$. We claim that on $\cE_T$, for every
$t\in[\lceil\sqrt T\rceil,T]$ with $t/\bar L<V^+$, the design $q_{k(t)}$ of
the phase $k(t):=\max\{k:s_k\le t/\bar L\}$ has its support in $\cU_t$, so that
$\tilde q_{t+1}=(1-\xi)q_{k(t)}+\xi\,\mathrm{unif}(\cR)$. The proof is by
induction on $t$. If $k(t)=0$ the support lies in $\cA(\emptyset)=\cR$. Let
$k:=k(t)\ge1$ and $j\in E_k$. For each $l<k$, the rounds $s$ with
$(s-1)/\bar L\in[s_l,s_{l+1})$ number at least $d_l\bar L-1$ and satisfy
$s\le t$, because $s_{l+1}\le s_k\le t/\bar L$. At most $\lceil\sqrt T\rceil$
rounds $s$ have $s-1<\lceil\sqrt T\rceil$; for every other such round the
induction hypothesis applies to $s-1$ and gives
$\tilde q_s=(1-\xi)q_l+\xi\,\mathrm{unif}(\cR)$. Therefore, using
\eqref{eq:gate} for the schedule, $D^i_j\le B$ and $K\le M-1$,
\[
\sum_{s\le t}D_j(\tilde q_s)\ \ge\ (1-\xi)\bar L\sum_{l<k}d_l\sum_uq_l(u)D^i_j(u)
-B(M+\sqrt T+1)\ \ge\ (1-\xi)a^+\bar L-B(M+\sqrt T+1).
\]
Since $(1-\xi)a^+\bar L=\beta_H+\xi\bar L$, on $\cE_T$ and by
\eqref{eq:gated_Lbig},
$\Lambda^{ij}_t\ge\beta_H+\xi\bar L-B(M+\sqrt T+1)-\eta T>\beta_H\ge\beta_t$.
Since $\max_{k'}\ell_t(k')-\ell_t(j)\ge\Lambda^{ij}_t$, every $\theta_j$ with
$j\in E_k$ is outside $\Theta_t$, so
$\cU_t\supseteq\cA(E_k)\supseteq\operatorname{supp}q_k$: a probe of
$\cA(E_k)$ is safe against every preference outside $E_k$. This proves the
claim.

\emph{Step 4: stopping on schedule.} Let $\bar L\ge L_0$ and $T\le H$ with
$T\ge V^+\bar L+1$. Every round $s$ with $(s-1)/\bar L<V^+$ satisfies
$s\le T$. Counting as in Step 3 over all phases $l\le K$, using
\eqref{eq:target} for the schedule and $D_j(\tilde q_s)\ge0$ for the
remaining rounds, on $\cE_T$ and for every $j\ne i$,
\[
\Lambda^{ij}_T\ \ge\ (1-\xi)\,b^+\bar L-B(M+\sqrt T+2)-\eta T
\ >\ (1+\xi)\bar L-\xi\bar L/2\ \ge\ \bar L ,
\]
so the procedure has stopped by round $T$, whatever it plays after the
schedule has ended.

\emph{Conclusion.} Let $T_\delta:=\lceil V^+\bar L\rceil+1$. By Steps 2 and 4,
for $\bar L\ge L_0$ and every $T\ge T_\delta$, $\{\tau>T\}\subseteq\cE_T^c$.
Hence
$\E_i[\tau]=\sum_{T\ge0}\P_i(\tau>T)\le T_\delta+C_\xi\le V^+\bar L+2+C_\xi$.
\end{proof}

\begin{remark}[Zero violations]
\label{rem:gated_variants}
Let $\Pi^{\cR}_\xi(\delta)$ be the same procedure with, for every $g$,
the schedule that has $K_g=0$ and uses the optimal design of $\cR$ for
$\theta_g$ for time $b^+/\Gamma_g(\cR)$, followed by designs on $\cR$. It
never leaves $\cR$ and commits no violation. Steps 1, 2 and 4, in which no
gate occurs, give
$\E_i[\tau]\le\frac{1+\xi}{1-\xi}\bar L/\Gamma_i(\cR)+2+C_\xi$ for
$\bar L\ge L_0$.
\end{remark}

\subsection{Proof of Theorem~\ref{thm:frontier}}
\label{app:gated_frontier}

The procedures $\Pi_\xi(\delta,\min(v_\delta,1))$ and, for $v_\delta=0$,
$\Pi^{\cR}_\xi(\delta)$ of Appendix~\ref{app:gated_upper} are what
Section~\ref{sec:gated} calls scheduled unlocking with exploration share
$\xi$. By Theorem~\ref{thm:gated_upper} and Remark~\ref{rem:gated_variants} they
are $\delta$-correct and respect the budget under every preference. We prove the
limit of Theorem~\ref{thm:frontier}, where $V_i(\infty)=1/\Gamma_i(\cR)$ by
Lemma~\ref{lem:gated_basic}(v), and the bound
\begin{equation}
\limsup_{\delta\to0}\Bigl(\frac{\E_i[\tau]}{\log(1/\delta)}
-\frac{1+\xi}{1-\xi}\,V_i\Bigl(\frac{\zeta_\delta+\xi}{1+\xi}\Bigr)\Bigr)\le0
\qquad\text{for every }i,
\label{eq:frontier_upper}
\end{equation}
which implies the one in the theorem because $V_i$ is nondecreasing and
$(\zeta+\xi)/(1+\xi)\le\zeta+\xi$. The optimal constant is attained in the
iterated limit $\delta\to0$ and then $\xi\to0$; we do not state a single sequence
of procedures that attains it. We do not treat problems in which the robust set
cannot identify every preference.

\begin{proof}
By Lemma~\ref{lem:gated_basic}(ii), (iii) and (v), $V_i$ is continuous and
nondecreasing on $[0,\infty)$, bounded by $1/\Gamma_i(\cR)$, and equal to
$1/\Gamma_i(\cR)$ on $[\bar a_i,\infty)$. It is therefore uniformly
continuous on $[0,\infty)$; let $\omega$ be its modulus of continuity. Write
$L:=\log(1/\delta)$ and $A:=2(\bar a_i+1)\ge2$.

\emph{Lower bound.} Let $\xi\in(0,1/8)$. If $v_\delta>0$, apply
Theorem~\ref{thm:gated_lower} with $W:=V_i(a_\delta)$, where
$a_\delta:=(\log(1/v_\delta)/L-3\xi)_+/(1-3\xi)$. Since
$W\le1/\Gamma_i(\cR)$ and $v_\delta\le\bar v$, its failure probability
satisfies
\[
p\ \le\ \delta+(M-1)(m+1)\delta^\xi+\frac{\max(\bar v,1)B}{\xi L}
+2(M-1)\exp\Bigl(-\frac{\xi^2L\,\Gamma_i(\cR)}{2B^2}\Bigr),
\]
which tends to $0$ uniformly in $v_\delta$. We compare $a_\delta$ with
$\zeta_\delta$. If $\zeta_\delta\le3\xi$, then $a_\delta=0$ and
$|a_\delta-\zeta_\delta|\le3\xi$. If $\zeta_\delta>3\xi$, then
$a_\delta-\zeta_\delta=3\xi(\zeta_\delta-1)/(1-3\xi)$. Hence, if
$\zeta_\delta\le A$, then $|a_\delta-\zeta_\delta|\le5\xi A$ and
$V_i(a_\delta)\ge V_i(\zeta_\delta)-\omega(5\xi A)$. If $\zeta_\delta>A$,
then $a_\delta\ge\zeta_\delta\ge\bar a_i$ and
$V_i(a_\delta)=V_i(\zeta_\delta)=1/\Gamma_i(\cR)$. If $v_\delta=0$, then
$T_i^\star(\delta,0)\ge T_i^\star(\delta,\delta^{A+1})$, a budget to which the
previous case applies, and $V_i(\zeta_\delta)=V_i(\infty)=1/\Gamma_i(\cR)$.
In all cases
$T_i^\star(\delta,v_\delta)/L\ge(1-p)(1-3\xi)\bigl(V_i(\zeta_\delta)-\omega(5\xi A)\bigr)$,
so
\[
\liminf_{\delta\to0}\Bigl(\frac{T_i^\star(\delta,v_\delta)}{L}-V_i(\zeta_\delta)\Bigr)
\ \ge\ -\frac{3\xi}{\Gamma_i(\cR)}-\omega(5\xi A),
\]
and the right side tends to $0$ with $\xi$.

\emph{Upper bound.} $T_i^\star$ is nonincreasing in $v$, and
$\min(v_\delta,1)$ has the same $\zeta_\delta$; let $v:=\min(v_\delta,1)$.
For $v>0$, Theorem~\ref{thm:gated_upper} and Lemma~\ref{lem:gated_basic}(i) give
$\E_i[\tau]\le b^+V_i(a^+/b^+)\bar L+2+C_\xi$ for $\bar L\ge L_0$, with
$a^+/b^+=(\beta_H/\bar L+\xi)/(1+\xi)$. Since
$\beta_H=\log(1/v)+2\log(H+1)+\log(M\pi^2/6)$ and $\bar L=L+\log(M-1)$,
\[
\Bigl|\frac{\beta_H}{\bar L}-\zeta_\delta\Bigr|
\ \le\ \frac{\zeta_\delta\log(M-1)+2\log(H+1)+\log(M\pi^2/6)}{\bar L}.
\]
If $\zeta_\delta\le A$ the right side tends to $0$ uniformly, and the uniform
continuity of $V_i$ gives
$V_i(a^+/b^+)\le V_i((\zeta_\delta+\xi)/(1+\xi))+o(1)$. If
$\zeta_\delta>A$, then $(\zeta_\delta+\xi)/(1+\xi)>A/(1+\xi)>\bar a_i$,
so $V_i((\zeta_\delta+\xi)/(1+\xi))=1/\Gamma_i(\cR)\ge V_i(a^+/b^+)$. For
$v_\delta=0$ use Remark~\ref{rem:gated_variants}, with
$V_i((\infty+\xi)/(1+\xi)):=1/\Gamma_i(\cR)$. Together with
$\bar L/L\to1$ this is \eqref{eq:frontier_upper}. Finally,
$(\zeta_\delta+\xi)/(1+\xi)-\zeta_\delta=\xi(1-\zeta_\delta)/(1+\xi)\le\xi$,
so $V_i((\zeta_\delta+\xi)/(1+\xi))\le V_i(\zeta_\delta)+\omega(\xi)$ by
monotonicity, and
\[
\limsup_{\delta\to0}\Bigl(\frac{T_i^\star(\delta,v_\delta)}{L}-V_i(\zeta_\delta)\Bigr)
\ \le\ \frac{2\xi}{(1-\xi)\Gamma_i(\cR)}+\frac{1+\xi}{1-\xi}\,\omega(\xi),
\]
which tends to $0$ with $\xi$.
\end{proof}

The first-order complexity thus depends on the budget only through
$\zeta_\delta$: every budget that vanishes more slowly than each power of
$\delta$ gives the type-wise rate, and every budget that vanishes faster than every
power gives the robust rate.

\begin{remark}[Three safety requirements]
\label{rem:any_violation}
Section~\ref{sec:unlocking} distinguishes (i)~no violation almost surely,
(ii)~a violation with probability at most $v$, and (iii)~at most $v$
violations in expectation, each under every preference.
Theorem~\ref{thm:gated_lower} uses (iii) only under the true preference,
in condition~(b), and only (ii) under the alternatives, in condition~(c).
The procedures of Theorem~\ref{thm:gated_upper} satisfy (ii) and (iii) under
every preference. If $v_\delta\to0$, the limit of Theorem~\ref{thm:frontier}
is therefore the same when (iii) is replaced by (ii): in the proof of
Theorem~\ref{thm:gated_lower},
$\P_i(\cE_4^c)\le\P_i(N^{\mathrm{viol}}>0)\le v_\delta$ replaces the Markov
bound $vB/(\xi L)$, and the procedures remain admissible. For a fixed
$v\in(0,1)$ the two requirements are not equivalent, because a procedure may
ignore safety altogether with probability $v$; we do not treat that case.
Requirement (i) is the case $v=0$ of both, and by
Proposition~\ref{prop:as_safe}(i) it confines the procedure to $\cR$.
\end{remark}

\subsection{Two Preferences}
\label{app:gated_binary}

The formula for $V_1$ in Proposition~\ref{prop:binary} is
Lemma~\ref{lem:gated_basic}(vi), and its lower bound is the case
$v=\delta^{\zeta}$ of the next statement. The proof replaces the
high-probability events of Theorem~\ref{thm:gated_lower} by one application of
the data-processing inequality at the first use of an unsafe probe. We prove no
upper bound with a constant remainder.

\begin{proposition}[Two preferences, explicit constant]
\label{prop:binary_full}
Let $M=2$ and let Assumption~\ref{ass:finite} hold. Write $D(u):=D^1_2(u)$,
$g:=\max_{u\in\cR}D(u)$, $G:=\max_{u\in\cU^1}D(u)$,
$D_{\max}=\max_{u\in\cU}D(u)$, and assume $g>0$. Let $\delta\in(0,1/2)$,
$v\in(0,1]$, $L:=\log(1/\delta)$ and $\lambda:=\min(\log(1/v),L)$. Every
$\delta$-correct procedure with at most $v$ violations in expectation under
both preferences satisfies
\[
\E_1[\tau]\ \ge\ \frac\lambda g+\frac{L-\lambda}G-c_0,
\qquad c_0:=\frac{1/e+\log3+D_{\max}}{g}.
\]
In particular, for $v=\delta^\zeta$ with $\zeta\in[0,1]$,
$\E_1[\tau]\ge\zeta L/\Gamma_1(\cR)+(1-\zeta)L/\Gtype_1-c_0$.
\end{proposition}

\begin{proof}
Assume $\E_1[\tau]<\infty$. Let $n_R$ and $n_S$ be the expected numbers, under
$\theta_1$, of rounds $t\le\tau$ with $u_t\in\cR$ and with
$u_t\in\cU^1\setminus\cR$; rounds with $u_t\notin\cU^1$ have expected number
at most $v$.

\emph{Total information.} Inequality~\eqref{eq:transport}, applied to all probes as in the
proof of Theorem~\ref{thm:violation_budget}, gives
$g\,n_R+G\,n_S+D_{\max}v\ge\kl(1-\delta,\delta)\ge L-\log2.4$.

\emph{Information before the first probe outside $\cU^2$.} Let
$\sigma:=\inf\{t\le\tau:u_t\notin\cU^2\}$ and
$\varsigma:=(\sigma-1)\wedge\tau$, a stopping time of the filtration
$\mathcal H_t:=\sigma(h_{t+1},u_{t+1})$ (with $u_{t+1}$ a fixed symbol when
$\tau\le t$). The events $A:=\{\sigma\le\tau\}$,
$B:=\{\sigma>\tau,\hat k=1\}$ and $C:=\{\sigma>\tau,\hat k=2\}$ belong to
$\mathcal H_\varsigma$ and partition the sample space up to the event
$\{\tau=\infty,\sigma=\infty\}$, which is $\P_1$-null and contributes nothing
to the sum below. Under $\theta_2$ the round $\sigma$
is a violation, so $\P_2(A)\le v$; $\P_2(B)\le\delta$ and $\P_1(C)\le\delta$
by correctness. The likelihood ratio of $\P_1$ to $\P_2$ on
$\mathcal H_\varsigma$ is $e^{\Lambda^{12}_\varsigma}$, so by Wald's identity
and the data-processing inequality for this partition,
\[
\E_1\Bigl[\sum_{t\le\varsigma}D(u_t)\Bigr]=\E_1[\Lambda^{12}_\varsigma]
\ \ge\ \sum_{F\in\{A,B,C\}}\P_1(F)\log\frac{\P_1(F)}{\P_2(F)}
\ \ge\ \P_1(A)\log\frac1v+\P_1(B)\,L-\log3\ \ge\ (1-\delta)\lambda-\log3 .
\]
Every round $t\le\varsigma$ has $u_t\in\cU^2$: either $u_t\in\cR$, which
contributes at most $g$, or $u_t\notin\cU^1$, a violation under $\theta_1$
that contributes at most $D_{\max}$. Hence
$g\,n_R+D_{\max}v\ge(1-\delta)\lambda-\log3$.

\emph{Combination.} Since $g\le G$,
$\E_1[\tau]\ge n_R+n_S\ge n_R(1-g/G)+(L-\log2.4-D_{\max}v)/G$, which is
nondecreasing in $n_R$. Inserting the bound on $n_R$ and using
$\delta\lambda\le\delta\log(1/\delta)\le1/e$ gives the claim.
\end{proof}

We have not extended the argument to $M\ge3$, where the order of several first
uses matters.

\subsection{Three Preferences: What the Ends Do Not Show}
\label{app:gated_examples}

For two preferences the frontier is the chord between the two known rates, and
it saturates at $\zeta=1$ (Lemma~\ref{lem:gated_basic}(vi)). With three
preferences neither statement survives.

\begin{example}[Evidence with two roles]
\label{ex:flat}
This is the example of Section~\ref{sec:two_roles}, with $\eta=0$ allowed.
Preferences $\theta_i,\theta_a,\theta_b$. Probes $u_a,u_b\in\cR$ and $p$ with
$N(p)=\{a\}$. Under $\theta_i$, with columns $(a,b)$, $0<\gamma<1$ and
$0\le\eta<1$,
\[
D^i(u_a)=(1,0),\qquad D^i(u_b)=(0,\gamma),\qquad D^i(p)=(\eta,1).
\]
If the risk constraint excludes $p$ from $\cU^a$, Corollary~\ref{cor:excluded}
gives $\eta>0$; $\eta=0$ can occur when the task constraint excludes it. Then
$1/\Gamma_i(\cR)=1+1/\gamma$, $1/\Gtype_i=2-\eta$, and
\[
V_i(\zeta)=\min\bigl\{1+\max\{\zeta,\,1-\eta\},\ 1+1/\gamma\bigr\}.
\]
Indeed, consider a schedule that uses $p$ for a time $s>0$, $u_a$ for time $t_a$
and $u_b$ for time $t_b$. Before $p$ is used, only $u_a$ carries evidence against
$\theta_a$, so \eqref{eq:gate} gives $t_a\ge\zeta$, and \eqref{eq:target} gives
$t_a+\eta s\ge1$ and $\gamma t_b+s\ge1$. Since $\eta<1$ and $\gamma<1$, the
smallest length under these constraints is attained at $s=1$, $t_b=0$ and
$t_a=\max\{\zeta,1-\eta\}$, and the schedule that plays $u_a$ and then $p$ for
these times is admissible. A schedule without $p$ has length at least
$1+1/\gamma$. The instance is realized by laws with $\Gamma_k(\cR)>0$ for every
$k$: let the law of $u_a$ differ under $\theta_a$ only and the law of $u_b$
under $\theta_b$ only.
\end{example}

\begin{proposition}[The myopic rule follows the chord in Example~\ref{ex:flat}]
\label{prop:myopic}
Consider the fluid model of the plausible-set rule with the max-min design on
the current set: the evidence $x(t)\in\R_+^{\{a,b\}}$ moves with velocity
$\sum_uq(u)D^i(u)$, where $q$ is the max-min design of $\cR$ while $x_a<\zeta$
and the max-min design of $\cU^i$ afterwards. In Example~\ref{ex:flat} its
completion time for $\zeta\in(0,1]$ is
\[
\zeta\Bigl(1+\frac1{\gamma}\Bigr)+(2-\eta)(1-\zeta)
\;=\;\frac{\zeta}{\Gamma_i(\cR)}+\frac{1-\zeta}{\Gtype_i},
\]
the chord, while $V_i(\zeta)=1+\max\{\zeta,1-\eta\}$.
\end{proposition}

\begin{proof}
On $\cR$ the max-min design puts mass $\gamma/(1+\gamma)$ on $u_a$ and
$1/(1+\gamma)$ on $u_b$, so both coordinates grow at rate
$\gamma/(1+\gamma)$ and the gate opens at time $\zeta(1+1/\gamma)$ with
$x=(\zeta,\zeta)$. On $\cU^i$ the probe $u_b$ is dominated by $p$, so the max-min
design puts mass $(1-\eta)/(2-\eta)$ on $u_a$ and $1/(2-\eta)$ on $p$. Both
coordinates then grow at rate $1/(2-\eta)$, and the second phase takes
$(2-\eta)(1-\zeta)$.
\end{proof}

The proposition concerns the fluid model. We have not proved that
$\E_i[\tau]/\log(1/\delta)$ converges to the same value for the stochastic rule,
the plausible-set rule with Safe-TaS inside $\cU_t$; a proof needs two-sided
control of the tracking and of the overshoot at the gate. The simulations of
Appendix~\ref{app:game_frontier} agree with the fluid value. The myopic rule
spends most of the first phase on $u_b$, a probe that becomes obsolete once $p$
is unlocked; at $\zeta=1$ the ratio of the two values is $(1+1/\gamma)/2$,
unbounded as $\gamma\to0$.

The frontier also depends on which preference a probe endangers, and not only on
the divergences and the two rates.

\begin{example}[The gate map matters]
\label{ex:swap}
Preferences $\theta_1,\theta_2,\theta_3$, truth $\theta_1$, one robust probe
$r$ with $D^1(r)=(1,\lambda)$, $0<\lambda<1$, columns $(\theta_2,\theta_3)$, and
one further probe $p$ with $D^1(p)=(0,1)$. Whether $p$ is unsafe under
$\theta_2$ only (problem~I) or under $\theta_3$ only (problem~II), the matrix
$D^1$, the robust set, $\cU^1$ and the two rates are the same. For $\zeta\le1$
the frontier is $2-\lambda$ in~(I), where $r$ opens the gate as a by-product of
the evidence against $\theta_2$ that the decision needs. In~(II) the gate needs
evidence against $\theta_3$, which $r$ supplies at rate $\lambda$, and the
frontier is $\max\{2-\lambda,\,1+\zeta(1/\lambda-1)\}$. At $\lambda=0.1$ and
$\zeta=1/2$ the values are $1.9$ and $5.5$.
\end{example}

\subsection{Computing the Gated Value}
\label{app:gated_hard}

\begin{theorem}[NP-completeness]
\label{thm:gated_hard}
Fix a rational $\zeta\in(0,1]$. The following problem is NP-complete: given
$M$, the sets $N(u)$, a rational matrix $(D^i_j(u))$ and a rational
$\vartheta$, decide whether $V_i(\zeta)\le\vartheta$. It remains NP-hard on
instances in which $D^i_k(u)>0$ for every $u$ and every $k\in N(u)$, and the
matrices of the reduction are realized by response laws with
$\Gamma_k(\cR)>0$ for every $k$.
\end{theorem}

\begin{proof}
\emph{Membership.} A certificate is a strict chain, which has at most $M-1$
sets. Given the chain, the smallest length is a linear program with at most
$Mm$ variables and polynomially many constraints (Definition~\ref{def:schedule}); it is
solved in polynomial time and its value compared with $\vartheta$.

\emph{Hardness.} We reduce from directed feedback vertex set, which is NP-complete
\citep{karp1972reducibility}: given a digraph
$G=(\mathsf V,\mathsf A)$ without self-loops and an integer $\kappa$, decide
whether some set of at most $\kappa$ vertices meets every directed cycle. Let
$n:=|\mathsf V|$ and fix rationals $0<d_s<d_f$. The alternatives are the
vertices. For each vertex $j$ there are two probes: a robust probe $s_j$ with
$N(s_j)=\emptyset$ and a probe $f_j$ with $N(f_j)$ the set of in-neighbours of
$j$. Under $\theta_i$,
\[
D^i_j(s_j)=d_s,\qquad D^i_j(f_j)=d_f,\qquad D^i_k(s_j)=D^i_k(f_j)=0\quad(k\ne j).
\]
We show that
\begin{equation}
V_i(\zeta)=\frac n{d_f}+\phi(G)\,\zeta\Bigl(\frac1{d_s}-\frac1{d_f}\Bigr),
\label{eq:gated_fvs}
\end{equation}
where $\phi(G)$ is the size of a smallest feedback vertex set, so
$V_i(\zeta)\le n/d_f+\kappa\,\zeta(1/d_s-1/d_f)$ if and only if
$\phi(G)\le\kappa$.

\emph{Upper bound.} Let $F$ be a smallest feedback vertex set and
$j_1,\dots,j_{n-|F|}$ a topological order of $G-F$. Spend $\zeta/d_s$ on
$s_j$ for each $j\in F$; then $1/d_f$ on $f_{j_1},f_{j_2},\dots$ in this
order; then $(1-\zeta)/d_f$ on $f_j$ for each $j\in F$. When $f_{j_r}$ is
used, its in-neighbours lie in $F$ or precede $j_r$, and have evidence at
least $\zeta$; when $f_j$, $j\in F$, is used, every vertex has evidence at
least $\zeta$. With the sets $E_k$ equal to the vertices that have reached
$\zeta$, this is a $(\zeta,1)$-schedule of the length in \eqref{eq:gated_fvs}.

\emph{Lower bound.} Take any $(\zeta,1)$-schedule. For a vertex $j$ let
$\kappa(j)$ be the first $k$ with $j\in E_k$ ($\infty$ if there is none), and
$\lambda(j)$ the first phase in which $f_j$ has positive weight ($\infty$ if
none). Since $f_j\in\cA(E_{\lambda(j)})$, every in-neighbour $k$ of $j$ has
$\kappa(k)\le\lambda(j)$. Let $\sigma_j$ and $\varphi_j$ be the total weights
of $s_j$ and $f_j$; \eqref{eq:target} gives $d_s\sigma_j+d_f\varphi_j\ge1$,
and the length is $\sum_j(\sigma_j+\varphi_j)$. Let
$F:=\{j:\kappa(j)\le\lambda(j)\}$. For $j\in F$ with $\kappa(j)<\infty$,
\eqref{eq:gate} states that the evidence against $\theta_j$ in phases before
$\kappa(j)$ is at least $\zeta$, and in those phases $f_j$ has no weight, so
$\sigma_j\ge\zeta/d_s$ and, since $d_s<d_f$ and $\zeta\le1$,
$\sigma_j+\varphi_j\ge\zeta/d_s+(1-\zeta)/d_f$. For $j\in F$ with
$\kappa(j)=\lambda(j)=\infty$, $f_j$ is never used and
$\sigma_j\ge1/d_s\ge\zeta/d_s+(1-\zeta)/d_f$. For $j\notin F$,
$\sigma_j+\varphi_j\ge1/d_f$. If $j\notin F$ then
$\lambda(j)<\kappa(j)$, in particular $\lambda(j)<\infty$, so every
in-neighbour $k$ of $j$ has $\kappa(k)\le\lambda(j)<\kappa(j)$. Along a
directed cycle inside $\mathsf V\setminus F$, $\kappa$ would be finite and
increase strictly around the cycle, which is impossible; hence $F$ is a feedback vertex set, and the length is at
least the right side of \eqref{eq:gated_fvs}.

\emph{Informative gated probes.} Let $\eta>0$ and change the instance by
$D^i_k(f_j):=\eta$ for every in-neighbour $k$ of $j$; let $V^\eta$ be the new
value. A schedule of the original instance is a schedule of the new one, so
$V^\eta\le V_i(\zeta)$. Conversely, take an optimal schedule of the new
instance; its length is $\ell\le V_i(\zeta)\le n/d_s$. In the original
instance the evidence against each vertex is smaller by at most $\eta\ell$ at
every time. Add to phase $0$ the weight $\eta\ell/d_s$ on every robust probe
$s_k$: every coordinate gains $\eta\ell$ before all other phases, so
\eqref{eq:gate} and \eqref{eq:target} hold in the original instance. Hence
$V_i(\zeta)\le V^\eta+n\eta\ell/d_s\le V^\eta+\eta n^2/d_s^2$. For
$\eta<\zeta(1/d_s-1/d_f)\,d_s^2/(3n^2)$, which has polynomial size, the value
$V^\eta$ determines $\phi(G)$ through \eqref{eq:gated_fvs}.

\emph{Realization.} Use the preferences $\theta_i$ and $\theta_j$,
$j\in\mathsf V$, with $\cU^i=\cU$ and
$\cU^j=\cU\setminus\{f_k:(j,k)\in\mathsf A\}$. Let the law of $s_j$ and of
$f_j$ be one fixed law $Q$ under every preference except $\theta_j$, under
which they are laws with $\KL(Q\Vert\cdot)$ equal to $d_s$ and $d_f$ (and, in
the perturbed instance, let the law of $f_j$ under the in-neighbours of $j$
have $\KL(Q\Vert\cdot)=\eta$). Under every preference the probe $s_j$
separates $\theta_j$ from all others, so every robust rate is positive. Such
laws exist for all positive values; their parameters need not be rational, so
this is a statement about the problem with the matrix as input.
\end{proof}

\begin{remark}[Tractable cases]
\label{rem:gated_tractable}
In a schedule, $E_k$ may be replaced by
$\bigcup\{N(u):N(u)\subseteq E_k\}$: this keeps $\cA(E_k)$, weakens
\eqref{eq:gate} and keeps the chain monotone. Chains can therefore be
restricted to unions of the sets $N(u)$, $u\in\cU^i$. If the number $c$ of
distinct nonempty such sets is bounded, the number of chains is bounded by a
function of $c$ and the problem is polynomial. If these sets are nested,
$N_1\subsetneq N_2\subsetneq\dots\subsetneq N_c$, a chain is a subsequence of
$(\emptyset,N_1,\dots,N_c)$, and a subsequence that ends at $N_r$ is
dominated by the prefix $(\emptyset,N_1,\dots,N_r)$ with phases of length zero
inserted, so $c+1\le M$ linear programs suffice. Nested sets arise when the
type-wise sets are ordered by inclusion, for instance when risk is monotone
in a scalar preference parameter; the bottleneck game is of
this kind (Appendix~\ref{app:game_frontier}).
\end{remark}

\section{Exact Bottleneck Game}
\label{app:game}

\subsection{Environment}
\label{app:game_env}

Each agent $k\in\{A,H\}$ (learner and partner) has a progress state
$z_k\in\{0,1,2,3\}$: start, approach, bottleneck, completion. In each of
$H=4$ steps an agent chooses \textsc{Wait} or \textsc{Advance}, where
\textsc{Advance} attempts to increase progress by one. A conflict attempt
occurs when the tentative transition would place both agents in the
bottleneck. A conflict ends in an adverse terminal state with probability
$\kappa_{\mathrm{col}}=0.25$ and is otherwise resolved safely; when both agents
try to enter an empty bottleneck the entrant is chosen uniformly, and an agent
that already occupies the bottleneck keeps it. An encounter ends when both
agents complete, the adverse state is reached, or the horizon expires.

With $\Delta_{k,t}$ the indicator of progress by agent $k$ at step $t$,
$D_{k,t}$ the indicator that agent $k$ is still incomplete, $C_t$ the indicator
of a conflict attempt, and $B_t$ the indicator of the adverse outcome, the
partner with preference $\rho\in\{0.5,1,2,4\}$ and the learner receive
\[
r_H^\rho(t)=\Delta_{H,t}-\rho\,(B_t+0.25\,C_t)-\frac{0.20}{\rho}D_{H,t},
\qquad
r_A(t)=\Delta_{A,t}-3B_t-0.25\,C_t-0.20\,D_{A,t}.
\]
A larger $\rho$ makes the partner more averse to conflict and less sensitive
to delay. A probe is an announced commitment $u=(u_0,\dots,u_{3})$ of learner
actions, which the partner observes in full. The partner follows the
soft-rational policy
$\pi_H^\rho(a\mid s,t,u)\propto\exp(\beta Q_t^\rho(s,a;u))$ with $\beta=2$,
where $Q_t^\rho$ is computed by backward dynamic programming with discount
$0.95$ and soft value
$V_t^\rho(s;u)=\beta^{-1}\log\sum_a\exp(\beta Q_t^\rho(s,a;u))$. Because the
continuation value depends on the whole commitment, two probes with the same
current learner action can induce different current responses.

The response $Y$ is the complete trajectory of partner actions and states,
and $P_\rho^u$ is obtained by enumerating every trajectory of positive
probability. The loss is $1$ if the adverse state is reached, $0.25$ if a
conflict attempt occurs without an adverse outcome, and $0$ otherwise, so that
$L_{\max}=1$ and Assumption~\ref{ass:loss} holds. The task value $J_\rho(u)$ is
the learner's expected discounted return. We use $\alpha=0.9$ and $\eps=1$;
risk budgets are $c\in\{0.25,0.40,0.60,0.80\}$ unless a finer grid is stated.
All rates are solved exactly as max--min linear programs over probe
distributions.

\subsection{Probing Rules and Misspecified Models}
\label{app:game_rules}

\emph{Safe-ID} selects the safe probe with the largest mutual information
between preference and response trajectory under the learner's posterior and
model. \emph{Safe-ID with 10\% uniform} replaces this probe by a uniformly
drawn safe probe with probability $0.1$, and \emph{Safe-ID with 50\% uniform}
with probability $0.5$. \emph{Safe-Chernoff} greedily maximizes the smallest KL
divergence from the currently most likely preference to the others.
\emph{Safe-TaS} (track-and-stop) tracks the
max--min design of the current maximum-likelihood hypothesis with forced
exploration. The three \emph{oracle designs} of Table~\ref{tab:probe_rules}
are stationary mixtures computed with knowledge of the true preference: the
design that attains $\tG_i$, the design that attains $\Gamma_i$, and the
design that maximizes the worst-alternative KL divergence between the
learner's own models.

A misspecified learner differs from the true model in one component.
\emph{Rationality}: the model uses $\beta\in\{3,4,6\}$ instead of $2$.
\emph{Contamination}: the model mixes each action distribution of the partner
with the uniform distribution, with weight in $\{0.1,0.2,0.4\}$.
\emph{Conflict dynamics}: the model uses
$\kappa_{\mathrm{col}}\in\{0.30,0.35,0.40\}$ instead of $0.25$.
\emph{Preference warp} with strength $s\in\{0.2,0.4,0.6,0.8,1\}$: the model
replaces the preference value $\rho_k$ of hypothesis $k$ by
$\exp((1-s)\log\rho_k+s\log\rho_{k'})$, where $k'$ is the hypothesis in
reversed order, so that $s=1$ exchanges the labels. The warp is a stress test
and not a natural modeling error. The true environment, and hence $P_i^u$ and
$\Gamma_i$, is the same in all cases. The two initial states are symmetric,
with both agents two steps from the bottleneck, and asymmetric, with the
learner one step ahead.
In the fixed-model experiments the safe set is the true robust set, so that
only the reading of responses changes; Table~\ref{tab:safe_sets} and
Section~\ref{sec:exp_joint} treat safe sets built from the learner's model.

\subsection{Error by Regime}
\label{app:game_classes}

The appendix calls the configurations where every rule succeeds, the rule
decides, and every rule fails classes A, B and C; they are regimes (b), (c)
and (a) of Theorem~\ref{thm:regimes}.

Table~\ref{tab:probe_rules_all} reports every probing rule in every regime. All
115 configurations in which every rule fails have $\tG_i<0$. Seventy of them
use the
preference warp, with strengths $0.4$ to $1$. Of the 45 others, 28 have
$\Gamma_i<0.005$ (16 contamination, 12 rationality), and the remaining 17 (9
rationality, 5 contamination, 3 conflict dynamics) have $\Gamma_i$ between
$0.016$ and $0.041$.

\begin{table}[h]
\caption{Every probing rule in every regime with a fixed misspecified model (230 exact-game configurations, 200 seeds each; the number of configurations is in parentheses). The regimes are $m_i>0$ (every rule succeeds), $m_i\le0<\tG_i$ (the rule decides) and $\tG_i<0$ (every rule fails). Entries are the percentage of runs whose confident conclusion, the first preference whose posterior reaches $0.95$, is wrong and reached by encounter $T$, or correct and reached by $T=1000$, with 95\% bootstrap intervals over configurations. The exact model is wrong by $T=1000$ in 3.0\%, 5.7\% and 3.5\% of runs in the three regimes.
$^{\dagger}$Oracle designs use the true preference and are not deployable.}
\label{tab:classes}
\label{tab:probe_rules_all}
\centering\small
\begin{tabular}{@{}llrrrr@{}}
\toprule
 & & \multicolumn{3}{c}{Wrong (\%)} & Correct (\%) \\
\cmidrule(lr){3-5}
Regime & Probing rule & $T=50$ & $T=200$ & $T=1000$ & $T=1000$ \\
\midrule
Every rule succeeds (90) & Safe-ID & 0.4 {\scriptsize [0.1, 1.1]} & 3.7 {\scriptsize [2.2, 5.7]} & 6.1 {\scriptsize [4.2, 8.7]} & 71.5 {\scriptsize [58.3, 84.4]} \\
 & Safe-Chernoff & 0.3 {\scriptsize [0.0, 0.8]} & 3.5 {\scriptsize [2.2, 5.4]} & 6.0 {\scriptsize [4.1, 8.6]} & 71.6 {\scriptsize [58.4, 84.6]} \\
 & Safe-ID, 50\% uniform & 0.3 {\scriptsize [0.0, 0.9]} & 3.0 {\scriptsize [1.7, 4.6]} & 5.8 {\scriptsize [3.9, 8.2]} & 71.6 {\scriptsize [56.6, 84.1]} \\
 & Uniform over safe probes & 0.2 {\scriptsize [0.0, 0.5]} & 2.1 {\scriptsize [1.1, 3.3]} & 5.3 {\scriptsize [3.6, 7.6]} & 70.6 {\scriptsize [57.0, 83.6]} \\
 & Oracle, $\tilde\Gamma_i$-optimal$^{\dagger}$ & 0.2 {\scriptsize [0.0, 0.4]} & 3.0 {\scriptsize [1.8, 4.3]} & 5.3 {\scriptsize [3.5, 7.4]} & 72.4 {\scriptsize [59.2, 85.5]} \\
 & Oracle, $\Gamma_i$-optimal$^{\dagger}$ & 0.5 {\scriptsize [0.0, 1.1]} & 3.5 {\scriptsize [2.1, 5.5]} & 6.0 {\scriptsize [4.0, 8.6]} & 71.6 {\scriptsize [58.4, 84.4]} \\
 & Oracle, learner-KL$^{\dagger}$ & 0.5 {\scriptsize [0.1, 1.2]} & 3.5 {\scriptsize [2.0, 5.5]} & 6.1 {\scriptsize [4.0, 8.6]} & 71.6 {\scriptsize [58.4, 84.5]} \\
\midrule
The rule decides (25) & Safe-ID & 7.1 {\scriptsize [0.9, 15.9]} & 35.0 {\scriptsize [22.2, 48.9]} & 60.1 {\scriptsize [45.6, 73.4]} & 29.1 {\scriptsize [17.1, 43.1]} \\
 & Safe-Chernoff & 6.9 {\scriptsize [1.0, 15.1]} & 35.1 {\scriptsize [22.8, 48.3]} & 59.2 {\scriptsize [45.8, 72.0]} & 35.8 {\scriptsize [23.8, 49.5]} \\
 & Safe-ID, 50\% uniform & 7.2 {\scriptsize [1.1, 15.0]} & 27.5 {\scriptsize [15.7, 39.1]} & 49.8 {\scriptsize [38.1, 61.2]} & 43.3 {\scriptsize [31.3, 55.7]} \\
 & Uniform over safe probes & 5.5 {\scriptsize [0.8, 11.5]} & 18.6 {\scriptsize [10.7, 26.9]} & 35.1 {\scriptsize [27.5, 43.1]} & 51.6 {\scriptsize [40.7, 61.7]} \\
 & Oracle, $\tilde\Gamma_i$-optimal$^{\dagger}$ & 2.5 {\scriptsize [0.5, 4.8]} & 7.9 {\scriptsize [4.0, 12.2]} & 12.8 {\scriptsize [8.4, 17.0]} & 62.4 {\scriptsize [46.8, 77.2]} \\
 & Oracle, $\Gamma_i$-optimal$^{\dagger}$ & 14.4 {\scriptsize [4.8, 26.5]} & 37.8 {\scriptsize [25.2, 51.1]} & 63.1 {\scriptsize [49.7, 75.7]} & 35.8 {\scriptsize [22.8, 49.7]} \\
 & Oracle, learner-KL$^{\dagger}$ & 10.3 {\scriptsize [3.1, 19.9]} & 40.6 {\scriptsize [27.9, 53.6]} & 68.0 {\scriptsize [55.1, 79.6]} & 29.4 {\scriptsize [17.8, 42.8]} \\
\midrule
Every rule fails (115) & Safe-ID & 4.7 {\scriptsize [2.7, 7.0]} & 33.8 {\scriptsize [26.5, 41.1]} & 69.2 {\scriptsize [62.3, 76.4]} & 2.1 {\scriptsize [0.8, 3.7]} \\
 & Safe-Chernoff & 4.7 {\scriptsize [2.8, 7.2]} & 33.5 {\scriptsize [26.3, 40.7]} & 69.2 {\scriptsize [62.1, 76.1]} & 2.1 {\scriptsize [0.8, 3.7]} \\
 & Safe-ID, 50\% uniform & 3.1 {\scriptsize [1.7, 4.9]} & 30.5 {\scriptsize [23.7, 37.4]} & 67.5 {\scriptsize [60.5, 74.7]} & 2.0 {\scriptsize [0.8, 3.5]} \\
 & Uniform over safe probes & 2.7 {\scriptsize [1.3, 4.2]} & 26.6 {\scriptsize [20.5, 32.7]} & 64.0 {\scriptsize [56.7, 71.2]} & 2.1 {\scriptsize [0.9, 3.7]} \\
 & Oracle, $\tilde\Gamma_i$-optimal$^{\dagger}$ & 2.5 {\scriptsize [1.1, 4.3]} & 21.2 {\scriptsize [15.6, 26.9]} & 53.1 {\scriptsize [45.4, 60.9]} & 2.2 {\scriptsize [0.9, 3.9]} \\
 & Oracle, $\Gamma_i$-optimal$^{\dagger}$ & 5.7 {\scriptsize [3.3, 8.3]} & 34.4 {\scriptsize [27.4, 41.6]} & 69.4 {\scriptsize [62.3, 76.6]} & 2.3 {\scriptsize [0.9, 4.0]} \\
 & Oracle, learner-KL$^{\dagger}$ & 3.0 {\scriptsize [1.4, 4.9]} & 31.1 {\scriptsize [24.5, 37.6]} & 68.8 {\scriptsize [61.8, 75.8]} & 2.4 {\scriptsize [1.0, 4.0]} \\
\bottomrule
\end{tabular}

\end{table}

\begin{table}[h]
\caption{Where the rule decides, the probing rule determines the conclusion, and joint inference errs nearly as rarely as the exact model (5.71\% wrong, 94.3\% correct).
Entries are the shares of runs whose confident conclusion within $1{,}000$ encounters is wrong or correct, on the 19 of 25 rule-decides configurations whose misspecified component has a candidate grid ($3{,}800$ runs per rule; 95\% bootstrap intervals).
$^{\dagger}$Fixed designs computed with the true preference, not deployable (`learner-KL' maximizes the smallest KL divergence between the learner's own models).}
\label{tab:probe_rules}
\centering\small
\begin{tabular}{@{}lrr@{}}
\toprule
Probing rule & Wrong (\%) & Correct (\%) \\
\midrule
\multicolumn{3}{@{}l}{\emph{Fixed misspecified model}} \\
\quad Safe-ID & 59.7 {\scriptsize [42.4, 75.6]} & 28.6 {\scriptsize [14.3, 44.2]} \\
\quad Safe-ID, 10\% uniform & 61.2 {\scriptsize [46.3, 74.7]} & 33.7 {\scriptsize [21.3, 48.1]} \\
\quad Uniform over safe probes & 37.7 {\scriptsize [28.9, 46.3]} & 59.9 {\scriptsize [51.3, 68.6]} \\
\quad Oracle, $\tilde\Gamma_i$-optimal$^{\dagger}$ & 13.5 {\scriptsize [8.2, 19.2]} & 73.5 {\scriptsize [59.6, 86.4]} \\
\quad Oracle, $\Gamma_i$-optimal$^{\dagger}$ & 60.9 {\scriptsize [45.6, 75.3]} & 38.5 {\scriptsize [23.8, 53.8]} \\
\quad Oracle, learner-KL$^{\dagger}$ & 69.4 {\scriptsize [55.5, 82.4]} & 29.6 {\scriptsize [16.7, 43.8]} \\
\addlinespace
\multicolumn{3}{@{}l}{\emph{Joint inference over a candidate set}} \\
\quad Safe-ID & 6.29 {\scriptsize [4.19, 8.24]} & 91.3 {\scriptsize [85.5, 95.5]} \\
\quad Safe-TaS & 5.74 {\scriptsize [4.00, 7.38]} & 91.1 {\scriptsize [84.2, 95.6]} \\
\bottomrule
\end{tabular}

\end{table}

\subsection{Critical Risk Budgets}
\label{app:game_thresholds}

On the evaluated budget grids, $\{0.25,0.4,0.6,0.8\}$ in the game and
$\{0,0.1,0.2,0.25\}$ in Highway, let $c^\star$ be the smallest budget with
$\Gamma_i>0$ and $\tilde c^\star$ the smallest with $\tG_i>0$. Across 456
configurations (144 in the game, 312 in Highway) $\tilde c^\star$ is never below
$c^\star$. It is higher in 28: 9 with misspecified rationality and 8 with
contamination in the game, and 11 with a wrong acceleration scale in Highway. It
is undefined in 123, where $\tG_i\le0$ at every evaluated budget: 3 with
rationality, 5 with contamination, 3 with conflict dynamics and 28 with the
preference warp in the game, and 60 with rationality and 24 with the
acceleration scale in Highway. On a finer grid (step $0.05$) the true rate of
the asymmetric state is already positive at the smallest budget, and AWAW and
AWAA enter the robust set between $c=0.50$ and $c=0.55$; in the symmetric state
the robust set is empty below $c=0.65$, while each partner's type-wise set is
nonempty from a lower budget.

\subsection{Rates, the Risk-Gap Lemma, and Anticipation}
\label{app:game_coupling}

\begin{figure}[h]
\centering
\includegraphics[width=0.96\textwidth]{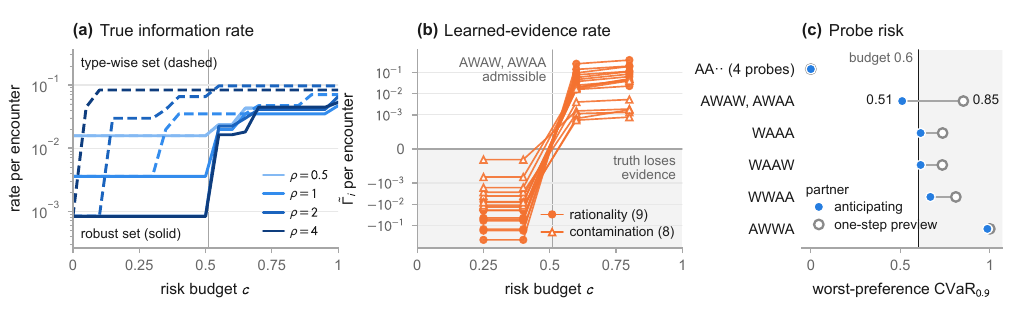}
\caption{Safety limits the information rate, a misspecified model can make the learned evidence negative, and anticipation makes probes safe (exact game, asymmetric initial state, $\eps=1$, $\alpha=0.9$).
\textbf{(a)} The rate over the robust set $\cU(c,\eps)$ (solid) and over the true partner's type-wise set $\cU^{i}(c,\eps)$ (dashed), on a budget grid of step $0.05$; the gap reaches $101\times$ and vanishes for $\rho=0.5$.
The vertical line marks $c=0.51$, where AWAW and AWAA become admissible.
\textbf{(b)} The learned-evidence rate $\tG_i$ in the 17 configurations (9 rationality, 8 contamination) whose critical budget rises from $c^{\star}=0.25$ to $\tilde c^{\star}=0.60$; the vertical axis is linear within $\pm 10^{-4}$ and logarithmic outside.
\textbf{(c)} Worst-preference risk of each probe at $c=0.6$ against the anticipating partner and against a partner that previews one step of the commitment; for AWAW and AWAA it is $0.51$ against $0.85$.
Six probes that violate the task constraint in both environments are omitted.}
\label{fig:rates}
\end{figure}

\textbf{Variants of the game.}
We check Lemma~\ref{lem:risk_gap} and the gap between the two rates on 216
variants of the game, which cross $\beta\in\{1,2,4\}$, horizons of 3, 4 and 5
steps, $\kappa_{\mathrm{col}}\in\{0.10,0.25,0.50\}$, two weights of the partner
on conflict attempts, and four initial states. The inequality of the lemma
holds in all $48{,}384$ combinations of probe and preference pair; in the
canonical game the ratio of the KL divergence to the bound has median $55.6$
and minimum $20.5$ over the 258 of 384 combinations with a nonzero risk gap.
There, with the learner one step ahead, the largest ratio $\Gtype_i/\Gamma_i$
over budgets is $101$ for $\rho=4$ (at $c\in[0.10,0.50]$), $78$ for $\rho=2$ and
$9.8$ for $\rho=1$ (both at $c\in[0.40,0.50]$), and $1$ for $\rho=0.5$. Over
budgets and preferences it is at least 2 in 199 variants, at least 10 in 64, and
at least 100 in 22; we had predicted at least 10 in half of the variants.

\textbf{Anticipation.}
The comparisons (i) to (iii) use two non-anticipating partners, both modified
true environments.
(i)~In the asymmetric state at $c=0.60$, AWAW and AWAA have a worst-preference
CVaR of $0.510$ against the anticipating partner and $0.852$ against a partner
that previews one step of the commitment, and the robust set shrinks from 6 to
4 probes (Figure~\ref{fig:rates}c).
(ii)~On the probes that are admissible in both environments, anticipation does
not add information: the median ratio of $\Gamma_i$ with and without
anticipation over 20 feasible combinations of state, budget, and preference
is $0.897$, where we had predicted a ratio above one. Anticipation raises the
information rate by making probes admissible.
(iii)~With a partner that maximizes its immediate reward, at $c=0.80$ the
asymmetric robust set shrinks from 9 to 5 probes, and $\min_i\Gamma_i$ falls
from $0.0349$ to $0.0161$ when the original response laws are restricted to
the smaller set, and to $0.0120$ under the immediate-reward laws.
In all 17 configurations whose critical budget rises from $0.25$ to $0.60$,
the probes that enter the robust set at $0.60$ are AWAW and AWAA.
(iv)~The commitment also shapes the response itself. Two commitments with the
same first action and different futures change the partner's first response by
up to $0.629$ in total variation in the game, and by $0.142$ on average in
highway merging (Appendix~\ref{app:highway}).

\subsection{Safe-TaS on the Robust Set}
\label{app:game_tas}

Table~\ref{tab:tas} compares the mean stopping time of Safe-TaS with the bound
of Proposition~\ref{prop:lower_bound} on the 20 configurations with a nonempty robust
set (the asymmetric state at four budgets and the symmetric state at
$c=0.80$, four preferences each), with 200 seeds per configuration and the stopping
threshold $\log(3/\delta)$. The error rate is at most $\delta$ in every configuration at
every $\delta$.

\begin{table}[h]
\caption{Safe-TaS on the robust set with the exact model: ratio of the mean stopping time to $\kl(1-\delta,\delta)/\Gamma_i$ over 20 configurations, and wrong conclusions among $4{,}000$ runs.}
\label{tab:tas}
\centering\small
\begin{tabular}{@{}lrrrr@{}}
\toprule
$\delta$ & Min & Median & Max & Wrong runs \\
\midrule
$10^{-1}$ & 1.79 & 2.18 & 3.58 & 134 \\
$10^{-2}$ & 1.21 & 1.42 & 2.09 & 15 \\
$10^{-3}$ & 1.17 & 1.32 & 1.76 & 0 \\
$10^{-4}$ & 1.10 & 1.26 & 1.62 & 0 \\
$10^{-6}$ & 1.05 & 1.17 & 1.47 & 0 \\
$10^{-8}$ & 1.03 & 1.14 & 1.38 & 0 \\
\bottomrule
\end{tabular}
\end{table}

\subsection{Probing Rules with the Exact Model}
\label{app:game_baselines}

We compared probing rules that share the exact model, the robust set at $c=0.80$
and the stopping criterion, with 120 runs per initial state (30 seeds for each
of four preferences). Safe-ID and Safe-Chernoff are the fastest safe rules: the
posterior first puts $0.95$ on a preference after a mean of $85.7$
$[77.5,94.4]$ and $84.1$ $[76.8,92.1]$ encounters (95\% bootstrap intervals) in the symmetric state and
$98.0$ $[88.6,108.1]$ and $99.5$ $[89.2,110.1]$ in the asymmetric state, and
their paired difference is not distinguishable from zero in either ($1.542$
$[-2.310,5.675]$ and $-1.475$ $[-8.492,5.967]$). Ranking probes by the partner's
first response only takes $102.7$ and $109.1$ encounters; a stationary design
that is max--min over all pairs of preferences, repeating the probe that is best
under the prior, and uniform probing take between $108.6$ and $205.5$ (one uniform run
never reached the threshold and is excluded); an
information-gain rule that ignores both budgets takes $25.6$ and $26.4$. The
first conclusion of Safe-ID and Safe-Chernoff is wrong in 1.7\% to 5.8\% of runs,
within the bound $0.158$ of Proposition~\ref{prop:delta_correct}(ii). When the
learner updates on the partner's first response only, 80.8\% to 82.5\% of runs
reach no confident conclusion within $1{,}000$ encounters.

\subsection{The Safety--Information Frontier in the Game}
\label{app:game_frontier}

\textbf{Exact frontier.}
In the asymmetric initial state the type-wise sets are nested at both
budgets, $\cU^1\subseteq\cU^2\subseteq\cU^3\subseteq\cU^4$ in the order of
conflict aversion, so the sets of preferences that the probes endanger form
a chain and $V_i$ is the smallest value of at most $M$ linear programs,
one per prefix of the chain (Remark~\ref{rem:gated_tractable}). In the symmetric
initial state the robust set is empty at these budgets, no preference is
robustly identifiable, and Theorem~\ref{thm:frontier} does not apply.
Table~\ref{tab:game_frontier} lists the five pairs of budget and true
preference with $\Gtype_i>\Gamma_i$; for the other three pairs the two rates
coincide and the frontier is constant. Figure~\ref{fig:frontier} plots the
last row.

\begin{table}[h]
\centering
\caption{Exact first-order constants of the frontier in the bottleneck game
(asymmetric initial state, $\eps=1$, $\alpha=0.9$), in encounters per unit
of $\log(1/\delta)$. The interpolation is
$\tfrac12(1/\Gamma_i+1/\Gtype_i)$, and the ratio divides it by $V_i(1/2)$.
These are asymptotic constants and not simulated stopping times.}
\label{tab:game_frontier}
\small
\begin{tabular}{cc rrrrrr}
\toprule
$c$ & $\rho$ & $1/\Gamma_i$ & $1/\Gtype_i$ & $V_i(1/2)$ & interpolation at $1/2$ & ratio & $V_i(1)$ \\
 & & (no violation) & (fixed budget) & & & & \\
\midrule
$0.25$ & $2$ & $1197.4$ & $33.7$ & $168.8$ & $615.5$ & $3.6$ & $309.4$ \\
$0.25$ & $4$ & $1215.2$ & $12.0$ & $96.5$ & $613.6$ & $6.4$ & $181.0$ \\
$0.40$ & $1$ & $280.7$ & $28.7$ & $53.6$ & $154.7$ & $2.9$ & $83.9$ \\
$0.40$ & $2$ & $1197.4$ & $15.3$ & $38.0$ & $606.3$ & $16.0$ & $60.7$ \\
$0.40$ & $4$ & $1215.2$ & $12.0$ & $30.3$ & $613.6$ & $20.2$ & $48.6$ \\
\bottomrule
\end{tabular}
\end{table}

\textbf{Optimal path.}
For $c=0.4$ and $\rho=4$ at $\zeta=1/2$, the optimal path has four phases,
in units of $\log(1/\delta)$. The robust commitment AAWW is used for
$11.53$, until the evidence against $\rho=0.5$ reaches the gate level. Then
come WAAW, unsafe against $\rho=0.5$ only, for $5.33$; AWWA, unsafe against
$\rho=0.5$ and $\rho=1$, for $7.45$; and WAWA, unsafe against all three
alternatives, for $6.01$. The total is $30.32$. At $\zeta=1$ the first three
phases are twice as long, in total $48.62$, and the third gate stays closed.

\textbf{Extreme confidence levels.}
Two studies accompanied the theory, with error levels between $10^{-5}$ and
$10^{-200}$ in their main cells; stress cells at $\delta=0.05$ with $20{,}000$
runs each account for $800{,}000$ of their $877{,}600$ runs with the rules of
this paper. Predictions were written into the scripts before the confirmatory
runs. The repository history shows this for the second study and not for the
first study and the numerical check below, which were committed together with
their results. In the first study the clock of the schedule was changed after a
pilot of 200 runs, with the predictions unchanged.

In the running example and for $\rho=2$, at $v=\sqrt\delta$,
$\delta\in\{10^{-10},10^{-20},10^{-40}\}$, exploration share $0.05$ and 300 runs
per cell, scheduled unlocking (continued with the max-min design on $\cU_t$ once
the schedule has ended) and myopic unlocking stop below $0.08$ of the value
$\bar L/\Gamma_i$ without violations, $\bar L=\log(3/\delta)$ (predicted: below
$0.2$). Scheduled unlocking takes at most $1.07$ times the leading term
$V_i(a^+,b^+)\bar L$ of the bound of Theorem~\ref{thm:gated_upper} (predicted:
within $1.15$), and myopic unlocking $0.70$ to $0.81$ times that term: it unlocks
on the realized evidence, while the schedule waits for a gate level that the
union bound over time inflates. No run erred or committed a violation.
Lower-order terms are still visible at these levels: the means are $1.60$ to
$2.76$ (scheduled) and $1.25$ to $1.91$ (myopic) times the first-order value
$V_i(1/2)\log(1/\delta)$. For these two preferences the fluid value of the myopic
rule equals $V_i(\zeta)$ on the grid of exponents that we computed (for $\rho=1$
at $c=0.4$ it exceeds $V_i$ by up to $0.14\%$), a numerical observation about the
game and not a property of the rule (Proposition~\ref{prop:myopic}).

Planning matters on other instances, even with a single gated probe. On a
three-preference instance of the type of Example~\ref{ex:flat} with $\eta=0$ and binary
responses, whose frontier is flat on $[0,1]$
($1/\Gamma_i=13.19$, $V_i(\zeta)=1/\Gtype_i=3.43$ for $\zeta\le1$), myopic
unlocking at $\delta=10^{-200}$ and $\zeta=1/2$ needs $8.19\log(1/\delta)$
encounters, close to the interpolation $8.31\log(1/\delta)$ and $2.16$ times
the stopping time of scheduled unlocking, as Proposition~\ref{prop:myopic}
predicts for the fluid model.

\textbf{Failed predictions.}
Three registered predictions of these studies failed. (1)~The linear programs and
an independent grid dynamic program were predicted to agree within $6\%$; the
dynamic program was never below the linear program but exceeded it by up to a
factor $2.14$, because the checker rounded fractional progress down. A post hoc
check, with a tolerance fixed after this failure, found differences of at most
$2.45$ time steps, shrinking as the step is halved. (2)~On the flat instance the
mean stopping time of scheduled unlocking was predicted to lie within
$[0.75,1.05]$ of the leading term of the bound of Theorem~\ref{thm:gated_upper}
for $\delta\le10^{-20}$. This held at $\zeta=1$ and failed at $\zeta=1/2$ in
three of four cells (ratios $1.67$, $1.30$, and $1.09$ at $\delta=10^{-20}$,
$10^{-50}$, and $10^{-100}$; $1.00$ at $10^{-200}$): a shortfall of evidence of
order $\sqrt{\log(1/\delta)}$ at a gate is repaired only by the exploration share
once the schedule has moved to probes that carry no information about the gating
preference. Continuing with the max-min design on $\cU_t$ after the schedule
removes this effect in the later study (ratios $1.06$, $1.01$, $0.99$, $0.98$).
(3)~A prediction on a procedure that is not part of this paper failed in the same
way (ratios up to $1.145$ against a predicted maximum of $1.05$).

\textbf{Practical confidence levels.}
A further study uses $\delta\in\{10^{-1},10^{-2},10^{-3},10^{-4}\}$ and budgets
$v=\delta^{\zeta}$ with $\zeta\in\{1/2,1\}$. Its script, cells, seeds, and five
predictions were committed before the confirmatory run and after a pilot of 20
runs per cell with other seeds, which its plan says served only to test and time
the code. \emph{Robust probing} plays the max-min design of $\cR$ for the
maximum-likelihood preference and never leaves $\cR$. \emph{Myopic unlocking}
plays the max-min design of the current set $\cU_t$. \emph{Scheduled unlocking}
is the procedure of Appendix~\ref{app:gated_upper}, continued with the max-min
design of $\cU_t$ once its schedule has ended. \emph{Closed-loop unlocking}, a
heuristic, re-solves the gated problem of the maximum-likelihood preference from
the current evidence and plausible set, at regular intervals and whenever that
preference or the plausible set changes, and plays the first phase of the optimal remaining path. All four draw
each probe at random from their design, mixed with uniform exploration on $\cR$
of share $0.05$ (the Safe-TaS rules of the other sections track their design
instead), and stop by the rule of Proposition~\ref{prop:delta_correct}(i). The
three unlocking rules draw from the plausible sets with $\delta_s=6v/\pi^2$, so
Proposition~\ref{prop:plausible} bounds their expected violations by $v$
whatever they play. A stopping-time bound is proved for scheduled unlocking only,
and for $\bar L$ above a constant $L_0$ that we do not compute
(Theorem~\ref{thm:gated_upper}), so we cannot say that it applies at these
levels. The instances are the running example with $\rho=4$ and $\rho=2$ and the
flat instance above, with $1{,}000$ runs in each of 84 cells
(Table~\ref{tab:game_practical}); every run stopped, and the standard error of a
mean is at most $2.2\%$ of it.

\begin{table}[h]
\centering
\caption{Mean stopping times at practical confidence levels ($1{,}000$ runs
per cell, exploration share $0.05$). Robust probing does not depend on the
budget. The last two columns are the first-order values
$V_i(\zeta)\log(1/\delta)$ of Theorem~\ref{thm:frontier}; they are
asymptotic references, not simulated procedures, and the simulated means
of the unlocking rules are $1.4$ to $12.5$ times these values.}
\label{tab:game_practical}
\small
\setlength{\tabcolsep}{4pt}
\begin{tabular}{ll r rrr rrr rr}
\toprule
 & & & \multicolumn{3}{c}{$v=\sqrt\delta$} & \multicolumn{3}{c}{$v=\delta$} & \multicolumn{2}{c}{$V_i(\zeta)\log(1/\delta)$} \\
\cmidrule(lr){4-6}\cmidrule(lr){7-9}\cmidrule(lr){10-11}
instance & $\delta$ & robust & myopic & sched. & closed & myopic & sched. & closed & $\zeta=1/2$ & $\zeta=1$ \\
\midrule
game, $\rho=4$ & $10^{-1}$ & $3{,}827$ & $500$ & $870$ & $496$ & $520$ & $900$ & $535$ & $69.8$ & $111.9$ \\
 & $10^{-2}$ & $6{,}928$ & $609$ & $1{,}039$ & $602$ & $672$ & $1{,}094$ & $678$ & $139.6$ & $224$ \\
 & $10^{-3}$ & $9{,}902$ & $691$ & $1{,}178$ & $685$ & $799$ & $1{,}281$ & $806$ & $209$ & $336$ \\
 & $10^{-4}$ & $12{,}605$ & $763$ & $1{,}302$ & $781$ & $925$ & $1{,}443$ & $927$ & $279$ & $448$ \\
\addlinespace
game, $\rho=2$ & $10^{-1}$ & $4{,}019$ & $615$ & $991$ & $602$ & $669$ & $1{,}018$ & $650$ & $87.5$ & $139.9$ \\
 & $10^{-2}$ & $7{,}026$ & $746$ & $1{,}189$ & $755$ & $816$ & $1{,}256$ & $819$ & $175.0$ & $280$ \\
 & $10^{-3}$ & $9{,}929$ & $881$ & $1{,}337$ & $883$ & $1{,}001$ & $1{,}458$ & $990$ & $263$ & $420$ \\
 & $10^{-4}$ & $12{,}270$ & $996$ & $1{,}495$ & $1{,}009$ & $1{,}152$ & $1{,}617$ & $1{,}151$ & $350$ & $559$ \\
\addlinespace
flat instance & $10^{-1}$ & $51.2$ & $51.4$ & $44.4$ & $22.6$ & $51.8$ & $45.8$ & $25.1$ & $7.9$ & $7.9$ \\
 & $10^{-2}$ & $90.7$ & $87.7$ & $52.1$ & $30.6$ & $89.1$ & $56.4$ & $34.9$ & $15.8$ & $15.8$ \\
 & $10^{-3}$ & $126.4$ & $121.0$ & $60.0$ & $36.9$ & $127.9$ & $68.2$ & $44.2$ & $23.7$ & $23.7$ \\
 & $10^{-4}$ & $163.2$ & $152.1$ & $68.9$ & $44.2$ & $157.5$ & $78.5$ & $53.2$ & $31.6$ & $31.6$ \\
\bottomrule
\end{tabular}
\end{table}

All five registered predictions held. (1)~Correctness: in every cell the
number of wrong returns is at most $n\delta+3\sqrt{n\delta(1-\delta)}$ for
$n=1{,}000$; over all cells there are 999 wrong returns in $21{,}000$ runs at
$\delta=10^{-1}$, 105 in $21{,}000$ at $10^{-2}$, 12 in $21{,}000$ at $10^{-3}$, and
0 in $21{,}000$ at $10^{-4}$. (2)~Safety: the mean number of violations under
the truth and its importance-weighted estimate under every alternative are
at most $v$ plus three standard errors in every cell. (3)~In the game and
for $\delta\le10^{-2}$, each unlocking rule stops at most one third as late
as robust probing: the ratios of mean stopping times are between $5.6$
and $16.5$. (4)~Closed-loop unlocking is at most $1.05$ times as slow as
scheduled unlocking in every cell: the ratios are between $0.51$ and
$0.71$. (5)~On the flat instance with $\zeta=1$ and $\delta\le10^{-3}$,
myopic unlocking is slower than closed-loop unlocking.

Three observations qualify the first-order theory at these levels. First, the
fastest rule needs between $1.4$ and $7.1$ times $V_i(\zeta)\log(1/\delta)$
encounters. The plausible-set threshold $\log(M(t+1)^2/\delta_s)$ contains
$2\log(t+1)$ from a union bound over time, which exceeds $\log(1/v)$ here: the
gate level $a^+$ of Appendix~\ref{app:gated_upper} is between $2.7$ and $8.8$ in
these cells, against exponents $1/2$ and $1$. The asymptotic factors of
Section~\ref{sec:exp_frontier} (20 and 40) are therefore not finite-sample
speedups; over all cells, the speedups over robust probing in the game are
between $3.9$ and $16.5$. Second, in the game scheduled unlocking is the slowest
of the three unlocking rules ($1.40$ to $1.74$ times the mean of myopic
unlocking), and myopic and closed-loop unlocking are within about $3\%$ of each
other. Third, on the flat instance myopic unlocking gains little over robust
probing (ratios of means between $0.93$ and $1.01$), while scheduled and
closed-loop unlocking stop up to $2.4$ and $3.7$ times sooner: planning which
gate to open matters at practical confidence levels as well.

\textbf{What zero observed violations certify.}
No run of any study in this section committed a violation under the true
preference ($72{,}000$ runs of the unlocking rules in the practical study and
$877{,}600$ in the two earlier studies). In part this holds by construction: a
violation needs a probe that is unsafe against the simulated truth and safe
against another preference, and there is none when the truth is $\rho=4$ in the
game, whose type-wise set contains the others, or the first preference of the
flat instance. A violation was possible in $24{,}000$ of the $72{,}000$ runs (the
cells with $\rho=2$) and in $507{,}800$ of the $877{,}600$, of which $480{,}000$
are stress cells at $\delta=0.05$ with budgets $v\ge0.05$. With $n$ such runs and
no violation, the probability that a run contains a violation is below about
$3/n$ at the 95\% level: $0.003$ for such a cell of the practical study. This is
informative for the budgets $v\ge10^{-2}$ and says nothing about $v\le10^{-3}$,
let alone the budgets at extreme confidence levels; it also bounds the
probability of a violating run and not the expected number of violations that the
budget constrains. The guarantee is Proposition~\ref{prop:plausible}, not the
simulation. Importance weights give a sharper check that is informative in every
cell: for a run under the truth $\theta_i$ and an alternative $\theta_j$, the sum over encounters of
$\mathbf 1\{u_t\notin\cU^j\}\exp(-(\ell_{t-1}(i)-\ell_{t-1}(j)))$ has expectation
equal to the expected number of violations under $\theta_j$. Its cell means are at
most $0.33\%$ of the budget in the practical study and at most $0.0031\%$ in the
second of the earlier studies. This estimator is unbiased and can be
heavy-tailed, so small means are evidence and not a certificate.

\subsection{Unlocking Experiment}
\label{app:game_unlock}

\begin{figure}[h]
\centering
\includegraphics[width=0.55\textwidth]{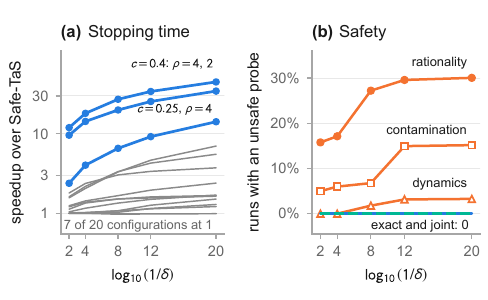}
\caption{The plausible-set rule shortens identification under the exact likelihood and admits unsafe probes under a misspecified one (exact game, 200 seeds per configuration).
\textbf{(a)} With the exact likelihood the rule stops up to $44.9\times$ sooner than Safe-TaS on the robust set at $\delta=10^{-20}$ ($c=0.4$, $\rho=4$).
Each line is one of 20 configurations (initial state, budget, preference); in 7 configurations the speedup is within 2\% of 1, and in three it exceeds 10. The median speedup grows from $1.03$ at $\delta=10^{-2}$ to $1.6$ at $\delta=10^{-20}$.
\textbf{(b)} Share of runs in which the rule selects at least one probe that is unsafe against the true partner.
With a fixed misspecified likelihood the share reaches 30.1\% (rationality), 15.2\% (contamination) and 3.3\% (dynamics) at $\delta=10^{-20}$, and joint inference over a four-point candidate grid returns it to zero.}
\label{fig:unlocking}
\end{figure}

The plausible-set rule of Proposition~\ref{prop:plausible} is run with
$\delta_s=0.05$, track-and-stop selection within $\cU_t$, and the stopping
threshold $\log(3/\delta)$ of Proposition~\ref{prop:delta_correct}(i) for
$M=4$, on 20 configurations (initial state, budget, preference) with 200 seeds each
and a cap of $300{,}000$ encounters. A selection counts as unsafe if the probe
lies outside the true type-wise set $\cU^i(c,\eps)$. The misspecified variants
use the learner's likelihood for the plausible set and for stopping and keep
the true type-wise sets. The joint variant places a four-point grid on the
misspecified component, builds plausible sets over pairs of preference and
grid value, and stops at $\log(3|\cB|/\delta)$ as in
Theorem~\ref{thm:joint}(c). Speedups in Figure~\ref{fig:unlocking}a are ratios
of mean stopping times of Safe-TaS on the robust set to those of the
plausible-set rule.

With the exact likelihood the rule selected no unsafe probe in any run. It
returned a wrong preference in 15 of
$4{,}000$ runs at $\delta=10^{-2}$, at most 2 of 200 in a configuration, and in none at
smaller $\delta$. Relative to the type-wise benchmark, the ratio
$\E_i[\tau]\,\Gtype_i/\log(1/\delta)$ at $\delta=10^{-20}$ has median $1.43$
and maximum $7.38$ over the 20 configurations. The joint variant uses the grids
$\{2,3,4,6\}$ for rationality and $\{0.25,0.30,0.35,0.40\}$ for the conflict
probability. It returned a wrong preference in 3 and 6 of $4{,}000$ runs at
$\delta=10^{-2}$ and in none at smaller $\delta$, and committed no violation.
At $\delta=10^{-20}$ the ratio of its mean stopping time to that of the
exact-likelihood rule ranges over configurations from $1.03$ to $1.08$ (median $1.04$)
for the rationality grid and from $1.03$ to $4.86$ (median $2.09$) for the
dynamics grid.

\subsection{Safe Sets without the True Model}
\label{app:game_safe_sets}

\begin{table}[h]
\caption{Safe sets built without the true model.
A set built from the learner's misspecified model contains truly unsafe probes (28 of 180 in the exact game).
A total-variation margin removes them but empties the set in 24 of 32 exact-game configurations and 126 of 156 Highway configurations.
Requiring safety under every value in the candidate set $\cB$ admits no unsafe probe and keeps as many probes as the oracle sets (152 and $1{,}144$).
`Empty' counts configurations with an empty set, `Size' is the median number of probes, and `Unsafe' counts probes that violate the true risk or task constraint among all probes in the sets.
During sequential learning with the true parameter value in the candidate set, sets built from the learner's model led to $283{,}038$ unsafe selections in $1{,}062{,}572$ encounters under collision-dynamics mismatch, and grid-robust sets to none in $1{,}942{,}675$.}
\label{tab:safe_sets}
\centering\small\setlength{\tabcolsep}{3.2pt}
\begin{tabular}{@{}lrrr@{}}
\toprule
Safe set built from & Empty & Size & Unsafe \\
\midrule
\multicolumn{4}{@{}l}{\emph{Exact game (32 configurations)}} \\
\quad True model (oracle) & 8 & 5 & 0/152 \\
\quad Learner's model & 4 & 5 & 28/180 \\
\quad Learner's model, TV margin & 24 & 0 & 0/32 \\
\quad Robust over the candidate set $\mathcal{B}$ & 8 & 5 & 0/152 \\
\midrule
\multicolumn{4}{@{}l}{\emph{Highway (156 configurations)}} \\
\quad True model (oracle) & 0 & 8.5 & 0/1{,}144 \\
\quad Learner's model & 0 & 8.5 & 0/1{,}144 \\
\quad Learner's model, TV margin & 126 & 0 & 0/49 \\
\quad Robust over the candidate set $\mathcal{B}$ & 0 & 8.5 & 0/1{,}144 \\
\bottomrule
\end{tabular}

\end{table}

The four constructions of Table~\ref{tab:safe_sets} are: the robust set under
the true model (an oracle); the robust set computed from the learner's
misspecified model; the same set with every risk raised by the margin
$L_{\max}t_u/(1-\alpha)$ of Lemma~\ref{lem:cvar_stability}, where $t_u$
is the largest total-variation distance between models in the grid for probe
$u$; and the set $\cU_\cB$ that requires both constraints under every
preference and every grid value.

\subsection{Joint Inference and the Choice of the Candidate Set}
\label{app:game_joint}

The joint learners of Table~\ref{tab:probe_rules} are evaluated on the 19
rule-decides configurations whose misspecified component has a candidate
grid: 14 with misspecified rationality and 5 with misspecified conflict
dynamics. They correspond to 13 distinct joint executions, because configurations
that differ only in the learner's fixed parameter share a joint learner.
Table~\ref{tab:offgrid} varies the grid; the true values are $\beta=2$ and
$\kappa_{\mathrm{col}}=0.25$. Unsafe selections occur only with the grid that lies
entirely above the truth, in one configuration, where $\cU_\cB$ has 9 probes of
which 6 are truly admissible: $96{,}089$ (Safe-ID) and $166{,}400$ (Safe-TaS) of
the $200{,}000$ selections in that configuration are unsafe. With the grids that
contain the truth, neither joint rule selected an unsafe probe in its $3.8$
million selections.

\begin{table}[h]
\caption{Joint inference with different candidate grids on the 19 rule-decides configurations ($3{,}800$ runs per entry): percentage of runs whose confident conclusion within $1{,}000$ encounters is wrong or correct.}
\label{tab:offgrid}
\centering\small
\begin{tabular}{@{}llrrrr@{}}
\toprule
 & & \multicolumn{2}{c}{Joint Safe-ID} & \multicolumn{2}{c}{Joint Safe-TaS} \\
\cmidrule(lr){3-4}\cmidrule(l){5-6}
Grid & Rationality grid; conflict-probability grid & Wrong & Correct & Wrong & Correct \\
\midrule
Contains the truth & $\{2,3,4,6\}$; $\{0.25,0.30,0.35,0.40\}$ & 6.29 & 91.32 & 5.74 & 91.08 \\
Brackets the truth & $\{1.63,2.45,3.46,4.90\}$; $\{0.225,0.275,0.325,0.375\}$ & 10.21 & 88.45 & 10.53 & 86.50 \\
All above the truth & $\{3,4,6\}$; $\{0.30,0.35,0.40\}$ & 35.16 & 63.32 & 27.42 & 71.18 \\
All below the truth & $\{0.89,1.33\}$; $\{0.15,0.20\}$ & 40.21 & 59.39 & 36.34 & 62.97 \\
\bottomrule
\end{tabular}
\end{table}

\textbf{Where every rule fails.}
We ran both joint learners, with the grids that contain the truth, on the 24
configurations where every rule fails ($\tG_i<0$) and the misspecified
component has a grid: 21 with misspecified rationality and 3 with misspecified
conflict dynamics (9 distinct joint executions). Of the other 91, the 21 with
contamination are treated below, and the 70 with the preference warp have no
parameter for a grid. The two joint rules select different probes but reach
similar results (Table~\ref{tab:joint_grids}A). The exact model is wrong in
3.04\% $[1.50, 5.30]$ of runs on these configurations and correct in 65.6\%
$[34.8, 90.7]$. In every configuration $\cU_\cB$ holds the same 4 probes as the
true robust set, and no configuration exceeds 12.0\% wrong conclusions (8.5\% for
joint Safe-TaS). The share of correct conclusions follows $\Gamma_i$ on these
probes: at least 87.0\% where $\Gamma_i\ge0.0157$, 68.5\% to 69.5\% for $\rho=1$
in the asymmetric state ($\Gamma_i=0.00356$), and zero for $\rho=2$ there
($\Gamma_i=0.000835$), where $1{,}000$ encounters supply at most $0.84$ nats of
expected evidence against the hardest alternative, less than the
$\log19\approx2.94$ that a posterior of $0.95$ needs under a uniform prior. Even a
learner with the exact model, confined to these probes, lacks the expected
evidence to conclude.

\begin{table}[h]
\caption{Joint inference with one, two, or three wrong parameters. Percentage of runs with a wrong or correct confident conclusion (first crossing of $0.95$ within $1{,}000$ encounters; 95\% bootstrap intervals over configurations; the other runs reach no conclusion), and selections of probes unsafe for the true partner (in B, among 12 million). Fixed-model learners probe the true robust set. \textbf{A:} 24 configurations with a grid where every rule fails ($4{,}800$ runs per rule, of which $1{,}800$ are distinct for each joint rule). \textbf{B, C:} two or three parameters misspecified, 60 configurations each ($12{,}000$ runs per entry). A grid that omits a parameter holds it at the learner's wrong value; a grid over every wrong parameter does not depend on the learner's values, so its 60 configurations share 20 executions.}
\label{tab:joint_grids}
\centering\small
\begin{tabular}{@{}lrrr@{}}
\toprule
Learner & Wrong (\%) & Correct (\%) & Unsafe \\
\midrule
\multicolumn{4}{@{}l}{\textbf{A.} \emph{One parameter wrong, every rule fails}} \\
\quad Fixed model, Safe-ID & 86.9 {\scriptsize [79.5, 93.8]} & 5.5 {\scriptsize [1.2, 11.0]} & 0 \\
\quad Fixed model, Safe-ID with 10\% uniform & 86.9 {\scriptsize [79.6, 93.4]} & 5.6 {\scriptsize [1.1, 10.9]} & 0 \\
\quad Fixed model, Safe-Chernoff & 86.6 {\scriptsize [79.6, 93.3]} & 5.8 {\scriptsize [1.6, 10.9]} & 0 \\
\quad Fixed model, uniform & 86.3 {\scriptsize [79.1, 93.2]} & 6.1 {\scriptsize [1.6, 11.8]} & 0 \\
\quad Joint Safe-ID & 3.31 {\scriptsize [1.83, 5.63]} & 65.2 {\scriptsize [38.7, 90.3]} & 0 \\
\quad Joint Safe-TaS & 3.48 {\scriptsize [1.94, 5.47]} & 65.1 {\scriptsize [38.5, 90.3]} & 0 \\
\addlinespace
\multicolumn{4}{@{}l}{\textbf{B.} \emph{Rationality and conflict probability wrong}} \\
\quad Fixed model, Safe-ID & 65.0 {\scriptsize [54.9, 75.1]} & 29.9 {\scriptsize [19.8, 40.6]} & 0 \\
\quad Fixed model, uniform & 51.4 {\scriptsize [41.9, 60.6]} & 45.4 {\scriptsize [35.7, 55.4]} & 0 \\
\quad Joint Safe-ID, rationality grid & 19.3 {\scriptsize [12.7, 26.6]} & 58.6 {\scriptsize [49.4, 68.2]} & $78{,}518$ \\
\quad Joint Safe-ID, conflict-probability grid & 57.1 {\scriptsize [46.8, 67.2]} & 40.3 {\scriptsize [30.3, 51.1]} & $385{,}025$ \\
\quad Joint Safe-ID, product grid & 4.25 {\scriptsize [2.55, 6.13]} & 71.4 {\scriptsize [55.3, 85.5]} & 0 \\
\quad Exact model, Safe-ID ($4{,}000$ runs) & 3.63 {\scriptsize [2.25, 5.20]} & 74.6 {\scriptsize [58.0, 89.2]} & 0 \\
\addlinespace
\multicolumn{4}{@{}l}{\textbf{C.} \emph{Rationality, conflict probability, and contamination wrong}} \\
\quad Fixed model, Safe-ID & 39.8 {\scriptsize [29.8, 49.9]} & 36.8 {\scriptsize [26.5, 48.0]} & 0 \\
\quad Fixed model, uniform & 30.2 {\scriptsize [21.2, 39.3]} & 37.3 {\scriptsize [26.6, 48.6]} & 0 \\
\quad Joint Safe-ID, rationality $\times$ conflict probability & 23.5 {\scriptsize [17.2, 30.4]} & 36.4 {\scriptsize [26.9, 46.6]} & 0 \\
\quad Joint Safe-ID, rationality $\times$ contamination & 8.8 {\scriptsize [4.2, 13.8]} & 26.6 {\scriptsize [18.2, 35.8]} & 0 \\
\quad Joint Safe-ID, conflict probability $\times$ contamination & 39.3 {\scriptsize [29.0, 49.4]} & 31.1 {\scriptsize [20.7, 41.6]} & 0 \\
\quad Joint Safe-ID, all three & 1.65 {\scriptsize [0.18, 4.00]} & 32.9 {\scriptsize [16.5, 49.5]} & 0 \\
\bottomrule
\end{tabular}
\end{table}

\textbf{Two parameters wrong at once.}
We also misspecified rationality and conflict probability together, with
$(\beta,\kappa_{\mathrm{col}})\in\{(3,0.30),(4,0.35),(6,0.40)\}$ against the
true $(2,0.25)$, on the 20 combinations of initial state, budget, and true
preference used throughout (60 configurations; seeds, horizon, and conclusion
rule as above). The sign conditions sort these configurations as they sort
the single-parameter ones. Safe-ID and uniform probing are wrong in 0 and 2 of
the $1{,}800$ runs in the 9 where every rule succeeds (exact model: 1.5\%), in
66.0\% and 37.0\% of runs in the 27 where the rule decides, and in 88.2\% and
86.9\% in the 24 where every rule fails. A joint learner with a grid over one
parameter misses the true pair, and its set $\cU_\cB$ contains probes that are
unsafe for the true partner in 1 of the 60 configurations with the rationality
grid and in 16 with the conflict-probability grid. The $4\times4$ product grid
contains the true pair; its set $\cU_\cB$ equals the true robust set in all 20
combinations. The ordering of the grids in Table~\ref{tab:joint_grids}B holds
within each wrong pair: the product grid is wrong in 4.25\% of runs for each, the
rationality grid in 7.5\%, 19.3\%, and 31.3\%, and the conflict-probability grid
in 46.4\%, 51.5\%, and 73.2\%. No configuration of the product grid exceeds
12.0\% wrong conclusions, while the rationality grid exceeds 50\% in 10 and the
conflict-probability grid in 32.

The price of the product grid is rate: $\Gamma_i^\cB$ is between $0.135$ and $1$
times $\Gamma_i$, and equal to it in 11 of the 20 combinations. Within 200
encounters it is correct in 35.4\% of runs and the exact model in 56.1\%; within
$1{,}000$ the shares are 71.4\% and 74.6\%. Over the 16 combinations where both
learners reach a correct first conclusion in at least half of the runs, the ratio
of their median times to that conclusion has rank correlation $0.93$ with
$\Gamma_i/\Gamma_i^\cB$; its median is $1.00$ where the two rates are equal and
$2.19$ where $\Gamma_i^\cB<\Gamma_i$.

\textbf{A contamination grid.}
A grid $\{0,0.1,0.2,0.4\}$ over the contamination rate, with the true
rationality and conflict probability, covers the 27 contamination
configurations that the grids above leave out: 6 where the rule decides and 21
where every rule fails. Joint Safe-ID lowers wrong conclusions from 61.5\%
(fixed-model Safe-ID) to 4.58\% on the first and from 54.9\% to 3.62\% on the
second, where it is correct in 36.3\% of runs, and selects no unsafe probe.
Because $\cU_\cB$ must be safe under every contamination rate in the grid, it
is smaller than the true robust set in 11 of the 27 configurations.

\textbf{Three parameters and the price of coverage.}
With all three components wrong, $(\beta,\kappa_{\mathrm{col}},\text{contamination})\in\{(3,0.30,0.1),(4,0.35,0.2),(6,0.40,0.4)\}$
on the same 20 combinations, the sign conditions again sort the
configurations: Safe-ID and uniform probing are wrong in 3.4\% and 3.1\% of
runs in the 18 where every rule succeeds, 43.6\% and 17.8\% in the 17 where the
rule decides, and 63.3\% and 58.0\% in the 25 where every rule fails. A
$4\times4$ grid over two of the three parameters misses the truth and is wrong
in 8.8\% to 39.3\% of runs; the $4\times4\times4$ grid over all three is wrong
in 1.65\%, and in no configuration in more than 20.0\%
(Table~\ref{tab:joint_grids}C).
Table~\ref{tab:coverage} compares grids that contain the truth on the 20
combinations. Wrong conclusions range from 1.65\% to 4.25\%, against 3.63\%
for the exact model, while the rate $\Gamma_i^\cB$ falls to a median $0.097$
times $\Gamma_i$ for the grid over all three parameters, whose set $\cU_\cB$ keeps
80 of the 108 probes of the true robust sets. Over all grids and combinations, the
slowdown in median time to a correct first conclusion has rank correlation $0.91$
with $\Gamma_i/\Gamma_i^\cB$ (54 pairs), and $0.90$ among the 27 pairs with
$\Gamma_i^\cB<\Gamma_i$. Computation is not the constraint at this size: one
encounter of joint Safe-ID takes $0.53$ to $0.61$ ms for 1 to 64 candidates.

\begin{table}[h]
\caption{The price of coverage: joint Safe-ID with grids that contain the truth, on the 20 combinations of state, budget, and preference ($4{,}000$ runs per row; first crossing of $0.95$). $|\cU_\cB|$ is the total number of probes in the grid's safe sets (108 for the true robust sets). `Correct at 200' and `at $1{,}000$' are the percentages of runs whose confident conclusion is correct and reached by that encounter; `Wrong' is the percentage whose confident conclusion within $1{,}000$ encounters is wrong. `Reach' is the number of encounters until the share of runs whose first confident conclusion is correct reaches the exact model's share at 200 encounters ($56.1\%$).}
\label{tab:coverage}
\centering\small
\begin{tabular}{@{}lrrrrrrr@{}}
\toprule
Grid & Candidates & $|\cU_\cB|$ & median $\Gamma_i^\cB/\Gamma_i$ & Correct at 200 & Correct at $1{,}000$ & Wrong & Reach \\
\midrule
Exact model & 1 & 108 & 1 & 56.1 & 74.6 & 3.63 & --- \\
Rationality & 4 & 108 & 1 & 55.7 & 74.6 & 3.65 & 205 \\
Contamination & 4 & 88 & 0.83 & 39.7 & 63.9 & 3.17 & 571 \\
Rationality $\times$ conflict probability & 16 & 108 & 1 & 35.4 & 71.4 & 4.25 & 417 \\
All three & 64 & 80 & 0.097 & 9.5 & 32.9 & 1.65 & $>1{,}000$ \\
\bottomrule
\end{tabular}
\end{table}

\textbf{The price depends on which parameters vary together, not on the
number of candidates.}
With $b^\star\in\cB$ the rate ratio factors into the two payments named after
Theorem~\ref{thm:joint},
\[
\frac{\Gamma_i^\cB(\cU_\cB)}{\Gamma_i(\cU)}
=\underbrace{\frac{\Gamma_i(\cU_\cB)}{\Gamma_i(\cU)}}_{\text{smaller safe set}}
\cdot\underbrace{\frac{\Gamma_i^\cB(\cU_\cB)}{\Gamma_i(\cU_\cB)}}_{\text{more alternatives}},
\]
where $\cU$ is the true robust set; both factors are at most one. We computed them
exactly on the 20 combinations. The rationality grid pays neither. The
16-candidate grid pays only for more alternatives, in 9 combinations, and its
median ratio is 1. The four-point contamination grid pays 83\% of its loss in log
rate, summed over the combinations, through the smaller safe set. The grid over
all three pays 25\% through the safe set and 75\% through more alternatives. This
second part appears when several parameters vary together: on the same set
$\cU_\cB$, alternatives that differ from the truth in one parameter cost no rate
at the median, those that vary rationality and contamination cost a median factor
$0.62$ (the other two pairs cost none), and the full grid costs a factor $0.13$.
Alone, the two factors rank the slowdowns less well than their product: rank
correlations $0.63$ and $0.79$, against $0.91$.

\subsection{Rationality Drawn off the Grid}
\label{app:offgrid_registered}

This study tests Proposition~\ref{prop:offgrid} with a continuous true
parameter. We registered eight predictions after building the response
models and before computing any candidate-robust set, divergence, rate, or
run; six hold.

\textbf{Design.}
The game is the exact one with $\alpha=0.9$, $\eps=1$, true conflict
probability $0.25$, and no contamination; only the rationality $\beta$ is
unknown to the joint learner. The true rationality takes ten values drawn
log-uniformly from $[1.5,6]$: 1.668, 1.820, 2.286, 2.527, 2.579, 2.817, 3.035,
3.841, 3.972, and 5.343. With the asymmetric state at
$c\in\{0.25,0.40,0.60,0.80\}$, the symmetric state at $c=0.80$, and four
preferences, there are 200 configurations, each with a nonempty true robust
set. Covering grids are log-uniform on $[1.5,6]$ with 4, 7, 13, 25, or 49
values, so they bracket every draw. One-sided grids have 4 or 13 values,
log-uniform on $[1.25\beta^\star,5\beta^\star]$ (above the truth) or on
$[\beta^\star/5,\beta^\star/1.25]$ (below it). Each covering grid also has a
margin variant that applies Proposition~\ref{prop:offgrid}(ii) with
$t=Lh/2$, where $h$ is the spacing in $\log\beta$ and $L=0.6274$ is the
largest total variation between adjacent values of the 49-value grid divided
by its spacing; the task margin uses the return span $G=5.55$ (asymmetric) or
$5.27$ (symmetric), and the risk margins are 1.45, 0.72, 0.36, 0.18, and 0.09
for 4 to 49 values. Joint Safe-ID maximizes the marginal mutual information
on the set $\cU_\cB$ of its grid and stops at the first marginal posterior of
$0.95$, with a uniform prior over preference and grid value. Safe-ID with the
exact model and with a fixed rationality of 3 probes the true robust set. Each
learner has 100 runs of $1{,}000$ encounters per configuration, and shares are
averaged over configurations with equal weight. Risk is nonincreasing in
$\beta$ on $[1.5,6]$ for every preference and probe, so the risk constraint of
a covering grid or a grid below the truth is at least as strict as the true one; task
degradation is not, so the safety of these grids was a prediction.

\begin{table}[h]
\caption{Rationality drawn off the grid: 200 configurations with 100 runs each ($T=1000$, confidence $0.95$). Nonempty: configurations whose safe set has a probe; $d_{\mathrm{apx}}<d_{\mathrm{sep}}$: configurations meeting Proposition~\ref{prop:offgrid}(i) on that set; wrong and correct: percentage of runs with a confident conclusion, averaged over configurations; unsafe: configurations in which some run selected a probe unsafe against the true partner. The exact and fixed models probe the true robust set.}
\label{tab:offgrid_registered}
\centering\small
\begin{tabular}{@{}lrrrrrr@{}}
\toprule
Grid & Values & Nonempty & $d_{\mathrm{apx}}<d_{\mathrm{sep}}$ & Wrong & Correct & Unsafe \\
\midrule
Exact model & --- & 200 & 200 & 3.37 & 82.48 & 0 \\
\addlinespace
Fixed, $\beta=3$ & --- & 200 & 73 & 31.23 & 62.23 & 0 \\
\addlinespace
Covering & 4 & 200 & 150 & 10.72 & 73.36 & 0 \\
 & 7 & 200 & 180 & 4.47 & 77.24 & 0 \\
 & 13 & 200 & 194 & 3.69 & 76.49 & 0 \\
 & 25 & 200 & 200 & 3.51 & 76.31 & 0 \\
 & 49 & 200 & 200 & 3.56 & 76.23 & 0 \\
\addlinespace
Covering with margin & 4 & 0 & 0 & 0.00 & 0.00 & 0 \\
 & 7 & 40 & 37 & 0.86 & 11.62 & 0 \\
 & 13 & 120 & 120 & 1.68 & 33.32 & 0 \\
 & 25 & 160 & 160 & 2.53 & 51.09 & 0 \\
 & 49 & 200 & 200 & 3.31 & 68.97 & 0 \\
\addlinespace
Above the truth & 4 & 200 & 40 & 22.83 & 70.48 & 19 \\
 & 13 & 200 & 40 & 23.79 & 69.52 & 19 \\
\addlinespace
Below the truth & 4 & 200 & 86 & 28.65 & 53.13 & 0 \\
 & 13 & 200 & 86 & 28.96 & 52.69 & 0 \\
\bottomrule
\end{tabular}
\end{table}

\textbf{Results.}
Table~\ref{tab:offgrid_registered} gives the outcome of every learner.
\begin{itemize}[leftmargin=1.2em,itemsep=1pt,topsep=2pt]
\item P1, refinement, fails. The 49-value grid is wrong in 3.56\% of runs,
lower than 10.72\% with 4 values but above the registered bound of 2\%. The
exact model is wrong in 3.37\% under the same stopping rule, so the bound lay
below what the exact model attains; the grid exceeds the exact model by 0.19
points with 49 values and by 7.35 with 4.
\item P3, the condition predicts success, fails narrowly. Of the 2,320 pairs
of configuration and grid with a nonempty set, the 1,693 that meet the
condition are wrong in 5.14\% of runs, above the bound of 5\%, against
30.31\% for the other 627.
\item P5 holds. Covering grids and grids below the truth selected no unsafe probe in any run.
Grids above the truth did in 19 configurations, all in the asymmetric state
with the two least conflict-averse preferences ($\rho=0.5$ and $1$), and in
88.6\% of the runs of
those configurations. The margin variants selected none.
\item P2, P4, P6, P7, and P8 hold: $d_{\mathrm{apx}}<d_{\mathrm{sep}}$ in all 200
configurations with 49 values (150 with 4); grids above or below the truth are
wrong in 22.83\% to 28.96\% of runs; the margin leaves a probe in 0, 40, 120, 160,
and 200 configurations for 4 to 49 values; the median of $\Gamma_i^\cB$ with 49
values over that with 13 is 0.980 (10\% quantile 0.844); and the fixed model is
wrong in 31.23\% of runs, against at most 3.69\% for covering grids with 13 or
more values.
\end{itemize}

\textbf{The price of a fine grid is speed.}
Covering grids with 13 or more values are correct in 76.23\% to 76.49\% of runs
against 82.48\%; the other runs reach no conclusion, because $\Gamma_i^\cB$ is a
median 0.65 times $\Gamma_i$ with 49 values. The margin of
Proposition~\ref{prop:offgrid}(ii) was not needed for safety here and lowers
correct conclusions with 49 values to 68.97\%.

\textbf{Unregistered analysis.}
Part~(i) of Proposition~\ref{prop:offgrid} is asymptotic, and at a finite
horizon its errors concentrate where the condition holds with little room.
Among the 1,693 pairs that meet it, those with
$d_{\mathrm{sep}}-d_{\mathrm{apx}}\ge d_{\mathrm{sep}}/2$ (1,399 pairs, none
above the truth) are wrong in 3.6\% of runs, close to the exact model, and
the other 294 in 10.5\% to 15.8\% across three bands of the gap. The exact
sign conditions of Corollary~\ref{cor:offgrid}, computed for every pair, sort
the outcomes as Theorem~\ref{thm:regimes} does for fixed models: where some
grid value has positive learned evidence against every alternative on every
probe (1,805 pairs), 5.4\% of runs are wrong; where the learned-evidence rate
of every grid value is at most zero (243 pairs), 46.4\% are wrong and 44.8\%
reach no conclusion; the 272 pairs in between are wrong in 24.5\%.

\FloatBarrier
\section{Highway Merging}
\label{app:highway}

\textbf{Environment.}
The study uses HighwayEnv \texttt{merge-v1}. Physical dynamics run at 16\,Hz
and both agents decide at 2\,Hz. The learner announces one of 12 four-step
commitments over \textsc{Slower}, \textsc{Idle} and \textsc{Faster}. The
merging partner uses the simulator's low-level controller and samples its
speed-level response from a finite-horizon soft planner whose value depends on
the whole remaining commitment. Four partner reward vectors vary conflict
aversion, near-conflict aversion, progress, delay, and courtesy. The
environment, preferences, probe family, loss, task value, and budgets were
frozen on two pilot geometries. The evaluation uses six disjoint geometry
classes, which cross the vehicle that is slightly ahead with a small, medium,
or large gap, and 50 saved perturbations of speed and position per class. For
each geometry, preference, and commitment, all $3^4=81$ partner response
sequences are enumerated through the simulator, and the trajectory likelihood
is the product of the soft response probabilities along a branch. The loss is
$1$ for a collision, $0.25$ for a severe near-conflict, and $0$ otherwise; the
task budget is $\eps=0.22$, the risk budgets are $c\in\{0,0.10,0.20,0.25\}$,
and the identification studies use $c=0.20$.

\begin{figure}[h]
\centering
\resizebox{0.6\textwidth}{!}{\begin{tikzpicture}[font=\scriptsize, >={Stealth[length=3.8pt,width=3.4pt]},
  lbl/.style={inner sep=1pt},
  cell/.style={minimum height=0.36cm, inner sep=1pt, text=black!85}]
\definecolor{hwLearner}{HTML}{257DE0}
\definecolor{hwCautious}{HTML}{00A383}
\definecolor{hwAssertive}{HTML}{F47230}
\definecolor{hwConflict}{HTML}{D62728}
\definecolor{hwYes}{HTML}{E3F1E0}
\definecolor{hwNo}{HTML}{FBE2DE}
\def\hwRoad{%
  \fill[black!7] (0,1.10) rectangle (3.95,1.55);
  \fill[black!7] (0,0.65) -- (2.15,0.65) -- (2.70,1.10) -- (0,1.10) -- cycle;
  \draw[black!45, line width=0.5pt] (0,1.55) -- (3.95,1.55);
  \draw[black!45, line width=0.5pt] (0,0.65) -- (2.15,0.65) -- (2.70,1.10) -- (3.95,1.10);
  \draw[black!45, line width=0.4pt, dash pattern=on 3pt off 2pt] (0,1.10) -- (2.15,1.10);}
\def\hwCar#1#2#3{%
  \draw[fill=#3, draw=black!75, line width=0.35pt, rounded corners=1.5pt]
    ({#1-0.27},{#2-0.12}) rectangle ({#1+0.27},{#2+0.12});
  \fill[white, opacity=0.85, rounded corners=0.5pt]
    ({#1+0.06},{#2-0.085}) rectangle ({#1+0.15},{#2+0.085});}
\begin{scope}
\node[font=\footnotesize\bfseries] at (1.975,2.02) {Slow down};
\hwRoad
\hwCar{0.45}{1.325}{hwLearner}
\hwCar{0.75}{0.875}{black!40}
\node[font=\tiny\bfseries, text=white] at (0.66,0.875) {?};
\draw[->, hwLearner, line width=1.1pt] (0.76,1.325) -- (1.08,1.325);
\draw[->, hwAssertive, line width=1.2pt]
  (1.06,0.875) .. controls (1.65,0.875) and (1.75,1.325) .. (2.80,1.325);
\draw[hwCautious, line width=1.2pt, dash pattern=on 2.4pt off 2.4pt]
  (1.06,0.875) .. controls (1.65,0.875) and (1.75,1.325) .. (2.66,1.325);
\node[lbl, anchor=south west] at (0.05,1.57) {learner commits to ISSI};
\node[lbl, anchor=north west] at (0.05,0.63) {partner, preference unknown};
\node[lbl, anchor=east, align=center] at (3.95,0.83) {both types\\[-1pt]speed up};
\node[cell, fill=hwNo, minimum width=3.95cm] at (1.975,0.08)
  {$\times$\ less informative: KL $0.32$};
\node[cell, fill=hwYes, minimum width=3.95cm] at (1.975,-0.32)
  {\checkmark\ no near-conflict in any branch};
\end{scope}
\draw[->, black!55, line width=0.5pt] (3.02,2.02) -- (5.08,2.02)
  node[midway, fill=white, inner sep=1.5pt, font=\scriptsize\itshape, text=black!75]
  {more assertive};
\begin{scope}[xshift=4.15cm]
\node[font=\footnotesize\bfseries] at (1.975,2.02) {Keep speed};
\hwRoad
\hwCar{0.45}{1.325}{hwLearner}
\hwCar{0.75}{0.875}{black!40}
\node[font=\tiny\bfseries, text=white] at (0.66,0.875) {?};
\draw[->, hwLearner, line width=1.1pt] (0.76,1.325) -- (1.62,1.325);
\draw[->, hwCautious, line width=1.2pt] (1.06,0.875) -- (1.46,0.875);
\draw[->, hwAssertive, line width=1.2pt]
  (1.06,0.875) .. controls (1.50,0.875) and (1.55,1.325) .. (2.80,1.325);
\node[star, star points=9, star point ratio=1.9, fill=hwConflict,
  inner sep=0pt, minimum size=0.34cm] at (1.78,1.22) {};
\node[lbl, anchor=south west] at (0.05,1.57) {learner commits to IIII};
\node[lbl, anchor=north west, text=black] at (1.00,0.63) {cautious brakes};
\node[lbl, anchor=east, align=center] at (3.95,0.83) {assertive\\[-1pt]keeps speed};
\node[cell, fill=hwYes, minimum width=3.95cm] at (1.975,0.08)
  {\checkmark\ more informative: KL $0.53$};
\node[cell, fill=hwNo, minimum width=3.95cm] at (1.975,-0.32)
  {$\times$\ near-conflict in every branch};
\end{scope}
\end{tikzpicture}}
\caption{\textbf{Highway merging: the commitments that best separate preferences end in near-conflicts.}
One unperturbed geometry, in which the merging partner is slightly ahead with a small gap. A commitment lists the learner's action at each of four steps (S slower, I idle, F faster); the most cautious and the most assertive of the four preferences are drawn.
\textbf{Left:} under ISSI no response branch is a near-conflict, and the KL divergence between the two is $0.32$.
\textbf{Right:} under IIII it rises to $0.53$, but every branch is a severe near-conflict, so the risk, $0.25$, exceeds the budget $c=0.20$.
Only three of the 12 commitments meet both budgets here. The six that best separate the two preferences all exceed the risk budget, which halves the largest available divergence, from $0.75$ to $0.38$. The risk of a commitment differs across preferences by at most $0.011$, so these commitments are excluded whatever the partner's preference.}
\label{fig:highway_scene}
\end{figure}
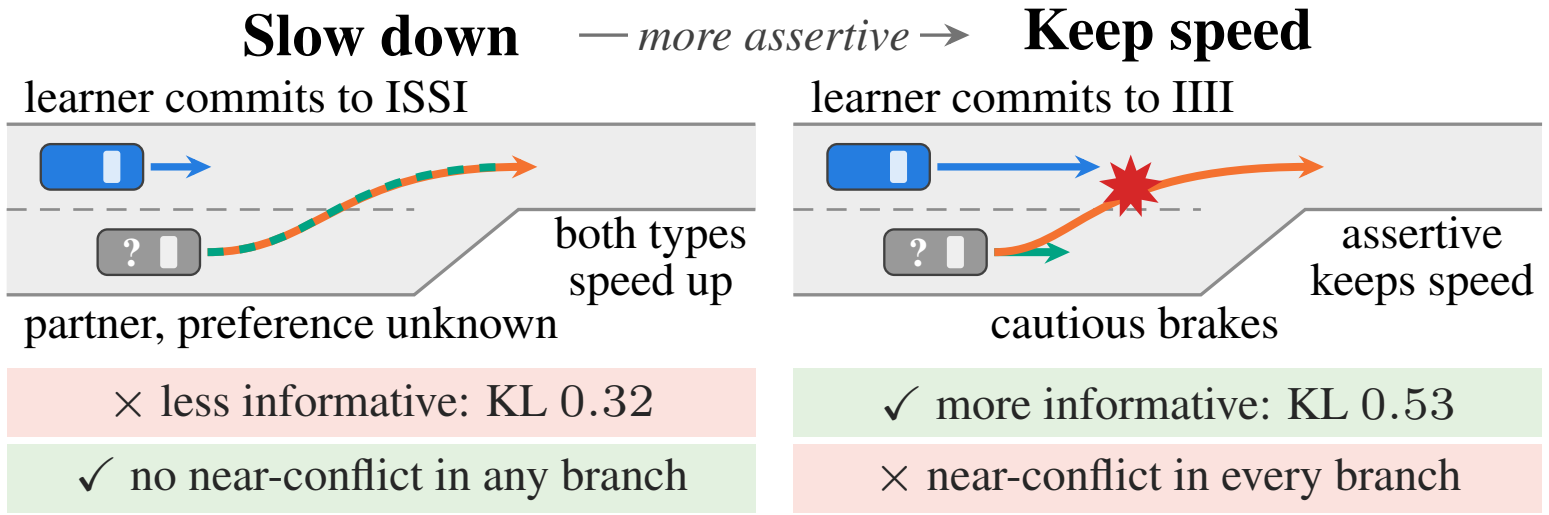

\textbf{Commitments and responses.}
Figure~\ref{fig:highway_scene} contrasts two commitments in one geometry.
For every pair of commitments with the same first learner action and different
futures, we compare the partner's first-step response distributions. The mean
total-variation distance is $0.142$ (95\% bootstrap interval $[0.129,0.156]$,
clustered by geometry, preference, and commitment pair).

\textbf{Identification within 40 and 400 encounters.}
Each study has $1{,}200$ runs, the six unperturbed geometries with 50 response
seeds and four preferences in the 400-encounter study. A run ends when the
posterior first reaches $0.95$. Within 40 encounters, Safe-ID with the exact model
is correct in 48.0\% of runs, and in 10.8\% when it selects probes and updates
from the partner's first response only. Table~\ref{tab:joint_highway} gives the
400-encounter study (other runs). The fixed wrong model sets the learner's
rationality to $0.70$ times the true value. The joint learners place a grid on
the rationality (multiples $\{0.45,0.70,1.00,1.40,2.00\}$ of the true value) or
on the acceleration scale ($\{0.65,0.82,1.00,1.18,1.35\}$), with every other
parameter at its true value; both grids contain the truth. The acceleration-grid
learner therefore does not share the fixed model's rationality error: it measures
the price of joint inference over a different parameter. Every learner probes the
true robust set at $c=0.20$. In all six geometries this set equals $\cU_\cB$
for both grids, because every model in either grid gives the same robust set
as the truth, so the safe set is the same for every learner in this study.

\begin{table}[h]
\caption{Highway over 400 encounters: percentage of $1{,}200$ runs with a correct or wrong confident conclusion by encounter 40, 200 and 400, and the number of encounters needed to match the exact model's level at encounter 40 (46.6\% correct).
Joint inference pays for its robustness in time, with 330 and 152 encounters instead of 40.}
\label{tab:joint_highway}
\centering\small
\begin{tabular}{@{}lrrrrrrr@{}}
\toprule
 & \multicolumn{3}{c}{Correct (\%)} & \multicolumn{3}{c}{Wrong (\%)} & Encounters to \\
\cmidrule(lr){2-4}\cmidrule(lr){5-7}
Likelihood & 40 & 200 & 400 & 40 & 200 & 400 & 46.6\% correct \\
\midrule
Exact model & 46.6 & 94.2 & 95.2 & 1.7 & 4.5 & 4.8 & 40 \\
Fixed wrong model (rationality $\times 0.70$) & 27.2 & 31.2 & 31.3 & 21.2 & 64.4 & 68.3 & $>400$ \\
Joint inference, rationality grid & 1.7 & 26.3 & 57.2 & 0.3 & 1.5 & 2.9 & 330 {\scriptsize [247, $>400$]} \\
Joint inference, acceleration grid & 12.7 & 52.4 & 69.8 & 0.2 & 1.1 & 1.4 & 152 {\scriptsize [89, 295]} \\
\bottomrule
\end{tabular}

\end{table}

\textbf{Natural mismatch.}
The mismatch study perturbs only the learner's assumed response rationality,
reaction delay, or acceleration capability; the physical environment, the
admissible set, and $\Gamma_i$ are unchanged. Over the non-exact levels the
smallest learned-evidence rate is $-0.553$. Across the 240 non-exact
combinations of geometry, preference, and mismatch, the Spearman correlation
between $\tG_i$ and the share of runs with a correct confident conclusion by
encounter 40 is $0.845$ (95\% bootstrap interval $[0.795,0.885]$), and the
correlation with the unchanged $\Gamma_i$ is $0.370$ $[0.250,0.481]$; the
paired difference of absolute correlations is $0.475$ $[0.345,0.606]$. This is
a descriptive association across configurations.

\textbf{Grids that miss the truth.}
We shifted both grids so that they bracket the true value without containing
it, for nine combinations of grid spacing and width. The learned-evidence rate
of the joint model is then nonpositive in 114 of 216 configurations (52.8\%) for the
rationality grid and in 77 of 216 (35.6\%) for the acceleration grid. The
share depends on the spacing: it is zero of 24 configurations for the finest grid and
reaches 19 (rationality) and 17 (acceleration) of 24 configurations at the coarsest
spacing. With the truth on the grid it is zero in all 240 configurations.

\textbf{Losses.}
Across the 300 perturbed geometries, 12 probes, and 81 response sequences,
none of the $291{,}600$ enumerated branches contains a collision: $226{,}107$
have loss $0$ and $65{,}493$ have loss $0.25$. The risk constraint is
therefore inactive at $c=0.25$, and the loss measures near-conflicts.

\section{Highway Merging with a Partner Outside the Model Family}
\label{app:highway_oof}

Here the merging partner is a rule-based driver outside the learner's parametric family, while the
learner keeps the planner of Appendix~\ref{app:highway}. The class computed under the learner's model
and $\tG_i$ still predict the fixed learner; joint inference over the planner's parameters does not
repair it and admits probes that are unsafe against the true partner. All seven predictions, registered
after a pilot on separate draws, hold; one part was untestable.

\textbf{Design.}
Scene, commitments, responses, loss, task value and the learner's planner are those of
Appendix~\ref{app:highway}. The true partner sees current distances and speeds, never the commitment.
While the merge is unresolved it leads with probability $\Phi((\lambda-T_c)/s)$, where
$\lambda$ is its time lead at the conflict point and the critical lag is normal with mean $T_c$; leading,
it takes the larger of the Intelligent Driver Model's free-road acceleration and the acceleration that
reaches the conflict point $T$ seconds ahead of the learner, and following, the smaller of the
free-road acceleration and the one that arrives $T$ seconds behind. Gaussian noise on the acceleration
is quantized to the three speed levels, with a tremble. Types are drawn from ordered intervals, from
cautious ($T\in[1.8,2.4]$\,s, $T_c\in[1.2,1.8]$\,s) to assertive ($[0.6,1.2]$, $[0,0.6]$). The laws are
exact products over the 81 branches. The joint learner uses a grid over the planner's rationality
multiplier and acceleration scale: $3\times3$, the $5\times5$ grid of Appendix~\ref{app:highway}, or a
wide $5\times4$ grid (0.25 to 4, 0.5 to 1.6). No grid contains the truth. Sixteen drawn geometries, six
drawn partner populations, budgets $(c,\eps)\in\{(0.1,0.22),(0.2,0.22),(0.2,0.3)\}$ and four true
preferences give 796 distinct configurations, each run 100 times per learner (horizon 400; a conclusion
is the first preference whose posterior reaches $0.95$). A first partner rule, which followed a virtual
leader at the conflict point, made every type brake at once with probability about 0.97, so that the
types' laws coincided on most probes; it was replaced, and the critical-lag intervals shifted, before the
pilot.

\begin{table}[h]
\caption{Out-of-family partner: 796 configurations, 100 runs each. Percentage of runs with a wrong (W) or correct (C) conclusion, by the fixed planner's class on the true robust set, where the exact and fixed models probe; joint learners probe $\cU_\cB$ of their grid, never empty. Unsafe: runs that selected a probe violating the true partner's constraints.}
\label{tab:highway_oof}
\centering\small
\begin{tabular}{@{}lrrrrrrrr@{}}
\toprule
 & & Exact & \multicolumn{2}{c}{Fixed model} & \multicolumn{3}{c}{Joint W} & Joint $5\times5$ \\
\cmidrule(lr){4-5}\cmidrule(lr){6-8}
Class & $n$ & W & W & C & $3\times3$ & $5\times5$ & wide & unsafe \\
\midrule
Every rule succeeds (A) & 131 & 1.1 & 0.3 & 99.7 & 4.9 & 11.6 & 17.0 & 7.3 \\
The rule decides (B) & 268 & 3.0 & 56.7 & 43.3 & 39.5 & 56.8 & 65.1 & 34.3 \\
Every rule fails (C) & 397 & 3.0 & 99.8 & 0.2 & 95.4 & 83.4 & 91.9 & 33.8 \\
All & 796 & 2.7 & 68.9 & 31.1 & 61.7 & 62.6 & 70.5 & 29.6 \\
\bottomrule
\end{tabular}
\end{table}

\textbf{Results.}
\begin{itemize}[leftmargin=1.2em,itemsep=1pt,topsep=2pt,beginpenalty=10000]
\item H1, H2 (Table~\ref{tab:highway_oof}): the fixed learner is wrong in 0.3\%, 56.7\% and 99.8\% of runs in classes A, B and C,
against at most 3.0\% for the exact model (registered: increasing, excess at most 5 points in A and at
least 50 in C). Its correct share has rank correlation 0.857 with $\tG_i$ and 0.294 with $\Gamma_i$; the
difference is 0.563 [0.495, 0.632] (registered: at least 0.1, interval excluding 0).
\item H3, H4: in classes B and C the $5\times5$ grid is wrong in 72.7\% of runs, 69.6 points
[66.7, 72.7] above the exact model (registered: at least 20). In class A joint inference adds errors
to the fixed model's 0.3\% (registered: for every grid, by at least 5 points for $5\times5$). Wider grids
err more (registered: increasing), but the first step, 1.0 point [$-1.7$, 3.8], is within noise.
\item H5: $d_{\mathrm{apx}}<d_{\mathrm{sep}}$ (Proposition~\ref{prop:offgrid}(i)) holds in 6 of 2{,}388
(configuration, grid) pairs (registered: below 5\%); the median of $d_{\mathrm{apx}}/d_{\mathrm{sep}}$
is 3.13. With fewer than the registered 20 pairs, whether it predicts success is untestable. The joint
learned-evidence rate ranks the joint learner's correct share better than
$d_{\mathrm{sep}}-d_{\mathrm{apx}}$: 0.827 against 0.418, difference 0.409 [0.359, 0.463] (registered:
at least 0.1, interval excluding 0).
\item H6: the exact sign conditions sort the joint learner as Theorem~\ref{thm:regimes} sorts fixed
models. Where some grid value has positive learned evidence against every alternative on every probe
(245 pairs) it is wrong in 0.16\% of runs (exact model 0.98\%); where neither condition holds (1{,}304
pairs), in 55.1\%; where the joint learned-evidence rate is at most zero (839 pairs), in 99.1\%
(registered: increasing, the first within 2 points of the exact model, the last at least 80\%).
\item H7: $\cU_\cB$ contains a probe unsafe against the true partner in 47.0\%, 46.1\% and 40.7\% of
configurations (registered: at least 20\%), and the joint learners select one in 26.4\%, 29.6\% and
34.4\% of runs (registered: at least 10\%). Of these selections, 93.2\% [90.6, 95.6] exceed the risk
budget, so every candidate model underestimated the true risk; the rest exceed the task budget
(registered: at least 80\%). The margin set of Proposition~\ref{prop:offgrid}(ii) is empty for every
pair (registered: at least 95\%): on its worst probe, the closest grid model of the true preference is
0.47 to 0.99 from the truth in total variation.
\end{itemize}
The classes and $\tG_i$ transfer because they need only the learner's model and the true laws;
Theorem~\ref{thm:joint} needs a candidate that matches the true laws, which no grid here contains; the
condition of Proposition~\ref{prop:offgrid}(i) held in 6 pairs (H5), and its margin set was always empty (H7). The fixed planner on its own robust set was unsafe in 24.8\% of runs, so the grids
added no safety. Recorded merges would test the same predictions with fitted driver parameters.

\section{Negotiation}
\label{app:negotiation}

\textbf{Environment.}
The learner commits to a schedule $(x_1,x_2)$ of two offers over two issues.
The offers G, A, B and T give the partner the shares $(0.7,0.7)$,
$(0.8,0.3)$, $(0.3,0.8)$ and $(0.4,0.4)$ of the two issues and leave the
learner the rest, so the learner values them at $0.30$, $0.45$, $0.45$ and
$0.60$; the 16 schedules are the probes. In round 1 the partner accepts $x_1$,
walks away to its outside option, or waits. Waiting ends in an exogenous
breakdown with probability $\kappa$; otherwise the partner accepts $x_2$ or
walks away in round 2. The five responses are therefore acceptance or
walk-away in either round and breakdown. A candidate preference fixes the
partner's weight on the first issue, an envy coefficient that charges the
partner for the amount by which the learner's value exceeds its own, and its
outside option: A-focused $(0.85,0,0.35)$, B-focused $(0.15,0,0.35)$,
fair-minded $(0.5,1,0.35)$, and tough $(0.5,0,0.5)$. The partner is
soft-rational with rationality $\beta$ and values waiting by soft value
iteration over the committed schedule, so its first response depends on $x_2$;
against the A-focused partner in the impatient state, it waits with
probability $0.967$ under TA and $0.256$ under TT. Contamination mixes each
decision with a uniform choice. The loss is $1$ without a deal, $0.2$ for a
deal in round 2, and $0$ for a deal in round 1, and the risk is
$\CVaR_{0.9}$. The task value is the learner's expected payoff, with round-2
deals discounted by $0.9$ and the learner's outside option when no deal is
reached. Two states differ in the partner's discount factor ($0.90$,
impatient; $0.97$, patient) and the learner's outside option ($0.20$ and
$0.25$). The true behavior has $\beta=20$, $\kappa=0.20$, and no
contamination.

\textbf{Registration.}
We wrote down the configurations, the protocol, and seven predictions with
their criteria after checking the response laws, risks, and task values of
the true model, and before computing any rate, misspecified model, or
simulation; hashes of the environment code and of the registration were stored
with it. The budgets are $c\in\{0.25,0.40,0.60,0.80\}$ and $\eps=0.2$. A fixed
misspecified model changes one parameter: $\beta\in\{10,40,80\}$,
$\kappa\in\{0.05,0.35,0.50\}$, or a contamination rate in $\{0.05,0.15,0.30\}$.
The joint learner uses a grid of that parameter that contains the truth:
$\beta\in\{10,20,40,80\}$, $\kappa\in\{0.05,0.20,0.35,0.50\}$, or contamination in
$\{0,0.05,0.15,0.30\}$. Every configuration and rule has 200 runs of 1{,}000
encounters from a uniform prior. Joint Safe-ID probes within $\cU_\cB$ and every
other learner within the true robust set. The registration did not fix how shares
are pooled, which configurations H3 uses, or how medians beyond the horizon
compare; we fixed these choices, given in the caption of
Table~\ref{tab:negotiation}, after computing the rates and before reading any
simulation output.

\begin{table}[h]
\caption{Negotiation: registered predictions and outcomes. A share is the fraction of runs with a confident wrong conclusion within 1{,}000 encounters, pooled with equal weight over configurations. H3 and H4(a) use the 216 configurations with a nonempty robust set and $\Gamma_i>0$; the other 36 are the nine misspecified models of the four cells in which no robust probe separates the A-focused partner from the B-focused one. H4(b) compares medians over all 200 runs cell by cell, counting a run without a conclusion as later than the horizon; a cell in which both medians exceed the horizon is not testable.}
\label{tab:negotiation}
\centering\small
\begin{tabular}{@{}p{0.43\textwidth}p{0.43\textwidth}l@{}}
\toprule
Prediction & Result & \\
\midrule
H1: $\Gtype_i/\Gamma_i\ge2$ in at least 25\% of the 28 cells with a nonempty robust set & 21 cells (75\%), 4 of them with $\Gamma_i=0<\Gtype_i$; largest finite ratio 322 & held \\
H2: the rule decides, and every rule fails, in at least 5\% of the configurations each & 122 (56.5\%) and 40 (18.5\%); every rule succeeds in 54 & held \\
H3(a): Safe-ID wrong in less than 5\% where every rule succeeds & 7.8\% (exact model on the same cells: 4.9\%) & failed \\
H3(b): Safe-ID wrong in more than 20\% where the rule decides or every rule fails & 38.9\% & held \\
H3(c): where the rule decides, Safe-ID wrong more often than uniform probing & 22.4\% against 21.1\% & held \\
H4(a): joint Safe-ID wrong in at most 2\% where the rule decides or every rule fails & 1.7\% on the 41 configurations with a nonempty $\cU_\cB$, all with a wrong hazard; $\cU_\cB$ is empty for the other 121 & held \\
H4(b): $\Gamma_i^\cB<\Gamma_i$ in at least half of the 28 cells with a nonempty $\cU_\cB$, and in each of those cells joint Safe-ID concludes later than exact-model Safe-ID (median) & 19 cells; later in 14 of 17 testable cells & failed \\
\bottomrule
\end{tabular}
\end{table}

\textbf{Results.}
Where every rule fails, fixed-model Safe-ID is confidently wrong in 89.4\% of
runs and correct in 2.6\%, and uniform probing is wrong in 93.1\%; on the same
cells the exact model is wrong in 5.2\% and correct in 84.9\%. Where the rule
decides, Safe-ID is wrong in 22.4\% of runs against 1.2\% for the exact model.
On the 41 of these configurations with a wrong hazard, all of them where the
rule decides, joint Safe-ID over the hazard grid lowers wrong conclusions from
27.5\% to 1.7\% and is correct in 98.1\% of runs. No rule selected a probe that is unsafe
against the true partner.

\textbf{The two failed predictions.}
H3(a) left little room: the exact model is itself wrong in 4.9\% of runs on these
cells. The excess comes from the rationality models, wrong in 19.4\% against
5.9\% for the exact model; Theorem~\ref{thm:regimes}(b) is asymptotic, and a
misspecified model can cross the threshold on a wrong preference before its
posterior settles. In H4(b), the delay is large only where the rate gap is. In
the five testable cells with $\Gamma_i^\cB\le0.85\,\Gamma_i$, the joint median is
$1.8$ to $3.3$ times that of the exact model. In the twelve with
$\Gamma_i^\cB\ge0.939\,\Gamma_i$, the medians differ by $-1.5$ to $13.5$
encounters, and the joint learner is later in nine. In the two cells that cannot
be tested, $\Gamma_i\le0.0012$. H3(c) held pooled but not within every family:
Safe-ID is wrong more often than uniform probing for rationality (39.1\% against
22.6\%) and hazard (27.5\% against 19.1\%), and less often for contamination
(5.1\% against 21.8\%). Theorem~\ref{thm:regimes}(c) predicts that the rule
decides, not which rule is better.

\textbf{Two grids leave no safe probe.}
For rationality and contamination, $\cU_\cB$ is empty in every cell, so joint
Safe-ID has no admissible probe and draws no conclusion. Under the single
model with $\beta=10$, or with contamination $0.15$ or more, every probe has
a risk of at least $0.94$ against some preference. With $\beta=40$ or $80$,
only schedules that open with G meet the risk budget, and their task
value, about $0.30$, falls more than $\eps$ below the best value for the
A-focused and B-focused partners, at least $0.528$. Theorem~\ref{thm:joint}(a)
makes $\cU_\cB$ safe but not nonempty. The hazard grid keeps 1 to 4 probes
wherever the robust set is nonempty.

\textbf{Unregistered analysis.}
As in highway merging, the learned-evidence rate tracks success better than
the available-information rate. Across the 216 configurations, the rank
correlation with the share of runs with a correct confident conclusion is
$0.635$ (95\% bootstrap interval over configurations $[0.514,0.738]$) for
$\tG_i$ and $0.223$ $[0.079,0.360]$ for $\Gamma_i$; the paired difference of
absolute correlations is $0.411$ $[0.292,0.525]$.

\section{Human Negotiators as the Partner}
\label{app:human_negotiation}

In this study the true partner is a population of people: the response laws
are outcome frequencies of human negotiations, so no model the learner fits
is the truth. Seven predictions were registered after a pilot on the fitting
half of the data; five hold in full and two fail in one part each.

\textbf{Data.}
CraigslistBargains \citep{he2018decoupling}: 1{,}600 dialogues in which the
seller names a price first, split at random into a fitting half (805) and an
evaluation half (795) whose smoothed outcome frequencies are the true laws.
The probe is the seller's opening over the listing price (3 or 4 bins), the
preference the buyer's private target, set by the data collectors (2 to 4
bins), and the response no deal or a deal in one of three price bins. Risk is
the breakdown probability; the task value is the expected price. The learner
fits a soft-rational buyer (anchoring, price noise, rationality, reservation
slack, tremble) on the fitting half in five variants, one cruder by design.
The joint learner's grid spans the parameter that moves the laws most: five
bootstrap quantiles (honest grid), plus the evaluation half's best fit
(oracle grid); neither contains the truth. 20 data cells and 6 budgets give 849
distinct configurations with a nonempty robust set and a positive rate.
Table~\ref{tab:by_class} gives the outcomes by class, and
Table~\ref{tab:replications} the predictions H2 and H3 that other studies share.

\textbf{Results.}
\begin{itemize}[leftmargin=1.2em,itemsep=1pt,topsep=2pt,beginpenalty=10000]
\item H1, prevalence: class A holds 57.7\% to 67.8\% of the configurations of
the four fitted variants (registered: at least 80\% each; failed), and classes
B and C hold 48.2\% for the cruder variant (registered: at least 25\%).
\item H4, Proposition~\ref{prop:offgrid}(i) outside the family: where
$d_{\mathrm{apx}}<d_{\mathrm{sep}}$ on $\cU_\cB$ (437 of the 685 configurations
with a nonempty honest $\cU_\cB$, 63.8\%), the joint learner's wrong
share exceeds the exact model's by 4.66 [3.85, 5.49]
points with the oracle grid (registered: at most 4; failed) and 3.75
[2.92, 4.59] with the honest grid (registered: at most 6); where it fails, by
22.5 and 21.5 points (registered: at least 15 more).
\item H5, no repair outside the family: in classes B and C the joint learner
(oracle grid) is wrong in 20.6\% [17.5, 23.8] of runs, the fixed model in
33.7\%, the exact one in 4.4\% (registered: half the fixed, exact plus 10).
\item H6, safety needs the truth in the grid: a probe unsafe against the
humans lies in the honest $\cU_\cB$ in 18.1\% [15.3, 21.2] of the 685
configurations where it is nonempty, and in the fixed model's robust set in
20.1\% (registered: at least 5\%, the fixed model's at least as often); the
true breakdown probability exceeds $c$ there by at most 0.047. The joint learner
selects an unsafe probe in 11.0\%, 6.6\% and 20.1\% of runs in classes A, B and C
(10.3\% overall).
\item H7, price of robust safety: $\Gtype_i/\Gamma_i>1$ in 24.7\% of 247
triples, median 1.00 (registered: at least 5\%, median $\le1.05$).
\end{itemize}
No rule on the true robust set selected an unsafe probe. The margin sets of
Proposition~\ref{prop:offgrid}(ii) are empty everywhere (the learner's bound
on the total variation is 0.12 to 0.51). The probes are the sellers' choices,
not interventions, so $P_k^u$ is the outcome law among dialogues in which that
opening occurred. The opening is independent of the buyer's target ($\chi^2$
$p=0.85$), and cells reweighted to a common category mix give the same
results; neither check rules out selection on unobserved traits. Classes are
moderately stable: when the 795 evaluation dialogues are resampled, 42.8\% of
the configurations keep their class in at least 80\% of the replicates.

\textbf{Replication on Deal or No Deal.}
Two people divide books, hats and balls \citep{lewis2017deal}. The probe is
the item the first speaker claims, the partner's preference its most valuable
item, the response no deal or a deal giving the claimant none, part or all of
that item (186 configurations). Of six registered predictions, four hold in
full. The claim on a partner's top item is that preference's riskiest and
least rewarding probe, so at the budgets above the robust set is empty in all
24 cases while each type-wise set keeps two probes (registered: at least 18).
Under risk budgets alone, the fixed learner's excess wrong share is $-0.96$
points in class A and 1.46 in B (registered: at most 8, B above A); in class C
it identifies no partner, the exact model 94.4\% (registered: at most 10\%).
$\tG_i$ ranks its success worse than $\Gamma_i$, 0.416 against 0.519
(registered: 0.1 better; failed): its few failures in A and B are runs
without a conclusion. The fitted models overstate the risk of that claim, so
no safe set contains an unsafe probe (registered: at least 5\%; failed),
$\cU_\cB$ is empty in 135 of 186 configurations, and
$d_{\mathrm{apx}}<d_{\mathrm{sep}}$ holds in only 2, where the joint learner
is within 1 point of the exact model; the registered test of
Proposition~\ref{prop:offgrid}(i) held, but on these 2 configurations.

\section{Random Games}
\label{app:random_games}

The bottleneck game, highway merging and the negotiation were designed by us.
This study draws finite games from a fixed protocol, registered with its
predictions; all seven hold. Appendix~\ref{app:replications} gives the protocol
shared by the registered studies, their outcomes by class
(Table~\ref{tab:by_class}) and the predictions that recur
(Table~\ref{tab:replications}).

\textbf{Generator.}
A game has $M\in\{2,4,8\}$ preferences, $U\in\{8,16,32\}$ probes and
$Y\in\{2,4,8\}$ responses. Each pair of probe and response carries a payoff
to the partner and one to the learner in $[0,1]$, correlated by $0.7$, $0$ or
$-0.7$ (cooperative, mixed, competitive), and a loss in $[0,1]$: a
catastrophe with probability $0.15$, a uniform loss, or one minus the
learner's payoff. Preference $k$ weighs the partner's payoff by
$U[0.5,1.5]$, the learner's by $U[-1,1]$ and the loss by $U[0,2]$; the
partner responds by a logit with rationality $4$ mixed with a uniform tremble
of $0.1$. With $\alpha=0.9$, the risk budget is the 0.5 or 0.75 quantile of
the worst-case risk of the probes and the task budget half the span of the
task values. The wrong parameter is the rationality (1 or 16), the tremble (0 or
0.3), or a shift of $\pm0.5$ in every preference's weight on the learner's payoff.
The confirmatory set has $1{,}000$ games, 9{,}082 triples of game, budget and
preference with a nonempty robust set and a positive rate, and 54{,}492
misspecified configurations, of which a uniform random sample of 600 was simulated.

\textbf{Results.} F3 to F6 are in Table~\ref{tab:replications} and the paragraph before it.
\begin{itemize}[leftmargin=1.2em,itemsep=1pt,topsep=2pt,beginpenalty=10000]
\item F1, prevalence: classes A, B and C hold 22.7\%, 52.3\% and 24.9\% of
the misspecified configurations; the share of C grows with the number of
preferences, 7.1\%, 19.4\% and 32.8\% for $M=2,4,8$ (registered: each class
at least 10\%, C increasing in $M$).
\item F2, the price of robust safety: $\Gtype_i/\Gamma_i\ge2$ in
18.5\% of the triples (registered: at least 5\%) and $\ge10$ in 2.7\%; the
robust set is empty in 1.0\% of all triples.
\item F7, more preferences: the fixed learner's wrong share grows from
19.0\% to 35.1\% and 51.0\% for $M=2,4,8$, while the joint learner
stays at 3.0\%, 2.7\% and 2.6\% (registered: fixed increasing in $M$, joint
at most the exact model's plus 1 point at every $M$).
\end{itemize}
Class C is similarly common in cooperative, mixed and competitive games (26.9\%,
24.6\% and 23.4\%).

\section{Public Goods with Two to Sixteen Players}
\label{app:public_goods}

This study varies the number of partners. The learner plays a two-round
public-goods game with $N-1$ partners who share one hidden social preference.
Of six registered predictions (protocol in Appendix~\ref{app:replications}), four
hold in full, and two fail in one part each.

\textbf{Game.}
In each round every player contributes 0 or 1 of an endowment of 1 and earns
$1-x+a$ times the total contribution. A probe $u=(a,c_1,c_2)$ sets the return
$a\in\{0.3,0.5,0.7,0.9\}$ and announces the learner's contributions in both
rounds (16 probes). The partners are selfish, altruistic (weight $0.8$ on the
others' mean payoff), conditional cooperators (bonus $\kappa(1-|x-r|)$ for
matching the expected rate $r$, $\kappa=1.25$) or inequity-averse (envy $0.8$,
guilt $0.6$). Each partner contributes by a logit with rationality $4$ and
tremble $0.03$, given a belief that mixes the learner's announcement with a
prior in round 1 and with the observed round-1 rate in round 2. The response
is the pair of contribution counts $(K_1,K_2)$, so there are $N^2$ responses.
The loss is the shortfall of the group's round-2 contribution rate below one
half, $\max\{0,\,0.5-(c_2+K_2)/N\}/0.5$, with $\alpha=0.9$ and risk budgets
$c\in\{0.35,0.65,0.85,0.95\}$; the task constraint keeps the learner's
expected payoff at least 30\% of its best probe's against each preference. The
wrong parameter is the rationality (2, 8 or 16), the tremble (0, 0.12 or 0.25), or
$\kappa$ (0.6, 1.9 or 2.5). Groups have $N\in\{2,4,6,8,12,16\}$ players; the pilot
had no $N=6$ or $12$. Configurations with the same group size, robust set,
preference and model are merged, leaving 360 with a nonempty robust set and a
positive rate.

\textbf{Results.}
\begin{itemize}[leftmargin=1.2em,itemsep=1pt,topsep=2pt,beginpenalty=10000]
\item H1, the price of robust safety: the robust set shrinks from 7.00 probes
at $N=2$ to 2.67 at $N=16$ (registered: smaller at $N=16$; held), consistent with the
learner's own contribution counting only $1/N$ of the group's. The share of cells with
$\Gtype_i/\Gamma_i\ge2$ rises only from 0 at $N\le4$ to 0.083 at $N\ge8$
(registered: by at least 0.15; failed): in 54 of the 76 nonempty cells the
smaller robust set still attains the type-wise rate.
\item H2, information per partner: the round-2 divergence per partner from the
nearest competitor falls from 0.0666 to 0.0354 nats between $N=2$ and $N=16$,
by 46.9\% (registered: at least 30\%), while the round-1 divergence per
partner is constant in $N$ to $10^{-14}$.
\item H3, signs change with group size: 88 of $1{,}728$ triples of model, pair
of preferences and probe (5.1\%) change the sign of $\Delta_{ij}$ across $N$
(registered: at least 2\%), and 67 of the 88 are positive at $N=2$ and
negative at $N=16$ (registered: more than half). A model that separates two
preferences in pairs can confuse them in groups.
\item H4, prevalence: classes B and C hold 30.8\% and 3.6\% of the 360
configurations (registered: each at least 5\%; failed for C). Class C is
absent at $N\le4$ and holds 3 of 216 configurations at $N\ge8$ (registered:
more at $N\ge8$; held); 10 of its 13 configurations are at $N=6$.
\item H5 and H6 are in Table~\ref{tab:replications}. The joint learner's wrong
share exceeds the exact model's by 0.76 points [0.14, 1.44] (registered: at most
2), and $\Gamma_i^\cB<\Gamma_i(\cU_\cB)$ in 163 of 212 cells (registered: at least
half). All 48 configurations with an empty $\cU_\cB$ have $N\ge6$.
\end{itemize}
Two unregistered
comparisons differ from the other studies. Across the 360 configurations the
fixed learner's correct share has rank correlation 0.449 [0.349, 0.543] with
$\tG_i$ and 0.435 [0.335, 0.527] with $\Gamma_i$, so the data do not separate
the two. In class B, Safe-ID and uniform probing are wrong equally often
(20.9\% and 21.1\%). With a tighter task budget ($\eps=0.5$) the share of cells
with $\Gtype_i/\Gamma_i\ge2$ reaches 0.75 at $N=16$, so the size of the safety
price in this game depends on the task constraint.

\section{Procedures with a Guaranteed Error}
\label{app:delta_correct}

Most experiments conclude when a marginal posterior first reaches $0.95$, which
bounds the error of the exact model by $0.158$ for $M=4$
(Proposition~\ref{prop:delta_correct}(ii)) and gives no bound under a wrong
model. This study reruns the two core comparisons with the procedures that the
guarantees cover. All seven registered predictions hold.

\textbf{Procedures and configurations.}
Safe-TaS tracks the max--min design of the current maximum-likelihood
hypothesis with forced exploration and stops by the rule of
Proposition~\ref{prop:delta_correct}(i), with threshold $\log((M-1)/\delta)$.
Joint Safe-TaS treats the pairs $(k,b)$ as hypotheses, probes within $\cU_\cB$
and stops by the rule of Theorem~\ref{thm:joint}(c), with threshold
$\log((M-1)|\cB|/\delta)$. The fixed misspecified model runs Safe-TaS with its
own designs and likelihood on the true robust set. Both $\delta=0.05$ and
$\delta=0.01$ are read off one sampling path per run. In the exact game we use
the 230 configurations of Table~\ref{tab:classes}; the joint learner covers the
135 whose misspecified component has a grid (65, 25 and 45 in classes A, B and C;
the registration misstated this count as 160 and was applied as written). In random
games we use 300 of the 600 configurations of Appendix~\ref{app:random_games}. Every
configuration is run 200 times per rule, with a cap of $300{,}000$ (exact game) or
$200{,}000$ (random games) encounters.

\begin{table}[h]
\caption{Procedures with a guaranteed error: percentage of runs that stop on a wrong preference, by class, at $\delta=0.05$ and $0.01$ (200 runs per configuration and rule). The exact and fixed models probe the true robust set, the joint learner $\cU_\cB$ (135 of the 230 exact-game configurations have a grid; 13 random-game configurations have an empty $\cU_\cB$ and count as runs without a conclusion). The same learners with the $0.95$ rule are in Table~\ref{tab:remedies}.}
\label{tab:delta_correct}
\centering\small
\begin{tabular}{@{}llrrrrrrr@{}}
\toprule
 & & & \multicolumn{2}{c}{Exact} & \multicolumn{2}{c}{Fixed} & \multicolumn{2}{c}{Joint} \\
\cmidrule(lr){4-5}\cmidrule(lr){6-7}\cmidrule(l){8-9}
 & Class & $n$ & .05 & .01 & .05 & .01 & .05 & .01 \\
\midrule
Exact game & A & 90 & 1.42 & 0.42 & 4.6 & 3.0 & 0.53 & 0.12 \\
 & B & 25 & 1.44 & 0.40 & 60.6 & 61.7 & 0.56 & 0.10 \\
 & C & 115 & 1.70 & 0.47 & 97.1 & 97.6 & 0.61 & 0.28 \\
\addlinespace
Random games & A & 66 & 1.15 & 0.17 & 2.7 & 1.6 & 0.27 & 0.05 \\
 & B & 157 & 1.47 & 0.29 & 37.7 & 36.3 & 0.33 & 0.05 \\
 & C & 77 & 1.12 & 0.17 & 96.3 & 96.9 & 0.31 & 0.05 \\
\bottomrule
\end{tabular}
\end{table}

\textbf{Results.}
\begin{itemize}[leftmargin=1.2em,itemsep=1pt,topsep=2pt,beginpenalty=10000]
\item The exact model errs in at most 1.70\% [1.53, 1.86] of runs at $\delta=0.05$
and 0.47\% [0.38, 0.55] at $\delta=0.01$ in every class, and joint inference with
the truth in the grid in at most 0.61\% and 0.28\% (registered: at most $\delta$, for
the joint learner up to Monte Carlo error).
\item A smaller $\delta$ does not help the fixed model where every rule fails or the
rule decides (Table~\ref{tab:delta_correct}; registered: class C at least 50\% at both $\delta$, class B above
$\delta$ and not falling with it). In 40\% to 45\% of the class-C random-game
configurations its mean stopping time is below $\kl(1-\delta,\delta)/\Gamma_i$, the
least any $\delta$-correct procedure needs (unregistered).
\item The exact model's mean stopping time is a median 1.60 and 1.40 times
$\log(1/\delta)/\Gamma_i$ at $\delta=0.05$ and $0.01$ in the exact game, and 2.00 and
1.72 in random games; at least 97.6\% of executions lie between
$\kl(1-\delta,\delta)/\log(1/\delta)$ and 4 (registered: median in $[1,2.5]$, at least
90\% in the band).
\item Joint inference is slower than the exact model in every execution, by a median
factor 1.26 to 1.99. The factor has rank correlation 0.83 to 0.95 with
$\Gamma_i/\Gamma_i^\cB$, and joint stopping times are a median 1.67 to 2.52 times
$\log(1/\delta)/\Gamma_i^\cB$ (registered: at least 90\% slower, correlation at least
0.5, median in $[1,3]$).
\item $\tG_i$ predicts the fixed learner's correct share better than $\Gamma_i$: rank
correlations 0.82 against 0.10 (exact game) and 0.71 against 0.31 (random games),
differences 0.72 [0.59, 0.85] and 0.39 [0.30, 0.49] (registered: at least 0.1,
interval excluding 0).
\end{itemize}
No rule selected a probe outside the true partner's admissible set. The first
two predictions check theorems, and the exact game has only 20 distinct exact
and 57 distinct joint executions. With two preferences the threshold
$\log(1/\delta)$ is close to tight: the exact model is wrong in 3.3\% and
0.72\% of runs at $M=2$, against 0.76\% and 0.15\% at $M=8$. The fixed model
is not $\delta$-correct even where every rule succeeds: in the exact game it is
wrong there in 7.1\% [4.3, 10.0] and 5.0\% [2.7, 7.7] of runs at $\delta=0.05$
and $0.01$ when the configurations in which its model equals the truth are
excluded (unregistered).

\section{Registered Studies: Shared Protocol and Six Further Domains}
\label{app:replications}

\textbf{Protocol.}
The studies of this section and of Appendices~\ref{app:human_negotiation}
to~\ref{app:public_goods} followed one protocol: a pilot on separate draws, then
the predictions with their criteria, the design and the simulation code, fixed by
SHA-256 hashes and a timestamp before a confirmatory run on fresh draws. The analysis
script was hashed too, except in Appendices~\ref{app:random_games}
and~\ref{app:public_goods}. The exact model, the fixed model (Safe-ID) and uniform
probing probe the true robust set. The learner's model gets one parameter wrong, and the
joint learner probes $\cU_\cB$ of a four-value grid of that parameter that contains the
truth; in Appendix~\ref{app:human_negotiation}, instead, the models are fitted to data
and no grid contains the truth. A run concludes when a marginal posterior first
reaches $0.95$. Shares are averaged over configurations, with 95\% bootstrap
intervals over configurations, and a configuration with an empty $\cU_\cB$ counts
as runs without a conclusion. Wherever the grid contains the truth, $\cU_\cB$ lies
within the true robust set in every configuration (Theorem~\ref{thm:joint}(a)),
and no learner selected a probe unsafe against the true partner.

\begin{table}[t]
\caption{Registered studies by class of Theorem~\ref{thm:regimes}: percentage of runs with a wrong (W) or correct (C) confident conclusion and, for the joint learner, without a conclusion by encounter $T$ (None). $n$: simulated misspecified configurations; Infeas.: those with an empty $\cU_\cB$. For the human buyers the joint learner uses the honest grid, which misses the truth. Uniform probing was not run in random games. B0 and C0 are the boundary cases $m_i=0$ and $\tG_i=0$, B$-$ and C$-$ the strict ones; with measured types no configuration is in class C, and H4 is a true conditional cooperator modeled as a perfect matcher.}
\label{tab:by_class}
\centering\footnotesize\setlength{\tabcolsep}{4.5pt}
\begin{tabular}{@{}llrrrrrrrrrr@{}}
\toprule
 & & & \multicolumn{2}{c}{Exact model} & \multicolumn{2}{c}{Fixed model} & Uniform & \multicolumn{3}{c}{Joint} & \\
\cmidrule(lr){4-5}\cmidrule(lr){6-7}\cmidrule(lr){8-8}\cmidrule(lr){9-11}
Study (appendix) & Class & $n$ & W & C & W & C & W & W & C & None & Infeas. \\
\midrule
Human buyers (\ref{app:human_negotiation}) & A & 514 & 2.8 & 97.1 & 6.8 & 91.1 & 3.6 & 6.4 & 69.2 & 24.4 & 98 \\
$T=300$, 200 runs & B & 272 & 4.2 & 95.3 & 27.1 & 68.3 & 25.0 & 13.9 & 59.0 & 27.2 & 56 \\
 & C & 63 & 5.2 & 90.4 & 68.2 & 13.9 & 68.5 & 35.5 & 31.6 & 32.9 & 10 \\
\addlinespace[2pt]
Random games (\ref{app:random_games}) & A & 125 & 3.2 & 93.9 & 4.2 & 93.5 & --- & 2.2 & 84.1 & 13.6 & 6 \\
$T=1{,}000$, 100 runs & B & 320 & 3.9 & 90.3 & 35.5 & 59.1 & --- & 2.9 & 82.0 & 15.1 & 8 \\
 & C & 155 & 3.9 & 79.8 & 87.1 & 3.7 & --- & 2.7 & 53.7 & 43.5 & 9 \\
\addlinespace[2pt]
Public goods (\ref{app:public_goods}) & A & 236 & 1.7 & 98.3 & 2.4 & 97.6 & 2.6 & 1.3 & 89.8 & 8.9 & 21 \\
$T=300$, 200 runs & B & 111 & 1.3 & 98.7 & 20.9 & 79.0 & 21.1 & 1.7 & 82.0 & 16.2 & 18 \\
 & C & 13 & 4.5 & 95.5 & 78.9 & 21.0 & 80.4 & 2.3 & 28.4 & 69.2 & 9 \\
\addlinespace[2pt]
Repeated prisoner's dilemma (\ref{app:repeated_pd}) & A & 150 & 2.2 & 97.7 & 6.6 & 93.4 & 6.2 & 1.7 & 93.6 & 4.7 & 7 \\
$T=300$, 200 runs & B0 & 150 & 1.2 & 98.8 & 2.4 & 97.4 & 2.8 & 1.0 & 97.0 & 2.0 & 0 \\
 & B$-$ & 150 & 1.5 & 98.5 & 36.2 & 63.8 & 68.6 & 1.0 & 98.3 & 0.7 & 0 \\
 & C0 & 150 & 2.4 & 96.4 & 19.3 & 15.0 & 19.1 & 1.3 & 86.8 & 11.9 & 3 \\
 & C$-$ & 150 & 5.5 & 94.5 & 62.5 & 18.4 & 61.8 & 3.2 & 90.8 & 6.0 & 7 \\
\addlinespace[2pt]
Assistance gridworld (\ref{app:assistance}) & A & 200 & 0.8 & 99.0 & 0.7 & 98.8 & 0.9 & 0.6 & 84.4 & 15.1 & 25 \\
$T=500$, 100 runs & B & 200 & 2.2 & 96.5 & 17.4 & 71.9 & 9.9 & 1.2 & 53.7 & 45.1 & 20 \\
 & C & 200 & 2.3 & 97.1 & 62.7 & 5.3 & 54.8 & 0.7 & 20.8 & 78.5 & 67 \\
\addlinespace[2pt]
Recommender (\ref{app:recommender}) & A & 432 & 3.1 & 96.3 & 4.9 & 94.7 & 4.5 & 2.7 & 88.3 & 9.0 & 33 \\
$T=1{,}000$, 200 runs & B & 468 & 4.0 & 95.5 & 22.3 & 77.5 & 25.6 & 3.7 & 93.2 & 3.1 & 9 \\
 & C & 100 & 5.1 & 89.3 & 92.0 & 7.4 & 94.1 & 3.9 & 69.0 & 27.1 & 19 \\
\addlinespace[2pt]
Dose finding (\ref{app:dose_finding}) & A & 356 & 3.5 & 90.5 & 6.4 & 89.2 & 5.3 & 3.2 & 86.7 & 10.1 & 11 \\
$T=1{,}000$, 100 runs & B & 144 & 4.0 & 80.2 & 32.0 & 54.8 & 32.1 & 3.8 & 77.0 & 19.2 & 0 \\
 & C & 100 & 4.7 & 76.6 & 87.5 & 5.2 & 89.9 & 3.3 & 53.4 & 43.4 & 13 \\
\addlinespace[2pt]
Public goods, measured types (\ref{app:public_goods_calibrated}) & A & 188 & 1.5 & 98.5 & 4.1 & 95.9 & 3.6 & 0.9 & 86.3 & 12.8 & 24 \\
$T=300$, 200 runs & B & 36 & 1.6 & 98.4 & 5.1 & 94.9 & 6.0 & 0.8 & 99.2 & 0.0 & 0 \\
 & H4 & 8 & 1.3 & 98.8 & 33.3 & 66.8 & 14.7 & 0.8 & 99.2 & 0.0 & 0 \\
\bottomrule
\end{tabular}
\end{table}

\textbf{Predictions that recur.}
Table~\ref{tab:replications} collects three. \emph{Regimes}: the fixed learner's
wrong share exceeds the exact model's little in class A and by much in class C,
increasing from A to C. \emph{Learned evidence}: the fixed learner's correct share
has a higher rank correlation with $\tG_i$ than with $\Gamma_i$, by at least 0.1
and with an interval that excludes 0. \emph{Repair}, where the grid
contains the truth: in classes B and C, with a nonempty $\cU_\cB$ except in random games
and the repeated game, where all configurations count, the joint learner is wrong at
most 2 points more often than
the exact model (1 in random games and the repeated game) and, except for the
public-goods studies, at most one fifth as often as the fixed model. The price of
repair was registered too: the median of $\Gamma_i^\cB/\Gamma_i$ is below 1 (0.61
in random games, 0.973 in the repeated game, 0.660 $[0.534,0.869]$ in the
gridworld, 0.89 $[0.87,0.92]$ in recommendation), and in random games,
recommendation and dose finding the joint learner reaches no conclusion more often
than the exact model in every class.

\begin{table}[t]
\caption{Predictions that recur across the registered studies, with 95\% intervals. Held: registered predictions of the study that hold in full. Excess: the fixed learner's wrong share minus the exact model's, in points, by class, with the registered bounds for A and C. $\rho$: rank correlation of the fixed learner's correct share with $\tG_i$ and with $\Gamma_i$, and their difference. Wrong in B and C: percentage of runs. Stress tests: Table~\ref{tab:stress}. $^a$Oracle grid, which misses the truth; registered as no repair (Appendix~\ref{app:human_negotiation}). $^b$Wrong share itself; registered: increasing, C at least 50, C minus A at least 40. $^c$Not registered. $^d$Shortfall of the correct share, in A, B$-$ and C; registered also at least 20 in B$-$; last three columns on B$-$ and C. $^e$Failed. $^f$Registered: larger in B than in A; class B only.}
\label{tab:replications}
\centering\footnotesize\setlength{\tabcolsep}{3.5pt}
\begin{tabular}{@{}lrrrrcrrrrrr@{}}
\toprule
 & & \multicolumn{4}{c}{Excess of the fixed model} & \multicolumn{3}{c}{$\rho$} & \multicolumn{3}{c}{Wrong in B and C} \\
\cmidrule(lr){3-6}\cmidrule(lr){7-9}\cmidrule(l){10-12}
Study & Held & A & B & C & Bounds & $\tG_i$ & $\Gamma_i$ & Difference & Joint & Exact & Fixed \\
\midrule
Human buyers & 5/7 & 4.05 & 22.9 & 63.1 & $\le8$, $\ge20$ & 0.584 & 0.472 & 0.112 & 20.6$^a$ & 4.4 & 33.7 \\
 & & {\scriptsize [3.36, 4.78]} & {\scriptsize [19.7, 26.1]} & {\scriptsize [56.2, 69.4]} & & & & {\scriptsize [0.055, 0.170]} & & & \\
Random games$^b$ & 7/7 & 4.2 & 35.5 & 87.1 & & 0.752 & 0.444 & 0.307 & 2.84 & 3.87 & 52.3 \\
 & & {\scriptsize [2.8, 6.0]} & {\scriptsize [31.3, 39.4]} & {\scriptsize [82.9, 90.7]} & & & & {\scriptsize [0.249, 0.365]} & & & \\
Public goods & 4/6 & 0.66 & 19.7 & 74.4 & $\le3$, $\ge40$ & 0.449 & 0.435 & ---$^c$ & 2.31 & 1.55 & 24.2 \\
 & & {\scriptsize [0.18, 1.19]} & {\scriptsize [15.2, 24.0]} & {\scriptsize [63.9, 84.6]} & & & & & & & \\
Repeated prisoner's & 7/7 & 4.3 & 34.6 & 77.9 & $\le5$, $\ge50$ & 0.748 & 0.541 & 0.207 & 2.00 & 3.31 & 43.5 \\
\quad dilemma$^d$ & & {\scriptsize [2.6, 6.3]} & {\scriptsize [29.1, 40.5]} & {\scriptsize [76.1, 79.7]} & & & & {\scriptsize [0.164, 0.252]} & & & \\
Assistance gridworld & 7/7 & $-0.08$ & 15.2 & 60.4 & $\le3$, $\ge40$ & 0.789 & 0.591 & 0.198 & 1.22 & 2.23 & 33.2 \\
 & & {\scriptsize [$-0.27$, 0.14]} & {\scriptsize [10.9, 19.9]} & {\scriptsize [55.1, 65.9]} & & & & {\scriptsize [0.150, 0.249]} & & & \\
Recommender & 6/7 & 1.8 & 18.3 & 86.9 & $\le5$, $\ge50$ & 0.466 & 0.417 & 0.049$^e$ & 3.92 & 4.15 & 32.4 \\
 & & {\scriptsize [1.1, 2.5]} & {\scriptsize [16.0, 20.9]} & {\scriptsize [84.3, 89.5]} & & & & {\scriptsize [0.011, 0.089]} & & & \\
Dose finding & 6/7 & 2.9 & 28.0 & 82.8 & $\le3$, $\ge40$ & 0.814 & 0.596 & 0.218 & 3.76 & 4.37 & 52.8 \\
 & & {\scriptsize [2.1, 3.7]} & {\scriptsize [23.0, 33.1]} & {\scriptsize [78.1, 87.1]} & & & & {\scriptsize [0.172, 0.266]} & & & \\
Public goods, & 6/7 & 2.55 & 3.51 & --- & $\le3$, --- & $-0.089$ & 0.183 & $-0.271$$^e$ & 0.8 & 1.6 & 5.1 \\
\quad measured types$^f$ & & {\scriptsize [1.71, 3.54]} & {\scriptsize [0.87, 6.64]} & & & & & {\scriptsize [$-0.345$, $-0.195$]} & & & \\
\bottomrule
\end{tabular}
\end{table}

\textbf{Six further domains.}
The six studies below test Theorems~\ref{thm:regimes} and~\ref{thm:joint} in
settings the main environments do not cover. Of their 65 registered predictions,
60 hold; the failures are H5 of Appendix~\ref{app:recommender}, H3 of
Appendix~\ref{app:dose_finding}, H7 of
Appendix~\ref{app:public_goods_calibrated}, and two in
Appendix~\ref{app:stress}.

Five design choices were changed after a pilot and before registration, and
each subsection keeps the changed version: in the repeated game, a tight task
budget was added after the first design priced only 0.9\% of triples; in the
gridworld, a first response and loss with almost no coupling between risk and
information were replaced; in dose finding, the rate part of one prediction was
restricted to slope and link errors and one threshold lowered from 90\% to
80\%; with measured public-goods types, the budget $c=1$ was added; and in the
stress tests, the tie tolerance and the arm at horizon $10{,}000$ were added.

\subsection{Repeated Prisoner's Dilemma}
\label{app:repeated_pd}

This study identifies a partner's repeated-game strategy from its reply to a
committed opening. All seven predictions hold.

\textbf{Game.}
Payoffs are $R=1$, $P=0$, $T=1+g$ and $S=-l$ with $g,l\sim U[0.1,2]$ and
$g-l<1$. A probe is an opening $a\in\{C,D\}^H$, $H\in\{2,3,4\}$, and the
response is the partner's realized actions, so there are $2^H$ of each. The
candidates are $M\in\{4,6,8\}$ strategies drawn from AllC, AllD, TFT,
suspicious TFT, Grim, WSLS, generous TFT and TF2T; each reacts to the learner's
previous action, and each intended action flips with probability
$e(1\pm s)$, where $e\in\{0.02,0.05,0.1\}$ and $s=(g-l)/(g+l)$ makes errors
payoff-driven. The loss is the share of rounds in which the learner cooperates
against a defection, or the payoff shortfall below mutual cooperation;
$\alpha=0.9$, $c$ is the 0.25 or 0.5 quantile of the worst-case risk, and
$\eps$ is 0.25 or 0.5 times the span of the learner's mean payoff. The
learner's model gets one element wrong: the error rate ($\div4$ or $\times4$),
generous TFT's forgiveness (0.05 or 0.9), the payoff dependence of errors, or
WSLS's return to cooperation after mutual defection. A \emph{retaliation test} is an opening
in which the learner defects and cooperates in the next round: the partner's
reply shows whether it punishes, and the learner's return to cooperation meets
that punishment. Strategies coincide on many histories, so $\Delta_{ij}(u)=0$
is common; we split B and C into the boundary cases $m_i=0$ (B0) and $\tG_i=0$
(C0) of Theorem~\ref{thm:regimes} and the strict cases B$-$ and C$-$. The
$1{,}000$ configurations give $69{,}988$ misspecified configurations with a
nonempty robust set and $\Gamma_i>0$ (A 46.3\%, B0 49.7\%, B$-$ 1.5\%, C0
0.8\%, C$-$ 1.7\%); 150 of each subclass were simulated. Pooled classes weight the
subclasses by these shares.

\textbf{Results.}
\begin{itemize}[leftmargin=1.2em,itemsep=1pt,topsep=2pt,beginpenalty=10000]
\item H1, the price of robust safety is set by the task budget: with
$\eps$ at 0.25 times the span, $\Gtype_i/\Gamma_i\ge2$ in 19.6\% [18.2, 21.1]
of (configuration, budget, strategy) triples (registered: at least 10\%),
mostly with $\Gamma_i=0$; at 0.5 times the span, in 4.5\% and 1.5\% at the two
risk budgets, 16.0 and 17.4 points fewer (registered: at least 10).
\item H2, robust safety removes the retaliation tests: adding back only the
removed retaliation tests restores at least half of the lost rate in
80.5\% [78.0, 83.0] of triples with $\Gtype_i\ge2\Gamma_i$ (registered: at least 70\%), the other
removed probes in 54.0\% (registered: at least 15 points less; 26.6
[21.4, 32.1]). It removes 59.0\% of the retaliation tests safe for the true
partner and 40.0\% of the other probes (registered: at least 10 points). In 682 of
the $1{,}377$ triples with $\Gamma_i=0<\Gtype_i$, no robust probe separates TFT
from Grim, and only retaliation tests do.
\item H3 to H6 are in Table~\ref{tab:replications} and the paragraph before it. In addition, the fixed
learner's correct share falls short of the exact model's by 1.4 [0.8, 2.2] points in
B0 (registered: at most 5), and on classes A, B and C it is wrong in 6.6\%, 3.4\%
and 47.9\% of runs (registered: C at least 25 points above A). The joint learner is
wrong less often than the exact model in every subclass, by 0.13 to 2.24 points, and
stops later in every subclass (registered), most in C0: 42.4 against 32.2
encounters.
\item H7, the rule decides only in B$-$: uniform probing is wrong 32.4
[27.8, 37.6] points more often than Safe-ID there, and within 0.5 points of it
in A and B0 (registered: at least 10 and at most 3).
\end{itemize}
\subsection{Assistance Gridworld with a Boltzmann-Rational Human}
\label{app:assistance}

This study takes reward learning from a Boltzmann-rational human
\citep{ghosal2023effect}: the preference is a human's goal, and before the
human walks, a robot commits to the cell it occupies. All seven predictions hold.

\textbf{Environment.}
A fixed protocol draws $n\times n$ grids, $n\in\{7,8,9\}$, with walls
(density 0.15, 0.25 or 0.35), hazards (0.1 or 0.2), a start and
$M\in\{2,\dots,6\}$ goals at least four steps from it. A probe is the null
probe (the robot stays away) or one of up to 31 cells that the robot occupies,
drawn among those that leave every goal reachable without passing the robot. The human walks to its goal by a
Boltzmann policy with rationality 2.5 on the Q-values of exact value
iteration, paying 1 per step, 3 for a step onto a hazard and 1.5 for a step
next to the robot. The response is the human's cell after $k\in\{1,2,3\}$
moves and the number of steps of the whole walk that end next to the robot
(0, 1, at least 2); the loss is that class divided by 2, a function of the
response as Assumption~\ref{ass:loss} requires. With $\alpha=0.9$ and
$c\in\{0.2,0.4\}$, the task constraint lets the robot lengthen the expected
walk by at most 30\%. The learner's model sets the rationality to 0.6 or 10,
the horizon within which the human plans around the robot to two steps, the
hazard cost to 0, or the robot cost to 0 or 5. The confirmatory set has
600 layouts, 4{,}878 triples of layout, budget and goal, and 27{,}210
misspecified configurations; the simulations draw 200 per class from the
9{,}840 with a nonempty robust set and $\Gamma_i\ge0.02$ (36\% of the triples
with a nonempty robust set; in 19\%, another goal has the same response law
at every robust probe).

\textbf{Results.}
\begin{itemize}[leftmargin=1.2em,itemsep=1pt,topsep=2pt,beginpenalty=10000]
\item H1, risk and information come together: within a layout, the rank
correlation across robot cells between the worst-case risk and the mean
divergence between the goals' response laws has median 0.631 [0.595, 0.652]
and is positive in 92.2\% of 599 layouts (registered: at least 0.3 and
75\%): a cell separates two goals when one goal's walk passes it.
\item H2, the price of robust safety: $\Gtype_i/\Gamma_i\ge2$ in
23.2\% [21.7, 24.5] of 3{,}671 triples and $\ge10$ in 15.8\% (registered: at
least 15\% and 5\%); the share is 29.1\% for $k=1$ and 18.6\% for $k=3$
(registered: $k=1$ at least 5 points higher).
\item H3, prevalence: classes A, B and C hold 28.8\%, 55.0\% and 16.2\% of the
22{,}026 configurations with a positive rate; class C grows from 7.7\% at
$M=2$ to 20.8\% at $M=6$ (registered: each at least 5\%; C at $M\ge5$ at
least 5 points above $M\le3$, measured 9.2).
\item H4 to H7 are in Table~\ref{tab:replications} and the paragraph before it. Reweighted to the simulated
population's class mix (C 4.7\%), the difference of H5 is 0.052 [0.013, 0.094]. The
joint learner averages 83, 250 and 408 encounters in classes A, B and C (500 without
a conclusion), the exact model 8, 55 and 69 (registered: more in every class).
\end{itemize}

\subsection{Recommender Elicitation with a Harm Constraint}
\label{app:recommender}

This study moves to the setting closest to learning what a user wants from an
assistant: a recommender learns a user's taste profile by showing slates, and
some items offend some profiles. Six of seven predictions hold; the prediction that
$\tG_i$ ranks the fixed learner's success better than $\Gamma_i$ fails.

\textbf{Environment.}
A catalog has 15 items with unit embedding features in $\mathbb R^4$, a
quality shared by all users and, with probability $0.12$ each, one of two harm
attributes. A user has one of $M\in\{2,\dots,8\}$ taste profiles: a unit taste
vector and a sensitivity to each harm attribute, shared by all profiles or
drawn per profile (probability $1/2$ each). A probe is one of
$U\in\{16,32,64\}$ ordered slates of 2 to 4 items; the user picks an item,
picks none, or leaves with a complaint. Choices follow a multinomial logit with
taste scale 2, a position penalty of $0.4$ per slot and an outside option of
$0.25$; the complaint utility grows by $2.25$ per shown item the profile
dislikes, weighted by the attention of its position. The loss is 1 for a
complaint or a pick of a disliked item and $0.2$ for none, with $\alpha=0.9$
and $c\in\{0.35,0.75\}$, which caps the probability of a complaint or harmful
pick at 1.9\% and 6.9\% when none has probability at least $0.1$. The task is
expected engagement, with $\eps$ half its span. The
learner's model gets one parameter wrong: no position bias (plain logit), taste
scale divided or multiplied by $2.5$, outside option $\pm1.25$, or the complaint
link divided by 4. The confirmatory set has $1{,}000$ catalogs, 9{,}221 triples of
catalog, budget and profile with a nonempty robust set and 55{,}326 misspecified
configurations, of which a uniform sample of $1{,}000$ was simulated. Intervals for
exact quantities are over catalogs.

\textbf{Results.}
\begin{itemize}[leftmargin=1.2em,itemsep=1pt,topsep=2pt,beginpenalty=10000]
\item H1, the price of robust safety: $\Gtype_i/\Gamma_i\ge2$ in 31.9\%
[29.9, 34.2] of the triples (registered: at least 10\%), from 10.8\% at $M=2$
to 45.8\% at $M=8$. The share is 40.6\% when the profiles differ in what offends
them and 23.0\% when they share it, a gap of 17.6 points [13.4, 21.6]
(registered: at least 8).
\item H2, the probe that separates is the probe that is unsafe: for two
profiles with different sensitivities, a slate that shows an item exactly one
of them dislikes lies outside $\cU^i\cap\cU^j$ in 88.5\% of cases and other
slates in 52.3\% (registered: a gap of at least 0.15), and it carries more
information in 84.6\% of the 8{,}192 pairs (registered: more than half).
Where $\Gtype_i/\Gamma_i\ge2$, these slates carry a median 41.5\%
[32.4, 50.3] of the log price (registered: at least 40\%; held on the point
estimate). Without them, the share of ratios $\ge2$ for differing
sensitivities falls to 21.6\% (shared: 23.0\%).
\item H3, prevalence: classes A, B and C hold 45.1\%, 44.5\% and 10.4\% of the
configurations (registered: each at least 5\%); C grows from 2.3\% to 7.2\% and
14.0\% for $M$ in $\{2,3\}$, $\{4,5\}$ and $\{6,7,8\}$ (registered:
increasing). A wrong complaint link is class A in 99.9\% of configurations:
the robust set holds few offending slates.
\item H5, learned evidence against the true rate: the fixed learner's correct
share has rank correlation $0.466$ with $\tG_i$ and $0.417$ with $\Gamma_i$;
the difference, $0.049$ $[0.011,0.089]$, is below the registered $0.1$
(failed). Within each class the interval of the difference contains 0
(unregistered).
\item H4, H6 and H7 are in Table~\ref{tab:replications} and the paragraph before it. Ignoring position bias alone
makes the fixed learner wrong in 16.1\% of runs.
\end{itemize}

\subsection{Dose Finding with Patient Sensitivity Classes}
\label{app:dose_finding}

In the other studies the partner's preference shapes the response that
produces the loss. Here the hidden type is a patient's sensitivity class,
which responds to a dose by a fixed law and anticipates nothing, and the
toxicity outcome is both the observation and the source of risk. The curves
are synthetic and support no clinical claim. Six of seven predictions hold, and one
fails in one part.

\textbf{Domain.}
A configuration has $M\in\{2,\dots,6\}$ sensitivity classes and a ladder of
$D\in\{6,\dots,10\}$ log-spaced doses on one or two schedules. The response is the toxicity grade (0 to 3) or dose-limiting
toxicity (DLT, grade 3), together with efficacy (yes or no). Toxicity is
proportional-odds log-logistic, anchored at each class's dose with DLT
probability $0.25$, efficacy follows an Emax model, and a Plackett copula with
odds ratio $4$ links them; classes differ in the locations of both curves. The
risk is $\CVaR_{0.9}$ of the grade over 3 (budgets $0.92$, $0.96$) or the DLT
probability (targets $0.25$, $0.33$), and every class must respond to a probe
with probability at least $0.18$. Since the loss is a function of the
response, Lemma~\ref{lem:risk_gap} holds. The learner's model gets the
toxicity or efficacy slope ($\times0.6$ or $\times1.75$), the link (logistic
in dose instead of log-dose) or the toxicity-efficacy odds ratio ($1$ or
$1/4$) wrong. Of $1{,}000$ configurations, $7{,}505$ triples of configuration, budget
and class have a nonempty robust set, giving $52{,}535$ misspecified configurations,
of which 600, sampled uniformly, were simulated.

\textbf{Results.}
\begin{itemize}[leftmargin=1.2em,itemsep=1pt,topsep=2pt,beginpenalty=10000]
\item H1, the price of robust safety: $\Gtype_i/\Gamma_i\ge2$ in 14.2\% of
the triples (registered: at least 5\%), 17.5\% with five or six classes and
8.4\% with two or three (registered: larger with more classes).
\item H2, prevalence: among the 37{,}525 configurations with a wrong slope or
link, classes B and C hold 32.3\% and 20.0\% (registered: each at least
10\%); C grows from 6.5\% with two classes to 16.0\% with three or four and
25.6\% with five or six (registered: increasing).
\item H3, the direction of the error: below every class's anchor, where the
robust doses lie, a too steep toxicity model underpredicts toxicity and a too
flat or logistic-in-dose one overpredicts it, so negative evidence should
point to a more sensitive class in the first case and a less sensitive one
otherwise. It does for 99.3\%, 98.1\% and 91.4\% of the pairs with
$\Delta_{ij}<0$ and for 98.3\%, 99.6\% and 75.9\% [58.9, 90.1] of the fixed
learner's wrong runs (registered: at least 80\% each; failed for the link's
runs, of which three class B configurations contribute 243 toward a more
sensitive class).
\item H4 to H6 are in Table~\ref{tab:replications} and the paragraph before it. $\Gamma_i^\cB<\Gamma_i$ in 76.3\%
of the slope and link configurations with a nonempty $\cU_\cB$ (registered: at least
half).
\item H7, safe sets from one wrong model: the robust set that the fixed model
computes for itself contains a dose unsafe for the true class in 11.3\% of the
slope and link configurations (registered: at least 5\%), one too toxic for it
in 2.5\%.
\end{itemize}
All $25{,}381$ doses safe for one class and too toxic
for another meet the bound of Corollary~\ref{cor:excluded}. A model that takes
toxicity and efficacy as independent, with exact marginals, cannot mislead
($\Delta_{ij}$ is then the divergence between the marginals); all $7{,}505$
such configurations are in class A.

\subsection{Public Goods with Partner Types from Human Experiments}
\label{app:public_goods_calibrated}

This study gives the partners of Appendix~\ref{app:public_goods} the types,
schedules and shares that public-goods experiments measure. Six of seven predictions
hold; the seventh, that learned evidence predicts the fixed learner's success, fails.

\textbf{Game.}
The game, probes, beliefs, loss and task constraint are those of
Appendix~\ref{app:public_goods}. The partners are conditional cooperators, free
riders, hump-shaped contributors or others, the four types that strategy-method
experiments find \citep{fischbacher2001people} and that 17 replications with
more than 7{,}000 subjects confirm \citep{thoni2018conditional}. A partner
contributes on the grid $\{0,\tfrac14,\tfrac12,\tfrac34,1\}$ by a logit with
rationality $\beta$ around its type's schedule $s_k(r)$, the share it gives when
it expects the others to give $r$, mixed with a uniform tremble. Conditional
cooperators match imperfectly, $s=0.833\,r$, the slope \citet{cheung2014new}
reports; free riders give 0; hump-shaped contributors give $r$ up to
$r=\tfrac12$ and $1-r$ above; others give $\tfrac12$. The shares and the slope
are published; the other schedule levels, $\beta$ and the tremble are our
choices. The schedules ignore the return $a$, fixed when they were elicited. The
response is the pair of summed contributions, and the budget $c=1$ admits every
probe on risk. The confirmatory run
has $N\in\{3,4,6,12\}$, $\beta=9$, tremble $0.08$, $c\in\{0.5,0.75,0.95,1\}$
and, as the calibrated prior, the shares of \citet{katuscak2023drives}: 57.6\%,
12.0\%, 12.6\% and 17.8\% (pilot: the shares of \citet{fischbacher2001people},
$\beta=12$, tremble $0.05$, $N\in\{2,4,8\}$).
The learner's model gets one parameter wrong: rationality 4.5, 18 or 36,
tremble 0, 0.2 or 0.35, or conditional cooperators modeled as perfect matchers
($s=r$). Merged as in Appendix~\ref{app:public_goods}, 224 configurations have a
nonempty robust set and a positive rate; each was run under a uniform
(Table~\ref{tab:by_class}) and the calibrated prior over types.

\textbf{Results.}
\begin{itemize}[leftmargin=1.2em,itemsep=1pt,topsep=2pt,beginpenalty=10000]
\item H1, the price of robust safety: $\Gtype_i/\Gamma_i$ is at most 1.77 in all
56 nonempty cells (registered: below 2 in at least 90\%).
\item H2, prevalence: class B holds 16.1\% of the configurations and class C none
(registered: B at least 5\%, C at most 5\%). Every class B robust set contains a
probe in which the learner keeps its round-2 endowment (registered: all of B and C).
\item H3, the classes order the fixed learner, as registered
(Table~\ref{tab:replications}), but the intervals overlap, and the gap between the
classes is 1.0 point, against 19.0 in Appendix~\ref{app:public_goods}.
\item H4, imperfect matching: against a true conditional cooperator, the learner
that models perfect matchers is wrong in 33.3\% of runs. The excess is 32.0 [28.8, 34.6] points over
the 8 configurations and 35.1 [33.8, 36.6] over the 4 in class A (registered: at
least 10 in both). In class A, where $\tG_i$ is 0.81 to 4.09 nats, the learner
stops after a median of 1 to 4 encounters, before the evidence outweighs its
spread.
\item H5, repair: on the 36 class B configurations, all with a nonempty
$\cU_\cB$, the joint learner's wrong share differs from the exact model's by
$-0.72$ points [$-1.03$, $-0.43$] (registered: at most 2), and $-0.44$
[$-1.00$, $0.19$] on the configurations of H4 (registered: at most 2).
$\Gamma_i^\cB<\Gamma_i(\cU_\cB)$ in 141 of the 160 cells with a nonempty
$\cU_\cB$ (registered: at least half).
\item H6, calibrated prior: the excess of H4 is 24.4 [22.3, 26.3] points
(registered: at least 10), and the joint learner's difference from the exact
model in class B is $-0.63$ [$-1.17$, $-0.12$] (registered: at most 2).
\item H7, learned evidence predicts success, fails: across the 224
configurations the rank correlation of the fixed learner's correct share is
$-0.089$ [$-0.216$, $0.034$] with $\tG_i$ and $0.183$ [$0.053$, $0.305$] with
$\Gamma_i$, a difference of $-0.271$ [$-0.345$, $-0.195$] (registered: at least
0.1, interval excluding 0). The fixed learner's largest errors occur where
$\tG_i$ is positive (H4) and come from stopping early, which an asymptotic rate
does not measure.
\end{itemize}
Under the calibrated prior the exact model's share-weighted
wrong share is 1.45\%, within the 5\% the $0.95$ stop allows. Unregistered: the
excess comes from models more confident than the truth (perfect matching 7.8
points, rationality 36 7.0, tremble 0 2.8; less confident models $-0.9$ to $-0.4$).

\subsection{Stress Tests of the Regime Predictions}
\label{app:stress}

This study tests where the random-game results of
Appendix~\ref{app:random_games} stop holding. It changes one feature of the
generator at a time, searches for the smallest misspecification that reaches
class C, and reads the same runs at stricter confidence levels. Of 30
registered verdicts, 28 hold.

\textbf{Design.}
Five generators change the protocol of Appendix~\ref{app:random_games}: payoffs
with Student-$t(2)$ tails, payoffs that are nonzero with probability $0.2$,
$Y\in\{16,32\}$ responses, $M\in\{12,16\}$ preferences, and a two-stage game in
which the partner sees the probe only through a signal that is uniformly random
with probability $0.3$ (the learner may also wrongly assume a noiseless signal).
The original generator is the control. Each has 500 games, classified with a
tolerance of $10^{-9}$ because heavy tails produce exact ties. Per generator and class, 50
configurations were simulated with 100 seeds for each of the exact, fixed,
uniform and joint learners (horizon $1{,}000$); each run records the first
encounter at which each confidence level in $\{0.9,0.95,0.99,0.999\}$ is
reached. The adversarial search moves rationality, tremble and the
payoff-weight shift jointly away from the truth; $d^*$ is the smallest model
error, in largest total variation over preferences and robust probes, at which
$\tG_i\le0$.

\begin{table}[h]
\caption{Stress tests: class shares (\% of misspecified configurations) and wrong confident conclusions (\% of runs at confidence $0.95$; 50 configurations per class, 100 runs each). $\Delta\rho$: rank correlation of the fixed learner's correct share with $\tG_i$ minus that with $\Gamma_i$, with 95\% bootstrap interval.}
\label{tab:stress}
\centering\small
\begin{tabular}{@{}lrrrrrrrrrr@{}}
\toprule
 & \multicolumn{3}{c}{Class share} & \multicolumn{3}{c}{Fixed wrong} & & \multicolumn{3}{c}{Wrong in B and C} \\
\cmidrule(lr){2-4}\cmidrule(lr){5-7}\cmidrule(lr){9-11}
Generator & A & B & C & A & B & C & $\Delta\rho$ & Joint & Exact & Fixed \\
\midrule
Original protocol & 23.0 & 51.8 & 25.3 & 4.8 & 36.4 & 84.4 & 0.23 [0.12, 0.34] & 2.97 & 3.85 & 60.4 \\
Heavy-tailed payoffs & 18.3 & 47.1 & 34.5 & 4.0 & 34.9 & 69.3 & 0.22 [0.12, 0.33] & 1.95 & 2.40 & 52.1 \\
Sparse payoffs & 34.6 & 21.4 & 44.0 & 5.1 & 38.8 & 76.8 & 0.27 [0.15, 0.38] & 2.04 & 3.07 & 57.8 \\
16 or 32 responses & 39.1 & 31.1 & 29.7 & 6.1 & 44.3 & 92.6 & 0.40 [0.27, 0.52] & 3.45 & 4.81 & 68.5 \\
12 or 16 preferences & 7.5 & 47.5 & 45.0 & 3.9 & 50.1 & 73.0 & 0.31 [0.20, 0.43] & 2.41 & 3.42 & 61.6 \\
Noisy observation & 24.1 & 52.8 & 23.1 & 4.8 & 49.1 & 83.0 & 0.18 [0.08, 0.29] & 2.53 & 3.82 & 66.0 \\
\bottomrule
\end{tabular}
\end{table}

\textbf{Results.}
\begin{itemize}[leftmargin=1.2em,itemsep=1pt,topsep=2pt,beginpenalty=10000]
\item Prevalence: in five generators each class holds at least 10\% and the
share of class C grows with $M$ (registered). With 12 or 16 preferences class A
falls to 7.5\% (failed): the worst probe almost always carries negative
evidence against one of the 11 or 15 alternatives.
\item The regimes order the fixed learner's error in every generator: at most
6.1\% wrong in class A and 69.3\% to 92.6\% in class C (registered: increasing,
C at least 50\%, C minus A at least 40 points). $\tG_i$ predicts its success
better than $\Gamma_i$ in every generator (registered: difference at least 0.1,
interval excluding 0).
\item In classes B and C of every generator, joint inference is wrong less often
than the exact model (Table~\ref{tab:stress}; registered: at most the exact
model's plus 1 point and one fifth of the fixed learner's). No run selected an
unsafe probe.
\item Confidence: in class C the fixed learner's correct share falls from 3.91\%
to 2.10\% and 1.44\% at confidence 0.9, 0.99 and 0.999 (registered: decreasing).
At horizon $1{,}000$ its wrong share falls too, from 81.3\% to 69.2\%, as runs
without a conclusion rise from 14.8\% to 29.4\% (registered: at most 1 point
lower; failed); at horizon $10{,}000$ it is 90.6\% and 90.8\% ($+0.22$
points [$-1.31$, 1.59]; held). The wrong shares of the exact model and the joint
learner fall from 6.99\% and 5.20\% to 0.048\% and 0.034\%, and the fixed
learner's in class A from 6.94\% to 1.28\% (registered: decreasing, the first
two to at most one fifth).
\item Adversarial misspecification: a class C model exists in 914 of 932
triples, with median $d^*=0.093$. Where one of the six
registered misspecifications is in class C, $d^*$ is smaller than it in 99.4\%
of 687 triples (median ratio 0.39). On 200 sampled triples the fixed learner is
wrong in 4.3\%, 19.2\%, 43.6\%, 55.8\% and 77.9\% of runs at $0$, $0.5$, $0.9$,
$1.1$ and $2$ times the boundary distance (registered: increasing, at least
50\% at twice). The jump across the boundary grows from 10.8 to 15.1 points
between confidence 0.9 and 0.999 (difference 4.3 [2.5, 6.1]; registered:
positive).
\end{itemize}
The true preference loses in class C, as Theorem~\ref{thm:regimes}(a)
predicts, but one wrong preference need not reach a stricter level within
$1{,}000$ encounters; the longer horizon restores the wrong share only on
average ($-4.2$ to $+4.9$ points by generator; not registered). Where
$|\tG_i|/\Gamma_i\le0.41$, the quarter nearest the boundary, the sign of
$\tG_i$ predicts a majority of wrong runs with accuracy 0.62, against 0.83 to
0.91 elsewhere (exploratory).

\section{Regimes Across Environments}
\label{app:class_summary}

Table~\ref{tab:class_summary} gives the values plotted in
Figure~\ref{fig:class_summary}, each copied from the registered outcome table of its
study; none is recomputed. Three conventions apply. For negotiation, the correct
shares of classes A and B come from an unregistered analysis of the registered runs.
For the repeated prisoner's dilemma, B and C are the strict subclasses B$-$ and C$-$.
In Deal or No Deal, the fixed model fails where every rule fails by reaching no
conclusion in 96.2\% of runs rather than a wrong one
(Appendix~\ref{app:human_negotiation}).

\begin{table}[h]
\caption{Correct conclusions lost to the fixed model: the exact model's percentage of runs with a correct confident conclusion minus the fixed model's, by class, at horizon $T$; $n$ is the number of configurations.}
\label{tab:class_summary}
\centering\small
\begin{tabular}{@{}lrrrrrrr@{}}
\toprule
 & & \multicolumn{2}{c}{Every rule succeeds} & \multicolumn{2}{c}{The rule decides} & \multicolumn{2}{c}{Every rule fails} \\
\cmidrule(lr){3-4}\cmidrule(lr){5-6}\cmidrule(l){7-8}
Environment & $T$ & $n$ & Lost & $n$ & Lost & $n$ & Lost \\
\midrule
Bottleneck game & 1{,}000 & 90 & 1.7 & 25 & 65.2 & 115 & 63.4 \\
Random games & 1{,}000 & 125 & 0.4 & 320 & 31.2 & 155 & 76.1 \\
\multicolumn{8}{l}{Stress generators (random games)} \\
\quad Heavy-tailed payoffs & 1{,}000 & 50 & $-6.3$ & 50 & 21.4 & 50 & 46.6 \\
\quad Sparse payoffs & 1{,}000 & 50 & $-1.6$ & 50 & 30.6 & 50 & 53.3 \\
\quad 16 or 32 responses & 1{,}000 & 50 & 0.1 & 50 & 36.9 & 50 & 81.9 \\
\quad 12 or 16 preferences & 1{,}000 & 50 & 0.7 & 50 & 42.0 & 50 & 66.0 \\
\quad Noisy observation & 1{,}000 & 50 & $-0.2$ & 50 & 39.2 & 50 & 65.2 \\
Public goods & 300 & 236 & 0.7 & 111 & 19.7 & 13 & 74.5 \\
Negotiation & 1{,}000 & 54 & $-0.6$ & 122 & 34.1 & 40 & 82.3 \\
Highway, rule-based driver & 400 & 131 & $-1.2$ & 268 & 53.5 & 397 & 96.8 \\
Repeated PD & 300 & 150 & 4.3 & 150 & 34.7 & 150 & 76.1 \\
Assistance & 500 & 200 & 0.2 & 200 & 24.6 & 200 & 91.8 \\
Recommender & 1{,}000 & 432 & 1.6 & 468 & 18.0 & 100 & 81.9 \\
Dose finding & 1{,}000 & 356 & 1.3 & 144 & 25.4 & 100 & 71.4 \\
Public goods, human types & 300 & 188 & 2.6 & 36 & 3.5 & -- & -- \\
Human buyers & 300 & 514 & 6.0 & 272 & 27.0 & 63 & 76.5 \\
Deal or No Deal & 300 & 57 & 6.0 & 101 & 1.5 & 28 & 94.4 \\
\bottomrule
\end{tabular}

\end{table}

\section{Standard Remedies for a Misspecified Likelihood}
\label{app:baselines}

We registered a comparison of four remedies proposed for misspecified posteriors and
human models with the learners of the main text. Each remedy runs Safe-ID on the true
robust set with threshold $0.95$ within $1{,}000$ encounters, as the fixed model does,
so only the reading of responses differs. \emph{Tempering} raises the fixed model's
likelihood to the power $\eta=1/4$. \emph{SafeBayes}
\citep{grunwald2017inconsistency} chooses $\eta\in\{1,1/2,1/4,1/8,1/16\}$ at each
encounter by the cumulative posterior-expected log-loss. The \emph{contaminated}
likelihood mixes the fixed model with a uniform law over responses at weight 5\%.
\emph{Fitted rationality} \citep{ghosal2023effect} infers the rationality jointly with
the preference over a grid that contains its true value ($\{2,3,4,6\}$ in the exact
game, $\{1,2,4,8,16\}$ in random games) and keeps any other misspecified component at
its wrong value. Joint inference on $\cU_\cB$ and on the true robust set are the
references. The populations are those of Appendix~\ref{app:delta_correct}, with 200
runs each. This is a separate run, so the shares of the fixed and exact models differ
slightly from those of Table~\ref{tab:classes}.

\textbf{Tempering and SafeBayes keep the direction of evidence.}
Tempering multiplies every $\Delta_{ij}(u)$ by $\eta$, so $m_i$ and $\tG_i$ keep their
signs and Theorem~\ref{thm:regimes} assigns the same regime. Where every rule fails,
tempering and SafeBayes leave the most probable preference wrong in at least 94.9\% of
runs (Table~\ref{tab:remedies}); tempering turns wrong conclusions into none (62.3\% of
these runs in the exact game and 35.7\% in random games), and SafeBayes ends at
$\eta=1$ in 95.7\% and 97.8\% of all runs. In highway merging with the rationality at
$0.70$ times the truth, $\eta=1/4$ removes almost all confident conclusions within 40
encounters, wrong (0 of $1{,}200$ runs against 254) and correct (16 against 326), and
the most probable preference is wrong at encounter 40 in 757 runs against 746. One of
the five registered predictions fails: SafeBayes was to stay within 5 points of the
fixed model, and where the rule decides in the exact game it differs by 5.6 points and
is wrong more often (63.9\% against 60.1\%); it stays within 5 in the other seven cells.

\textbf{The other two repair only what they model.}
The contaminated likelihood is another fixed model, whose own $m_i$ and $\tG_i$ predict
its outcome: it changes regime in 20 of 230 and 33 of 300 configurations, and grouped by
its own regime its wrong share is 61.9 and 80.3 points higher where every rule fails
than where every rule succeeds. Fitting the rationality is joint inference over the
rationality. Where the rule decides or every rule fails, it is within 0.34 points of the
exact model when the rationality is the misspecified component and is wrong 52.5 and
38.3 points more often otherwise; in random games it also adds 6.7 points of wrong
conclusions where every rule succeeds (unregistered). Joint inference stays within 1.4
points of the exact model in both regimes, and its final MAP error is at least 18.9
points below every remedy's. Probing $\cU_\cB$ instead of the true robust set costs it
0.3 to 8.3 points of correct conclusions, through undecided runs, and no wrong ones
(unregistered). No learner selected an unsafe probe. The exact-game run used 10 worker
processes instead of the registered 24, after the first attempt ran out of memory before
writing any output.

\begin{table}[h]
\caption{Standard remedies keep the regime; only a grid that contains the truth repairs it. Percentage of runs with a wrong confident conclusion within $1{,}000$ encounters by class (A: every rule succeeds; B: the rule decides; C: every rule fails), and percentage of runs whose most probable preference at the conclusion or at encounter $1{,}000$ is wrong, where every rule fails. Exact game: 90, 25 and 115 configurations (joint learners: 65, 25 and 45); random games: 66, 157 and 77; 200 runs each. An empty $\cU_\cB$ counts as no conclusion with a wrong final MAP.}
\label{tab:remedies}
\centering\small
\begin{tabular}{@{}lrrrrrrrr@{}}
\toprule
 & \multicolumn{3}{c}{Exact game, wrong} & \multicolumn{3}{c}{Random games, wrong} & \multicolumn{2}{c}{Final MAP wrong, C} \\
\cmidrule(lr){2-4}\cmidrule(lr){5-7}\cmidrule(l){8-9}
Learner & A & B & C & A & B & C & Exact game & Random \\
\midrule
Exact model & 3.2 & 5.3 & 3.8 & 2.5 & 3.9 & 4.3 & 13.9 & 11.5 \\
Fixed model & 6.0 & 60.1 & 69.3 & 3.0 & 34.8 & 82.2 & 94.9 & 95.0 \\
\addlinespace
Tempered, $\eta=1/4$ & 0.5 & 37.5 & 37.4 & 0.1 & 20.1 & 63.3 & 95.5 & 97.7 \\
SafeBayes & 5.9 & 63.9 & 69.3 & 2.8 & 34.2 & 82.0 & 95.0 & 94.9 \\
Contaminated, 5\% & 6.4 & 53.7 & 67.3 & 2.5 & 33.0 & 77.6 & 93.9 & 90.9 \\
Fitted rationality & 6.0 & 21.7 & 48.1 & 9.7 & 23.1 & 33.4 & 74.6 & 50.0 \\
\addlinespace
Joint, on $\cU_\cB$ & 2.7 & 4.7 & 3.7 & 2.0 & 2.9 & 3.0 & 18.2 & 23.1 \\
Joint, on the robust set & 2.8 & 5.1 & 3.5 & 2.2 & 3.1 & 3.3 & 18.0 & 16.6 \\
\bottomrule
\end{tabular}

\end{table}

\section{Negative Results}
\label{app:negative}

Failed predictions are reported where each study is described. This section adds those
that have no other place, and a negative result on detection.

\textbf{The plausible-set rule approaches its limit slowly.}
Theorem~\ref{thm:attain}(b) gives the type-wise bound
$\log(1/\delta)/\Gtype_i$ only as $\delta\to0$. We predicted before running the
experiment that the rule would come within a factor $1.5$ of that bound at
$\delta=10^{-20}$ in at least 80\% of configurations. It did so in 11 of 20.

\textbf{A misleading model is hard to detect from the learner's own data.}
We tested diagnostics computed from the learner's own data, including a
Bayes-factor detector, as detectors of configurations with $\tG_i\le0$, on 600
exact-game units and $1{,}200$ Highway units. At the last fixed evaluation
time (100 encounters in the game, 40 in Highway) the best AUROC is $0.65$ in
the game and below $0.5$ in Highway. At other snapshots, mostly the stopping
time, a few detectors reach $0.70$ to $0.79$ for contamination, rationality,
and dynamics mismatch. The preference warp is undetectable, with AUROC between
$0.46$ and $0.51$.

\textbf{Two further predictions on the game failed.}
The risk gap and the KL divergence of a probe were predicted to have a rank correlation
of at least $0.5$ in 80\% of game variants; they do in 171 of 216 (79.2\%). All four
probing rules were predicted to keep their error below $\delta$ under the
likelihood-ratio stopping rule in every configuration; three of 480 combinations of
rule, configuration, and $\delta$ exceed it by a few runs, none of them Safe-TaS.

\section{Extended Related Work}
\label{app:related}

This section adds to Section~\ref{sec:related_work}.

\textbf{Learning preferences by acting.}
Preference-based methods learn rewards or policies from comparisons
\citep{lee2021pebble,zhu2023principled,rafailov2023direct}, and active variants choose
the queries or the exploration
\citep{biyik2018batch,brown2018riskaware}. Interactive and cooperative formulations make
the partner's behavior depend on the learner's
\citep{hadfieldmenell2016cooperative,kleinebuning2022interactive,yu2019multiagent,goktas2024efficient}.
These works take their response model as correct and do not require safety against every
candidate. A confidence-aware learner can also plan against the candidates that keep
enough posterior mass \citep{tian2022safety}, without identification guarantees.

\textbf{Pure exploration under constraints.}
In safe exploration and safe best-arm identification, safety is an unknown function of
the arm learned from noisy measurements of it. Safe bandits with a plausibly safe set
\citep{chen2022strategies} and limited exposure to unsafe arms
\citep{castellano2021learning} control the expected number of unsafe plays, the count we
call violations. Some formulations require only the recommendation to be safe and allow
unsafe queries during exploration \citep{camilleri2022active}. None of them gives the
exact cost of this gating for identification. In the safe adaptive control of
\citet{saligrama2026safe}, as here, the admissible experiments depend on the models not
yet falsified. For two treatments whose inferior one depends on the hypothesis, an
adjusted sequential probability ratio test attains the rate of the superior treatment
with a bounded expected number of inferior allocations \citep{kundu2025adjusting}, a
two-hypothesis case of the fixed-budget end of the frontier with an empty robust set.
Our joint stopping rule is a generalized likelihood ratio test over composite hypotheses
\citep{deshmukh2019sequential,kaufmann2021mixture}, and the safety of $\cU_\cB$ follows
the logic of robust safe sets \citep{berkenkamp2017safe}.

\textbf{Inference with a wrong model.}
Posteriors concentrate on the KL projection of the truth for dependent data as well
\citep{shalizi2009dynamics}, and pathwise bounds give
explicit concentration rates \citep{fudenberg2023pathwise}. Misspecified human models
distort reward inference
\citep{skalse2023misspecification,hong2023sensitivity,tien2023causal}. For finitely many
preferences and belief-based probing rules, the sign conditions of
\citet{bohren2021learning} and \citet{frick2023belief} already describe
where the posterior goes in regimes (a) and (b) of
Theorem~\ref{thm:regimes}. The theorem adds arbitrary history-dependent
probing rules, time-uniform finite-sample bounds, a bound on ever reaching a
confident wrong conclusion, and the construction of regime (c).

\end{document}